\documentclass[10pt,journal,compsoc]{IEEEtran}

\usepackage[nocompress]{cite}
\usepackage{amsmath,amssymb,amsthm}
\usepackage{booktabs}
\usepackage{multirow}
\usepackage{array}
\usepackage{graphicx}
\usepackage{xcolor}
\usepackage{tikz}
\usetikzlibrary{arrows.meta,positioning,fit,backgrounds}
\usepackage{pgfplots}
\usepgfplotslibrary{groupplots}
\pgfplotsset{compat=1.18}
\usepackage{url}
\usepackage[hidelinks]{hyperref}

\newtheorem{proposition}{Proposition}
\newtheorem{observation}{Observation}
\theoremstyle{definition}

\definecolor{c1}{HTML}{2A78D6}
\definecolor{c2}{HTML}{EB6834}
\definecolor{c3}{HTML}{1BAF7A}
\definecolor{c4}{HTML}{EDA100}
\definecolor{c5}{HTML}{E87BA4}

\newcommand{\nauprc}{\mathrm{nAUPRC}}
\newcommand{\Xt}{\tilde{X}}
\newcommand{\mech}[1]{\texttt{\small #1}}

\makeatletter
\def\ps@IEEEtitlepagestyle{%
  \def\@oddhead{\smash{\parbox[b]{\textwidth}{\centering\footnotesize\normalfont \textbf{Preprint under review at IEEE Transactions on Knowledge and Data Engineering. Not yet accepted for publication.}\\This work has been submitted to the IEEE for possible publication.\\Copyright may be transferred without notice, after which this version may no longer be accessible.}}}%
  \let\@evenhead\@oddhead\def\@oddfoot{}\def\@evenfoot{}}
\makeatother

\begin{document}

\title{Handling Numeric Attribute Noise in Tables with a Corruption Prior}

\author{Juli\'an~Luengo%
\IEEEcompsocitemizethanks{\IEEEcompsocthanksitem J. Luengo is with the Department of Computer Science and Artificial Intelligence and the Andalusian Research Institute in Data Science and Computational Intelligence (DaSCI), University of Granada, 18071 Granada, Spain (e-mail: julianlm@decsai.ugr.es).}}

\markboth{Preprint under review. Submitted to the IEEE for possible publication, not yet accepted}%
{Luengo: Handling Numeric Attribute Noise in Tables with a Corruption Prior}

\IEEEtitleabstractindextext{%
\begin{abstract}
When dealing with real tables, it is difficult to know in advance what a corrupted numeric cell looks like. An erroneous value may be extreme, but it may also be a plausible value that contradicts the rest of its row. In this work, we present an approach that learns to detect attribute noise in numeric cells from an explicit prior over clean tables and corruption processes. A network trained only on synthetic tables approximates the posterior probability that each cell is corrupted, and it is applied to a new table in context, without fitting. We consider 53 test tables, three groups of injected mechanisms and fourteen reference methods without such a prior. The proposal, CellPFN, outperforms all of them on average. Networks trained without each family of mechanisms show that isolated extreme values largely transfer from the rest of the prior, whereas small perturbations, shifts, saturated values and values copied from other rows must be represented in it. Moreover, a predictor of each attribute from the others is better when the corrupted value is plausible within its attribute, and repairing the flagged cells barely helps robust learners, allowing the user to decide when such a detector is worth applying.
\end{abstract}

}

\maketitle
\IEEEdisplaynontitleabstractindextext

\section{Introduction}
\label{sec:intro}

\IEEEPARstart{R}{eal-world} datasets are rarely free of errors. Measurement devices fail or saturate, values are typed or converted with the wrong units, missing values are stored as numeric codes, and records are merged from sources that disagree. In supervised learning, these errors are usually grouped into class noise, which affects the labels, and attribute noise, which affects the input attributes~\cite{zhu2004class}. Class noise has received most of the attention in the specialized literature~\cite{frenay2014label}. On the other hand, attribute noise is often considered less harmful and more difficult to identify, although its effect depends strongly on the learner and on the attributes that are affected~\cite{saez2013mcs}.

Locating attribute noise at the level of the individual cell is difficult, because it is not known in advance what a corrupted cell looks like. A wrong value may be extreme, but it may also be a plausible value of its attribute that only contradicts the rest of its row, as happens with a value copied from another row or shifted by a calibration error. Moreover, a value shared by many cells may be a legitimate point mass, such as a structural zero, or a code that hides a missing value, which is known as a disguised missing value~\cite{pearson2006disguised,hua2007disguised}. The methods proposed for attribute noise, such as polishing~\cite{teng1999correcting}, PANDA~\cite{vanhulse2007panda} or ANCES~\cite{saez2022ances}, and the cellwise methods of robust statistics, such as DDC~\cite{rousseeuw2018ddc} or cellMCD~\cite{raymaekers2024cellmcd}, learn what a clean row looks like from the noisy table itself, and they flag what deviates from it. On the other hand, the data cleaning systems that model how the errors are produced need a model specified for each table and an inference procedure run on it~\cite{lew2021pclean}.

In this work we follow a third route, which is to learn the detector once from an explicit prior over clean tables and over the processes that corrupt them. Under such a prior, the posterior probability that a cell is corrupted given the table is a well-defined quantity. Thus, a model trained with a proper scoring rule on synthetic tables drawn from the prior approximates that posterior. Moreover, it is applied to a new table in context, that is, the observed table is the only input of a forward pass and nothing is fitted to it. This is the principle of prior-data fitted networks (PFNs)~\cite{muller2022pfn}, which TabPFN~\cite{hollmann2025tabpfn} has made popular for supervised learning, applied to the latent corruption of each cell instead of to a label. With this formulation, the question that decides whether the detector works on real data is what the prior must contain.

We are interested in this question for the numeric attributes of a table, where the corruption mechanisms are most varied, and we use the categorical attributes as context. We instantiate the approach with CellPFN, which averages five networks with one token per cell and attention along rows and columns, each one trained from scratch on the prior in about three hours on one consumer GPU. The main contributions of this work are the following:
\begin{itemize}
\item We formulate the detection of attribute noise as amortized Bayesian inference of the latent corruption of each cell, and we provide a prior with legitimate point masses and 19 numeric mechanisms in four mask structures. We show that the corruptions that keep the marginal law of an attribute are detectable only through its dependence on the rest of the row, and that legitimate and corrupting point masses are told apart only through descendants of the attribute or restrictions of the prior.
\item We measure which mechanisms the prior must contain, by training networks without each family of mechanisms and evaluating them on real tables. The answer is graded, since isolated extreme values largely transfer from the other families, whereas small perturbations, shifts, saturated values and values copied from other rows lose between 0.11 and 0.21 of normalized precision-recall area.
\item We carry out an experimental study on 73 real tables, with a separation between development and test tables, three groups of injected mechanisms and fourteen references without a prior, which include a robust variational autoencoder and two tabular foundation models used as imputers. We report where the proposal is outperformed, how much a comparison depends on whether the injected values respect the resolution of their attribute, and the consequences of repairing the flagged cells for downstream learners.
\end{itemize}

The rest of this paper is organized as follows. Section~\ref{sec:prelim} reviews the related work and states the problem. Section~\ref{sec:method} presents the proposal, CellPFN. Next, Section~\ref{sec:framework} presents the experimental framework, and Section~\ref{sec:results} analyzes the results. Section~\ref{sec:discussion} discusses the scope and limitations of the proposal. Finally, in Section~\ref{sec:conclusions} some concluding remarks are pointed out. The supplementary material contains the proofs, the details of the prior and of the references, and the complete tables of results.

\section{Preliminaries and Related Work}
\label{sec:prelim}

This section reviews the approaches to attribute noise at the level of the cell (Section~\ref{sec:prelim-noise}) and the models trained on synthetic priors (Section~\ref{sec:prelim-pfn}), and it states the problem (Section~\ref{sec:prelim-problem}).

\subsection{Attribute Noise and Cellwise Contamination}
\label{sec:prelim-noise}

Zhu and Wu~\cite{zhu2004class} show that the impact of attribute noise depends on the attributes that are corrupted and on their relation with the class. Filtering the suspicious instances, which is natural for class noise, can be counterproductive in this case, since a whole instance is discarded because of a single cell~\cite{saez2022ances}. Therefore, the methods proposed specifically for attribute noise locate the noisy values and, in some cases, correct them. Polishing~\cite{teng1999correcting} predicts each attribute from the class and the other attributes in a cross-validation, and it corrects the mispredicted values of the misclassified instances. PANDA~\cite{vanhulse2007panda} measures, for each pair of numeric attributes, the standardized deviation of the value of one of them within the groups of instances defined by the other. ANCES~\cite{saez2022ances} selects in each iteration the values that are farthest from the mean of their attribute in the nearest neighbors of their instance, and it corrects them with simulated annealing. These methods are evaluated by injecting noise into clean datasets, and S\'aez~\cite{saez2022noisemodels} has proposed a taxonomy of the noise models used for this purpose, which we use as a benchmark designed independently of our prior.

In robust statistics, Alqallaf et al.~\cite{alqallaf2009propagation} formalized the cellwise contamination model, in which each cell of a data matrix is replaced by an outlier independently of the others. DDC~\cite{rousseeuw2018ddc} predicts each cell from robust bivariate relations with the other attributes, DI~\cite{raymaekers2021di} alternates between a robust covariance matrix and the detection of the outlying cells of each row, and cellMCD~\cite{raymaekers2024cellmcd} maximizes the Gaussian likelihood of the unflagged cells with a penalty on their number. MacroPCA~\cite{hubert2019macropca} and principal component pursuit~\cite{candes2011rpca} replace the covariance by a low-rank model. These methods are principled, but they rely on a Gaussian or low-rank working model of the clean data, so they are not designed for nonlinear dependencies nor for corruptions that leave the value within the range of its attribute.

A third group of works models explicitly how the errors are produced and infers the corrupted cells of each table under that model. This is the case of the generative models of the clean records and of the noise of Kubica and Moore~\cite{kubica2003lens}, of simultaneous edit-imputation~\cite{kim2015editimputation}, of the contamination model of selective editing~\cite{dizio2013contamination} and of the probabilistic programs of PClean~\cite{lew2021pclean}. The robust variational autoencoder (RVAE)~\cite{eduardo2020rvae} fits to each table a deep generative model with a latent indicator for every cell, and conformal data cleaning~\cite{jager2024cdc} flags the cells outside the prediction sets of an imputation model of each attribute. All of them perform the inference on each table. HoloDetect~\cite{heidari2019holodetect} trains a classifier of erroneous cells with synthetic errors, but it learns how to generate them from labeled tuples of the same dataset. Finally, several studies have measured the effect of cleaning on downstream learners, and they show that a better detector does not necessarily give a better learner~\cite{li2021cleanml,neutatz2022automl}.

\subsection{Prior-Data Fitted Networks and Tabular Foundation Models}
\label{sec:prelim-pfn}

A PFN~\cite{muller2022pfn} is trained on datasets sampled from a prior to predict held-out targets from the rest of each dataset. If the loss is a proper scoring rule, the optimal predictor is the posterior predictive distribution of the prior, so the trained network performs approximate Bayesian inference on a new dataset in a single forward pass. TabPFN~\cite{hollmann2025tabpfn} applies this idea to supervised tabular learning with a prior over structural causal models. LimiX~\cite{zhang2025limix} models the joint distribution of all the attributes by masked prediction, and TabImpute~\cite{feitelberg2025tabimpute} trains the same type of architecture to impute missing values. For outlier detection, FoMo-0D~\cite{shen2025fomo} and other in-context models are trained on synthetic datasets with labeled anomalous rows. However, the priors of all these models contain clean data, missing values or anomalous rows, and not the corruption of individual cells by a set of mechanisms. To the best of our knowledge, no previous work amortizes the posterior of the latent corruption of each cell over an explicit prior of corruption processes, nor studies which mechanisms such a prior must contain. The architecture of CellPFN follows the one of TabPFN, and its training objective is the one of PFNs, so the contribution of this work is the formulation, the prior and the analysis of its contents.

\subsection{Problem Statement}
\label{sec:prelim-problem}

Let $X \in \mathcal{X}^{n\times d}$ be a clean table with $n$ rows and $d$ attributes. A cellwise corruption process draws a latent mask $M \in \{0,1\}^{n\times d}$ and replacement values $Z$, and the observed table is
\begin{equation}
\Xt = (1-M)\odot X + M \odot Z,
\label{eq:model}
\end{equation}
where $\odot$ is the elementwise product~\cite{alqallaf2009propagation}. Unlike the classical model of independent contamination, $Z$ is allowed to depend on $X$, as a shifted value or a value taken from another row does, and $M$ is allowed to depend on the values of the row. When the table has a label, it is available as context, but it is never corrupted nor scored. The task is detection, which estimates $\pi_{ij} = P(M_{ij}=1 \mid \Xt)$ for every numeric cell. The network also returns a repair distribution $p(X_{ij} \mid \Xt, M_{ij}=1)$, which we only use to study the consequences of repairing. Detection is measured with the area under the precision-recall curve (AUPRC) of the scores of the numeric cells of a table, adjusted for the base rate $b$ of corrupted cells:
\begin{equation}
\nauprc = \frac{\mathrm{AUPRC} - b}{1 - b},
\label{eq:nauprc}
\end{equation}
which is approximately 0 for a random ranking and 1 for a perfect one.

\section{CellPFN: Amortized Detection under a Corruption Prior}
\label{sec:method}

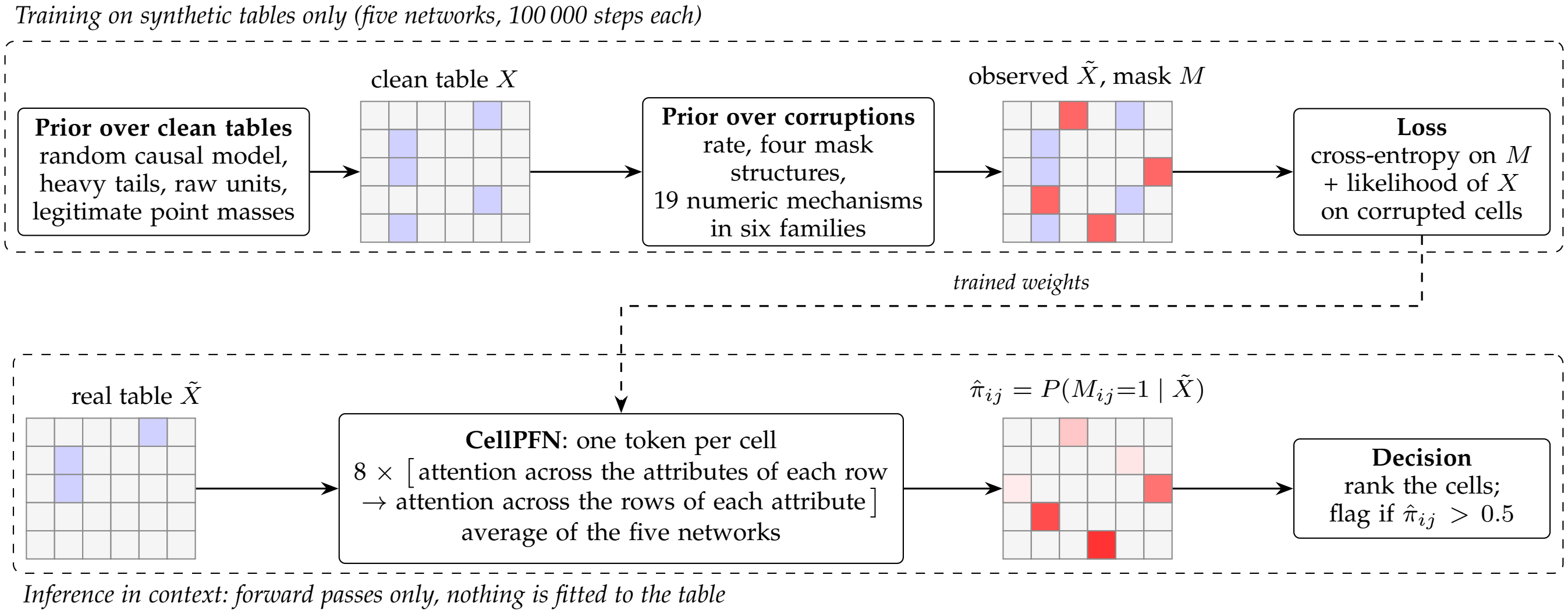
\begin{figure*}[t]
\centering
\begin{tikzpicture}[
  font=\footnotesize, x=1mm, y=1mm,
  box/.style={draw, rounded corners=2pt, align=center, inner sep=3pt, fill=white},
  arr/.style={-{Stealth[length=2mm]}, semithick},
  grp/.style={draw, dashed, rounded corners=3pt, inner sep=4pt},
  cell/.style={draw=black!45, minimum size=3.2mm, inner sep=0pt, outer sep=0pt}]
\newcommand{\minitable}[3]{%
  \begin{scope}[shift={#2}]
  \foreach \r in {0,...,4} \foreach \c in {0,...,5} \node[cell, fill=black!4] at (\c*3.2,-\r*3.2) {};
  \foreach \r/\c/\k in {#3} \node[cell, fill=\k] at (\c*3.2,-\r*3.2) {};
  \node[fit={(-1.6,1.6) (17.6,-14.4)}, inner sep=0pt] (#1) {};
  \end{scope}}
\node[box, text width=31mm] (scm) at (0,0) {\textbf{Prior over clean tables}\\ random causal model,\\ heavy tails, raw units,\\ legitimate point masses};
\minitable{clean}{(24,6.4)}{1/1/blue!18,2/1/blue!18,4/1/blue!18,0/4/blue!18,3/4/blue!18}
\node[above=0.3mm of clean] (lc) {clean table $X$};
\node[box, text width=31mm] (corr) at (71,0) {\textbf{Prior over corruptions}\\ rate, four mask structures,\\ 19 numeric mechanisms\\ in six families};
\minitable{obs}{(97,6.4)}{1/1/blue!18,2/1/blue!18,4/1/blue!18,0/4/blue!18,3/4/blue!18,0/2/red!60,3/1/red!60,2/5/red!60,4/3/red!60}
\node[above=0.3mm of obs] (lo) {observed $\Xt$, mask $M$};
\node[box, text width=27mm] (loss) at (143,0) {\textbf{Loss}\\ cross-entropy on $M$\\ + likelihood of $X$\\ on corrupted cells};
\draw[arr] (scm) -- (clean); \draw[arr] (clean) -- (corr); \draw[arr] (corr) -- (obs); \draw[arr] (obs) -- (loss);
\begin{scope}[on background layer]
\node[grp, fit=(scm)(loss)(clean)(obs)(lc)(lo), inner ysep=3pt, label={[font=\footnotesize\itshape, anchor=south west]north west:Training on synthetic tables only (five networks, 100\,000 steps each)}] (train) {};
\end{scope}
\minitable{real}{(-14,-29.6)}{1/1/blue!18,2/1/blue!18,0/4/blue!18}
\node[above=0.3mm of real, xshift=3mm] (lr) {real table $\Xt$};
\node[box, text width=62mm, minimum height=17mm] (net) at (52,-36) {\textbf{CellPFN}: one token per cell\\[1pt] 8 $\times$ \big[\,attention across the attributes of each row $\rightarrow$ attention across the rows of each attribute\,\big]\\[1pt] average of the five networks};
\minitable{post}{(97,-29.6)}{0/2/red!22,3/1/red!70,2/5/red!55,4/3/red!80,1/4/red!10,2/0/red!8}
\node[above=0.3mm of post] (lp) {$\hat\pi_{ij}=P(M_{ij}{=}1\mid\Xt)$};
\node[box, text width=27mm] (dec) at (143,-36) {\textbf{Decision}\\ rank the cells;\\ flag if $\hat\pi_{ij}>0.5$};
\draw[arr] (real) -- (net); \draw[arr] (net) -- (post); \draw[arr] (post) -- (dec);
\begin{scope}[on background layer]
\node[grp, fit=(real)(dec)(net)(post)(lr)(lp), inner ysep=3pt, label={[font=\footnotesize\itshape, anchor=north west]south west:Inference in context: forward passes only, nothing is fitted to the table}] (inf) {};
\end{scope}
\draw[arr, dashed] (loss.south) -- ++(0,-8) -| node[pos=0.25, above, font=\scriptsize\itshape] {trained weights} (net.north);
\end{tikzpicture}
\caption{Overview of the proposal. Each training table is generated by the prior over clean tables, where legitimate point masses (blue) are kept clean, and by the prior over corruption processes, which corrupts some cells (red). CellPFN is trained on these tables to predict the mask and the clean values. On a real table, it returns the probability that each numeric cell is corrupted without fitting anything to the table.}
\label{fig:overview}
\end{figure*}

This section presents the proposal. First, Section~\ref{sec:method-formulation} formulates detection as amortized inference under a prior, and Section~\ref{sec:method-prior} describes the prior. Then, Section~\ref{sec:method-contents} analyzes what the prior must contain. Finally, Section~\ref{sec:method-learners} describes CellPFN and the other learners trained on the prior. Fig.~\ref{fig:overview} summarizes the whole procedure.

\subsection{Formulation}
\label{sec:method-formulation}

The prior is a generative process that draws a clean table $X$, a mask $M$ and replacement values $Z$, and returns $\Xt$ by~\eqref{eq:model}. We approximate the posterior marginals $\pi_{ij}$ under that prior with a learner $q_\theta$ that receives the observed table and returns, for every cell, a probability $\hat\pi_{ij}$ and a predictive distribution $\hat p_{ij}$ for its clean value. The parameters are obtained by minimizing the expected loss over tables drawn from the prior:
\begin{equation}
\mathcal{L}(\theta) = \frac{\mathbb{E}\big[\sum_{O} \ell(M_{ij}, \hat\pi_{ij})\big]}{\mathbb{E}\,|O|} - \lambda_r\,\frac{\mathbb{E}\big[\sum_{C} \log \hat p_{ij}(X_{ij})\big]}{\mathbb{E}\,|C|},
\label{eq:loss}
\end{equation}
where $\ell$ is the binary cross-entropy, $O$ is the set of observed cells and $C$ is the set of corrupted cells. Since the binary cross-entropy is a proper scoring rule, the minimizer of the first term over all functions of $\Xt$ is the posterior marginal of the prior~\cite{muller2022pfn}. On the other hand, a learner whose output for a cell is restricted to a function of part of the table approximates the posterior given that part. We use this property in Section~\ref{sec:method-learners} to train several learners on the same prior. A cell is flagged when $\hat\pi_{ij}>0.5$, which is the Bayes decision under equal costs. Please note that this threshold is not tuned on any table, and that its meaning holds to the extent that the prior matches the data.

\subsection{Prior over Clean Tables and Corruption Processes}
\label{sec:method-prior}

Each clean table is generated from a random structural causal model over $d$ nodes, in which every node is a linear function, a random perceptron or a random regression tree of at most five earlier nodes, plus noise. On top of this model, we add four elements that make clean tables look like real ones, and that act as hard negatives since they belong to the clean table. These are heavy-tailed attributes and rare subpopulations, categorical attributes obtained by discretizing a node, raw units with a finite recording precision, and legitimate point masses in which 5\% to 80\% of the rows take the value zero or the minimum of the attribute. About half of these masses are hurdles driven by an earlier node and generated inside the causal model, so that the descendants of the attribute receive the atom as input. During training, $n$ is log-uniform in $[64,512]$ and $d$ is uniform in $\{3,\dots,64\}$.

With probability 0.1 a table is left clean. Otherwise, a global rate $\rho \sim \mathrm{Beta}(1.5,12)$, truncated at 0.4, is drawn together with a heterogeneous rate for each affected attribute. The mask combines one or two of four structures, which are independent cells, cells whose probability depends on their own value, groups of rows corrupted in several attributes, and rows selected by a condition on another attribute. Between one and four mechanisms are activated in each table. Table~\ref{tab:mechanisms} lists the 13 mechanisms that are also injected in the experiments, grouped in the six families that we use in Section~\ref{sec:res-lofo}. The prior contains six more parametric mechanisms that are used only for training, namely affine distortions, monotone warps, multiplicative and heavy-tailed noise, random quantization and drift, as well as two mechanisms for the categorical attributes. When a mechanism would leave a value almost unchanged, it falls back to a spike. Sections~\ref{S-sec:method-clean} and~\ref{S-sec:method-corruption} of the supplementary material give every distribution of the prior.

\begin{table}[t]
\centering
\caption{Mechanisms of the Prior Injected in the Experiments, by Family. $s$ Denotes a Robust Scale of the Attribute. $^\ast$External Group, Taken from Error Taxonomies~\cite{arocena2015bart,schelter2021jenga}}
\label{tab:mechanisms}
\footnotesize
\setlength{\tabcolsep}{3pt}
\begin{tabular}{@{}llp{2.95cm}@{}}
\toprule
Family & Mechanism & Effect on a corrupted cell \\
\midrule
\multirow{2}{*}{Additive} & \mech{additive\_gaussian} & $x + \tau s\,\varepsilon$, $\tau \in [0.5,5]$ \\
 & \mech{spike} & $x \pm \kappa s$, $\kappa \in [5,30]$ \\
\midrule
\multirow{2}{*}{Replacement} & \mech{replace\_uniform} & Uniform over the extended range \\
 & \mech{swap} & Value of another row of the attribute \\
\midrule
\multirow{2}{*}{Atoms} & \mech{sentinel}$^\ast$ & Code such as $0$, $-99$ or $9999$ \\
 & \mech{boundary\_clip}$^\ast$ & Saturation at the 1\% or 99\% quantile \\
\midrule
\multirow{2}{*}{Cross-column} & \mech{column\_swap}$^\ast$ & Two attributes of the row exchanged \\
 & \mech{cross\_column\_value}$^\ast$ & Value from another attribute \\
\midrule
\multirow{3}{*}{Format} & \mech{coarse\_rounding} & One significant figure \\
 & \mech{unit\_error} & $x \cdot 10^{\pm k}$, $k\in\{1,2,3\}$ \\
 & \mech{digit\_transposition}$^\ast$ & Two adjacent digits exchanged \\
\midrule
\multirow{2}{*}{Systematic} & \mech{constant\_shift} & $x \pm \delta$, $\delta\in[1.5s,5s]$ per attribute \\
 & \mech{sign\_flip} & $-x$ \\
\bottomrule
\end{tabular}
\end{table}

\subsection{What the Prior Must Contain}
\label{sec:method-contents}

A learner trained on the prior can only be expected to detect, on a real table, the corruptions whose evidence it has learned to use. We analyze two properties of the corruption that determine which evidence is available. We say that a mechanism has a marginal signature in attribute $j$ when the law of its corrupted values differs from the marginal law of the attribute, as happens with values outside its range or with a new atom. On the other hand, a mechanism is marginal-preserving when its corrupted values follow that marginal law, as when a value is taken from another row of the attribute (\mech{swap}), up to the finite size of the table.

\begin{proposition}[Marginal-preserving corruptions]
\label{prop:signature}
Let the rows of $X$ be independent with law $P$, and let each cell of attribute $j$ be corrupted independently of the values with probability $\rho\in(0,1)$, by replacing $X_{ij}$ with an independent draw from the marginal law $P_j$ of the attribute.
\begin{enumerate}
\item Any score that depends only on the observed attribute $\Xt_{\cdot j}$ is independent of $M_{\cdot j}$.
\item If the other cells of row $i$ are clean and $P$ is known, then $\pi_{ij}=\rho/(\rho+(1-\rho)\Lambda_{ij})$, where $\Lambda_{ij}=p(\Xt_{ij}\mid \Xt_{i,-j})/p_j(\Xt_{ij})$. The expected difference of $\log\Lambda_{ij}$ between clean and corrupted cells is $I(X_j;X_{-j}) + D(P_j\otimes P_{-j}\,\|\,P)$, where $I$ is the mutual information and $D$ the Kullback-Leibler divergence. If $P$ is Gaussian, it equals $R^2_j/(1-R^2_j)$, where $R^2_j$ is the coefficient of determination of $X_j$ given $X_{-j}$.
\end{enumerate}
\end{proposition}

The proof is given in Section~\ref{S-sec:method-signatures} of the supplementary material. Proposition~\ref{prop:signature} has two consequences. First, a marginal-preserving corruption is invisible to any detector that looks only at the attribute, and its detectability grows with the dependence of the attribute on the rest of the row. Second, a learner weighs the evidence $\Lambda_{ij}$ only if its prior contains corruptions that require it. If the substitutions of the prior draw the value from another law $q_j$, the posterior that the learner approximates depends on $p(\Xt_{ij}\mid \Xt_{i,-j})/q_j(\Xt_{ij})$, which differs from $\Lambda_{ij}$. Therefore, we expect only a partial transfer to the marginal-preserving corruptions, whereas the mechanisms with a marginal signature share that signature with many others and should transfer.

The second property concerns point masses. Many real attributes have legitimate atoms, such as counts with many zeros or concentrations below a detection limit, and many corruptions also create atoms, such as missing values stored as codes or saturated sensors. Without restrictions on the class of clean laws, both explanations of an atom induce the same law of the observed table, so no procedure based only on $\Xt$ distinguishes them, and the answer is fixed by the prior.

\begin{proposition}[Identification of an atom]
\label{prop:tractable}
Consider a Gaussian model with unknown parameters in which an attribute takes the value zero on a set of rows, either legitimately or by corruption, and a child $Y=\gamma X^{\mathrm{clean}}_{j}+\epsilon$ depends on the clean value of the attribute. If a single explanation holds for the whole attribute and the prior gives probability zero to $\gamma=0$, the posterior probability of the true explanation tends to one as $n$ grows, for almost every value of the parameters. If $\gamma=0$ is known and the other parameters are a priori independent of the coefficients of the mask, the posterior tends to a value fixed by the prior densities of the coefficient that drives the mask under each explanation.
\end{proposition}

Section~\ref{S-sec:method-atoms} of the supplementary material states the model and the result in full and proves it. The consequences for the design of the prior are direct. If the legitimate atoms are imposed after the causal model has been sampled, a legitimate hurdle can be generatively identical to a corrupting substitution, and the learner cannot learn to use the descendants. Moreover, if no mechanism of the prior creates atoms, the learner learns that an atom is always legitimate. For these reasons, our prior generates its hurdles inside the causal model, and it includes the mechanisms that create atoms.

\subsection{Learners Trained on the Prior}
\label{sec:method-learners}

In CellPFN, each cell is represented by its own token up to the output, since the output is a table of the same shape as the input. Each numeric attribute is standardized with its median and its median absolute deviation, so that a few extreme cells do not compress the rest of the attribute, and each standardized value is encoded by a small perceptron applied to a clipped and a log-compressed version of it. The label, when available, is appended as one more categorical column. The network is composed of 8 blocks in which attention is first applied across the attributes of each row and then across the rows of each attribute, as in TabPFN~\cite{hollmann2025tabpfn}, with a model dimension of 256 and 6.58 million parameters. The attention along the row lets a cell compare itself with the other attributes of its row, and the attention along the column lets it compare itself with the other values of its attribute. A linear head returns the logit of $\hat\pi_{ij}$, and a second head returns the repair distribution over 128 bins. The probabilities of a previous pass can be given to the network as an additional input, and at inference time we run one pass without this input and two more passes with it.

Each network is trained with the loss~\eqref{eq:loss} and $\lambda_r=0.5$, plus an auxiliary cross-entropy of weight 0.2 for the rows in which at least half of the observed cells, and at least two, are corrupted, which is not used at inference time, for 100\,000 steps of AdamW~\cite{loshchilov2019adamw}, with batches of 65\,536 cells, which takes about three hours on one consumer GPU. We have trained five networks with different seeds, and CellPFN averages their probabilities. The approximation error of an amortized network is larger in the regions that are rare under its prior, where it appears as disagreement between networks trained independently~\cite{hulskamp2026amortize}, and averaging them reduces it without adding any hyperparameter. Tables with more than 1\,024 rows are split into random blocks of at most 1\,024 rows, which are processed independently.

In order to separate the contribution of the prior from that of the learner, we train three other learners. The late-fusion network has the architecture of CellPFN and its corruption labels, but the value of a scored cell enters only after the last block, so each cell is scored from a representation of the rest of the table in which the cell is absent. It is trained on the hidden cells, without the recycling pass and the row term. The factorized twin has the same architecture, is trained by masked reconstruction on the prior with observed masses and without the external mechanisms, and its score is the surprisal of the observed value. Finally, GBDT-prior is a gradient boosting classifier~\cite{ke2017lightgbm} applied to 43 hand-made features of each cell, which describe its position in its attribute and its residuals with respect to its nearest rows and to a ridge regression on the other attributes. Section~\ref{S-sec:method-learners} of the supplementary material describes the four learners in detail.

\section{Experimental Framework}
\label{sec:framework}

In this section we present the datasets and the noise injection protocol (Section~\ref{sec:fw-data}), the methods compared (Section~\ref{sec:fw-methods}), and the evaluation measures and the statistical analysis (Section~\ref{sec:fw-metrics}).

\subsection{Datasets and Noise Injection}
\label{sec:fw-data}

We have used two disjoint pools of tables. The development pool, with 20 classification datasets of OpenML-CC18~\cite{bischl2021openml}, is used to design the prior and to choose every option of the method. The test pool contains every dataset of OpenML-CC18, OpenML-CTR23~\cite{fischer2023ctr23} and TabArena~\cite{erickson2025tabarena} with 1\,000 to 50\,000 instances, 5 to 300 attributes, at least 50\% of numeric attributes and at most 20\% of missing cells, once the development datasets, the image-derived ones and the duplicates are excluded. This gives 53 datasets, 27 of classification and 26 of regression, with up to 48\,933 instances and 118 attributes, which are listed in Table~\ref{S-tab:testdata} of the supplementary material. The test pool was fixed before any test result was computed. Each table is split into 70\% for training and 30\% for testing, stratified in classification, and the training part, limited to 5\,000 rows, is the only part that receives noise and the table given to the detectors.

A configuration consists of a table, a mechanism, a rate $\rho\in\{0.05, 0.10, 0.20\}$ and a set of attributes, which contains all the attributes, the most informative quarter or the least informative quarter according to the permutation importance of a gradient boosting model. We use three groups of mechanisms:
\begin{itemize}
\item The core group contains the eight mechanisms of Table~\ref{tab:mechanisms} without an asterisk, and every cell of the selected attributes is corrupted independently with probability $\rho$.
\item The external group contains the five mechanisms with an asterisk, which were taken from external error taxonomies before the experiments. Since they are part of the prior of the final networks, they measure generalization to new tables. In order to measure generalization to new mechanisms, we use the networks trained without each family (Section~\ref{sec:res-lofo}).
\item The noise-model group contains eight attribute noise models of the taxonomy of S\'aez~\cite{saez2022noisemodels}, with the default parameters of its reference implementation. They were designed independently of our prior, and they include an interval model that moves a value to a neighboring decile of its attribute, a model that selects the rows closest to the class boundary, and three models that corrupt several selected attributes of each selected row together.
\end{itemize}

Following the studies on cleaning for machine learning~\cite{li2021cleanml,neutatz2022automl}, we only keep the configurations that damage downstream learners. A configuration is kept when it lowers the balanced accuracy, or the $R^2$ in regression, of at least two of four screening learners by more than 0.01 and by more than two standard errors. The screen is computed with the split and injection seeds 0 to 2. On the test tables, it keeps 2\,231 of 3\,816 core configurations, 1\,376 of 2\,385 external ones and 1\,513 of 3\,567 noise-model ones. We also evaluate three variations of the protocol. First, the core and external mechanisms are injected with $\rho\in\{0.01,0.02\}$ in all the attributes, without screening. Second, the corrupted values are rounded to the number of decimals of the clean values of their attribute, since otherwise the injected values may have a resolution that the attribute never shows. Third, the cells of \mech{swap} that would fall back to a spike, which are 15.3\% of its cells with $\rho=0.10$, are left clean. Section~\ref{S-sec:fw-injection} of the supplementary material details the protocol.

\subsection{Methods Compared}
\label{sec:fw-methods}

The references cover the approaches of Section~\ref{sec:prelim}. As scores without a model of the row or with a Gaussian one, we use the robust $z$-score of the cell in its attribute (marginal) and the standardized residual of each cell given the rest of its row with the sample covariance (factorized Gaussian). The methods of robust statistics are DDC, DI, cellMCD and MacroPCA, run with the cellWise R package, and principal component pursuit (RPCA). The classical methods for attribute noise are PANDA and ANCES, which we have implemented from their papers, and the prediction phase of polishing with gradient boosting, in its original form and with quantile regression. The methods based on deep generative or foundation models are RVAE, with the code of its authors, LimiX used to impute every cell without fitting, and TabPFN-impute. The latter fits TabPFN~\cite{jager2026tabpfn35}, in its version 3.5, to predict each attribute from the others with cross-fitting, and it scores each cell by its residual scaled by the predicted interquartile range. Every method is run with the parameters recommended by its authors, which are given in Table~\ref{S-tab:methods} of the supplementary material.

Because of their cost, RVAE, LimiX and the original polishing are evaluated with one seed on the subset of the test grid with $\rho=0.10$ and all the attributes, which contains 381 core and 235 external configurations. RPCA, the quantile version of polishing and TabPFN-impute are evaluated with one seed on the whole grids, and TabPFN-impute with two more seeds on the subset of the core and external grids. DI is not run on the tables with more than 64 numeric attributes. Every comparison is made on the configurations and seeds that both methods share, and a configuration where a method fails, which happens with the methods of the cellWise package, counts as a nAUPRC of 0 for it.

\subsection{Evaluation Measures and Statistical Analysis}
\label{sec:fw-metrics}

The primary measure is the nAUPRC~\eqref{eq:nauprc} of all the numeric cells of a table. When only some attributes are corrupted, a ranking that separates the corrupted attributes from the clean ones already obtains a high nAUPRC, so we also report the mean nAUPRC within each attribute that has corrupted and clean cells. In order to evaluate the decisions, every method is applied with its own decision rule, and we report the fraction of flagged cells, the precision, the recall and the $F_1$ score. The consequences of repairing are measured as the gain in balanced accuracy, or in $R^2$, on the clean test part of a learner trained on the repaired training part with respect to the same learner trained on the noisy one. The learners are TabPFN, CatBoost~\cite{prokhorenkova2018catboost} and a multilayer perceptron, which are disjoint from the screening learners, and this study uses $\rho=0.10$, all the attributes and every mechanism without screening. Since the categorical attributes of the selected set are also corrupted and CellPFN also repairs them, this study measures the cleaning of the whole table.

The unit of analysis is the dataset. That is, the results of each method are averaged over the configurations and seeds of each table, and the comparisons are made over tables. CellPFN is compared with each reference with the Wilcoxon signed-rank test, and the $p$-values of each group of mechanisms are adjusted with the procedure of Holm~\cite{demsar2006statistical,garcia2008extension}. In addition, a Friedman test with average ranks is applied on the subset with $\rho=0.10$, all the attributes and seed 0, which is the only one where all the methods are available. Unless otherwise stated, CellPFN and the references are evaluated with five split and injection seeds. On the other hand, the analyses of the prior and of the learner compare single networks, each one paired with the split and injection seed of the same index. Section~\ref{S-sec:stats} of the supplementary material reports the post-hoc comparisons of the Friedman test, and Section~\ref{S-sec:res-test} reports Bayesian signed-rank tests~\cite{benavoli2017time}.

\section{Experimental Results}
\label{sec:results}

In this section we analyze the results. First, Section~\ref{sec:res-test} presents the detection on the test tables. Then, Section~\ref{sec:res-lofo} studies which mechanisms the prior must contain, and Section~\ref{sec:res-outside} studies the noise models of an external taxonomy and the contribution of the learner. Finally, Section~\ref{sec:res-decisions} analyzes the decisions and the consequences of repairing.

\subsection{Detection on the Test Tables}
\label{sec:res-test}

Table~\ref{tab:test} compares CellPFN with each reference on the 53 test tables, where it obtains a nAUPRC of 0.847 on the core grid and of 0.830 on the external grid over the five seeds, and Table~\ref{tab:mech} shows the results of the main methods for each mechanism.

\begin{table*}[t]
\centering
\caption{Detection on the Test Tables (nAUPRC of the Rival, Mean over Tables). Diff.: CellPFN Minus Rival on the Shared Configurations; Wins: Tables where CellPFN Is Better; Rank: Average Rank in the Friedman Test on the Common Subset, where CellPFN Obtains 1.35 (Core) and 1.17 (External). Every Difference Is Significant (Wilcoxon, $p<0.001$ after the Adjustment of Holm)}
\label{tab:test}
\footnotesize
\begin{tabular}{@{}lcccccccc@{}}
\toprule
 & \multicolumn{4}{c}{Core} & \multicolumn{4}{c}{External} \\
\cmidrule(lr){2-5}\cmidrule(lr){6-9}
Rival & Rival & Diff. & Wins & Rank & Rival & Diff. & Wins & Rank \\
\midrule
Marginal & 0.440 & +0.407 & 53/53 & 10.25 & 0.451 & +0.379 & 53/53 & 8.88 \\
Factorized Gaussian & 0.447 & +0.400 & 53/53 & 7.52 & 0.443 & +0.387 & 53/53 & 6.90 \\
DDC & 0.485 & +0.362 & 53/53 & 9.04 & 0.487 & +0.343 & 53/53 & 8.42 \\
DI$^\dagger$ & 0.404 & +0.438 & 46/46 & --- & 0.386 & +0.443 & 45/46 & --- \\
cellMCD & 0.545 & +0.302 & 52/53 & 7.21 & 0.535 & +0.295 & 52/53 & 6.67 \\
MacroPCA$^\ddagger$ & 0.302 & +0.544 & 53/53 & 13.48 & 0.275 & +0.554 & 53/53 & 13.54 \\
RPCA$^\ddagger$ & 0.547 & +0.298 & 53/53 & 6.85 & 0.538 & +0.290 & 52/53 & 6.29 \\
PANDA & 0.506 & +0.341 & 53/53 & 5.33 & 0.518 & +0.312 & 52/53 & 4.50 \\
ANCES & 0.356 & +0.491 & 53/53 & 11.38 & 0.264 & +0.566 & 53/53 & 11.88 \\
Polishing$^\ast$ & 0.566 & +0.296 & 52/52 & 9.37 & 0.562 & +0.300 & 52/52 & 8.63 \\
Polishing (quantile)$^\ddagger$ & 0.464 & +0.381 & 53/53 & 7.79 & 0.384 & +0.444 & 53/53 & 9.29 \\
LimiX$^\ast$ & 0.584 & +0.278 & 52/52 & 8.12 & 0.467 & +0.395 & 52/52 & 10.33 \\
RVAE$^\ast$ & 0.683 & +0.179 & 52/52 & 4.71 & 0.667 & +0.195 & 50/52 & 4.37 \\
TabPFN-impute$^\ddagger$ & 0.756 & +0.090 & 40/53 & 2.62 & 0.646 & +0.183 & 50/53 & 4.12 \\
\bottomrule
\multicolumn{9}{@{}p{0.72\textwidth}@{}}{\scriptsize $^\ast$Subset with $\rho=0.10$ and all the attributes, one seed. $^\dagger$Tables with at most 64 numeric attributes, one seed. $^\ddagger$Whole grid, one seed. The ranks are computed over 14 methods and 52 tables; DI is not run on the tables with more than 64 numeric attributes. A failure of a method counts as nAUPRC 0.}
\end{tabular}
\end{table*}

\begin{table*}[t]
\centering
\caption{nAUPRC per Mechanism on the Test Tables (Mean over Tables). Left: Whole Grids and All the Seeds. Right: CellPFN and TabPFN-Impute on the Whole Grids with Seed 0. The Upper Block Is the Core Group and the Lower One the External Group}
\label{tab:mech}
\footnotesize
\setlength{\tabcolsep}{5pt}
\begin{tabular}{@{}lccccc|cc@{}}
\toprule
Mechanism & CellPFN & cellMCD & DDC & PANDA & ANCES & CellPFN & TabPFN-impute \\
\midrule
\mech{additive\_gaussian} & 0.762 & 0.415 & 0.338 & 0.359 & 0.287 & 0.761 & 0.680 \\
\mech{coarse\_rounding} & 0.882 & 0.611 & 0.567 & 0.624 & 0.450 & 0.881 & 0.786 \\
\mech{constant\_shift} & 0.889 & 0.513 & 0.423 & 0.540 & 0.351 & 0.887 & 0.775 \\
\mech{replace\_uniform} & 0.849 & 0.486 & 0.403 & 0.470 & 0.358 & 0.847 & 0.743 \\
\mech{sign\_flip} & 0.903 & 0.615 & 0.535 & 0.618 & 0.286 & 0.900 & 0.807 \\
\mech{spike} & 0.989 & 0.790 & 0.760 & 0.780 & 0.609 & 0.989 & 0.907 \\
\mech{swap} & 0.479 & 0.194 & 0.118 & 0.169 & 0.191 & 0.476 & \textbf{0.542} \\
\mech{unit\_error} & 0.941 & 0.662 & 0.647 & 0.420 & 0.277 & 0.940 & 0.804 \\
\midrule
\mech{boundary\_clip} & 0.907 & 0.390 & 0.299 & 0.445 & 0.212 & 0.906 & 0.713 \\
\mech{column\_swap} & 0.667 & 0.470 & 0.427 & 0.381 & 0.183 & 0.664 & 0.105 \\
\mech{cross\_column\_value} & 0.757 & 0.484 & 0.415 & 0.429 & 0.247 & 0.754 & 0.735 \\
\mech{digit\_transposition} & 0.832 & 0.559 & 0.521 & 0.567 & 0.415 & 0.835 & 0.772 \\
\mech{sentinel} & 0.949 & 0.737 & 0.721 & 0.720 & 0.243 & 0.950 & 0.895 \\
\bottomrule
\end{tabular}
\end{table*}

From these results we can point out the following:
\begin{itemize}
\item CellPFN outperforms the cellwise methods of robust statistics and the classical methods for attribute noise by 0.29 to 0.57, in all the tables except two at most. Neither a robust low-rank decomposition (RPCA) nor a better calibrated version of polishing changes this picture.
\item RVAE, the best reference fitted to each table, obtains 0.683 and 0.667 in spite of its explicit indicator for every cell, against 0.862 of CellPFN on the same subset in both grids. LimiX, which imputes each cell without fitting, is 0.24 below TabPFN-impute on that subset.
\item TabPFN-impute is the strongest reference. On the whole core grid, CellPFN is better by 0.090 in 40 of the 53 tables, and by 0.183 in 50 tables on the external one. On the core grid, the difference is larger when only the informative attributes are corrupted (0.147) than when all of them are (0.035). As we can observe in Table~\ref{tab:mech}, CellPFN is better in seven of the eight core mechanisms and in the five external ones. The exception is \mech{swap}, where CellPFN is better in only 19 of 49 tables, and which is also the weakest core mechanism of every method of Table~\ref{tab:mech}.
\item The disadvantage in \mech{swap} is larger than these values show. When the cells that fall back to a spike are left clean, on the subset with seed 0, TabPFN-impute obtains 0.506 against 0.298 of CellPFN, which is better in 7 of 43 tables. A good predictor of each attribute from the others has the advantage when the value is plausible within its attribute and all the evidence comes from the rest of the row.
\item On the contrary, such a predictor fails when the corruption is present in a large fraction of the rows of its own context. In \mech{column\_swap}, where the values of two attributes of a row are exchanged, TabPFN-impute obtains 0.105 against 0.664 of CellPFN, since it learns to predict each swapped value from its partner.
\item With realistic contamination rates of 1\% and 2\%, CellPFN obtains 0.721 against 0.659 of TabPFN-impute, and it is better in 33 of the 53 tables ($p=0.007$). At these rates, TabPFN-impute remains better in \mech{swap}, and most of the difference comes from \mech{column\_swap}.
\end{itemize}

The Friedman test rejects that the methods are equivalent on both grids ($p<0.001$), and CellPFN obtains the best average rank. In its post-hoc comparisons with CellPFN as control, every reference is significantly worse, except TabPFN-impute on the core subset with all the attributes ($p=0.12$), where the difference between both is the smallest (0.035). These conclusions do not depend on how the grid was built. Within each attribute, CellPFN obtains 0.856 and 0.844 on the two grids, slightly above its nAUPRC over the whole table. Most references gain up to 0.22 within the attribute, since part of their deficit comes from ranking clean attributes above corrupted ones. With seed 0, CellPFN remains better than every reference within the attribute by at least 0.13, except TabPFN-impute on the core grid, which reaches its level (0.845 against 0.855, $p=0.15$), so there its advantage comes from scores that are comparable across attributes. Averaging the five networks improves a single network by 0.018 and 0.024 on the two grids, in 53 and 52 tables. On the configurations discarded by the damage screen, it obtains 0.788 and 0.765, against 0.357 and 0.360 of DDC. Finally, when the corrupted values are rounded to the resolution of their attribute, CellPFN loses 0.011 and 0.003 on the two subsets. Section~\ref{S-sec:res-test} of the supplementary material reports these checks.

\subsection{Which Mechanisms the Prior Must Contain}
\label{sec:res-lofo}

The final networks contain every mechanism of the core and external groups in their prior, so the results above measure generalization to new tables. In order to measure generalization to new corruption processes, we have removed each family of Table~\ref{tab:mechanisms} from the prior, together with the parametric mechanisms that are close to it, and we have trained three networks without it. Table~\ref{tab:lofo} compares each of them with the network of CellPFN of the same seed on the mechanisms of the family.

\begin{table}[t]
\centering
\caption{Leave-One-Family-Out on the Test Tables. nAUPRC of the Marginal Detector (Marg.) and of the Single Networks of CellPFN (Net.), Change when the Family Is Removed from the Prior (Mean and Range of Three Seeds), and Tables in which the Network Without the Family Is Worse}
\label{tab:lofo}
\footnotesize
\setlength{\tabcolsep}{1.2pt}
\begin{tabular}{@{}lrrrcr@{}}
\toprule
Mechanism & Marg. & Net. & Change & Range & Worse \\
\midrule
\mech{additive\_gaussian} & 0.289 & 0.740 & $-$0.154 & {\scriptsize $-$0.184, $-$0.128} & 52/52 \\
\mech{spike} & 0.711 & 0.985 & $-$0.053 & {\scriptsize $-$0.074, $-$0.042} & 50/52 \\
\mech{replace\_uniform} & 0.356 & 0.826 & $-$0.024 & {\scriptsize $-$0.035, $-$0.009} & 42/53 \\
\mech{swap} & 0.084 & 0.450 & $-$0.107 & {\scriptsize $-$0.119, $-$0.096} & 47/49 \\
\mech{sentinel} & 0.668 & 0.933 & $-$0.035 & {\scriptsize $-$0.047, $-$0.024} & 40/53 \\
\mech{boundary\_clip} & 0.286 & 0.882 & $-$0.155 & {\scriptsize $-$0.179, $-$0.135} & 48/51 \\
\mech{column\_swap} & 0.385 & 0.625 & $-$0.049 & {\scriptsize $-$0.074, $-$0.019} & 37/52 \\
\mech{cross\_column\_value} & 0.350 & 0.729 & $-$0.013 & {\scriptsize $-$0.028, +0.001} & 36/50 \\
\mech{coarse\_rounding} & 0.522 & 0.863 & $-$0.044 & {\scriptsize $-$0.049, $-$0.037} & 47/51 \\
\mech{unit\_error} & 0.567 & 0.927 & $-$0.034 & {\scriptsize $-$0.040, $-$0.026} & 51/52 \\
\mech{digit\_transposition} & 0.492 & 0.816 & $-$0.021 & {\scriptsize $-$0.034, $-$0.012} & 46/51 \\
\mech{constant\_shift} & 0.380 & 0.855 & $-$0.205 & {\scriptsize $-$0.223, $-$0.189} & 50/50 \\
\mech{sign\_flip} & 0.500 & 0.881 & $-$0.095 & {\scriptsize $-$0.111, $-$0.083} & 51/52 \\
\bottomrule
\end{tabular}
\end{table}

From these results we can point out the following:
\begin{itemize}
\item Removing a family lowers the mean detection of each of its mechanisms, and the only gain in a single seed is that of \mech{cross\_column\_value} (0.001). On the contrary, the detection of the mechanisms of the other families barely changes (pooled differences between $-0.008$ and $+0.002$ with seed 0), except without the additive family, whose small perturbations seem to teach the network to compare each value with the rest of its row ($-0.026$). Therefore, what the networks detect outside the prior is what the rest of the prior teaches them, and not a general notion of anomaly.
\item The mechanisms that produce isolated values far from the rest of their attribute largely transfer from the other families. In particular, \mech{cross\_column\_value}, \mech{digit\_transposition} and \mech{unit\_error} lose between 0.013 and 0.034, and \mech{spike} loses 0.053 but keeps 0.93, far above the 0.71 of the marginal detector.
\item The mechanisms whose corrupted values could also belong to a legitimate table transfer only partially. As Proposition~\ref{prop:signature} anticipates, \mech{swap} loses 0.107 of 0.450, since the other substitutions of the prior teach the network to compare the value with the rest of the row, but with a reference law that is not the marginal of the attribute, and the small perturbations of \mech{additive\_gaussian} lose 0.154 of 0.740. The same happens with the corruptions that create a coherent group of values, such as the atoms of \mech{boundary\_clip} ($-0.155$) and the shifted values of \mech{constant\_shift} ($-0.205$). Without these mechanisms, the atoms and groups of the prior are legitimate, except those that rounding creates, and the network learns to accept them, as Proposition~\ref{prop:tractable} anticipates for the atoms.
\item The detectability of a mechanism from its attribute alone is not enough to predict its transfer. The Spearman correlation between the change and the nAUPRC of the marginal detector over the 13 mechanisms is only 0.32 ($p=0.28$). For instance, a saturated value is a visible mass in the marginal of its attribute, but such a mass can be perfectly legitimate.
\item Without a family in its prior, a network obtains 0.754 on the mechanisms of that family with seed 0, against 0.714 of TabPFN-impute and 0.827 of the network of CellPFN of the same seed on the same configurations. Thus, about two thirds of the advantage of a network over the strongest reference come from the contents of its prior.
\end{itemize}

\begin{figure*}[t]
\centering
\includegraphics[width=0.92\textwidth]{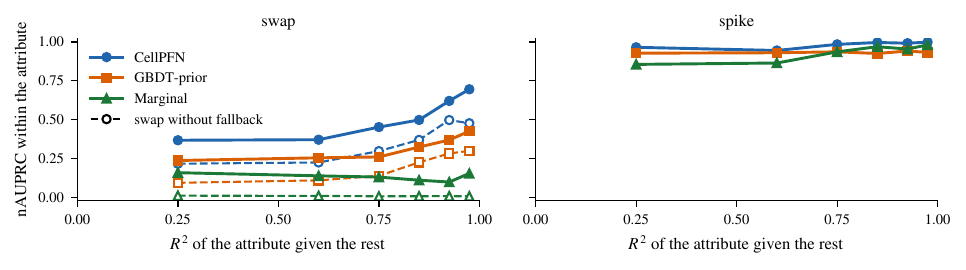}
\caption{nAUPRC within the attribute for \mech{swap} and \mech{spike} ($\rho=0.10$, all the attributes, seed 0) against the cross-validated $R^2$ of the attribute given the rest of the row, averaged in bins of $R^2$ over the 1\,340 numeric attributes of the test tables with a defined $R^2$. Dashed lines: \mech{swap} with the cells that fall back to a spike left clean.}
\label{fig:r2}
\end{figure*}

Proposition~\ref{prop:signature} also predicts how the detection of a marginal-preserving corruption depends on the attribute. In order to check it, we have computed the cross-validated $R^2$ of a gradient boosting model that predicts each numeric attribute of the test tables from the rest of its row, and the nAUPRC within each attribute when \mech{swap} or \mech{spike} are injected with $\rho=0.10$. As we can observe in Fig.~\ref{fig:r2}, the marginal detector does not detect \mech{swap} at any level of $R^2$, and it obtains 0.009 when the cells that fall back to a spike are left clean. However, CellPFN goes from 0.37 in the attributes with $R^2\le0.5$ to 0.70 in those with $R^2>0.95$, and from 0.22 to 0.48 without the spikes. On the contrary, \mech{spike} is detected in every attribute, even by the marginal detector. Therefore, the evidence against a marginal-preserving corruption is the dependence of the attribute on the rest of its row, which explains why \mech{swap} is the weakest core mechanism of the methods of Table~\ref{tab:mech}.

Finally, the design of the point masses of the prior was studied on the development tables and on the model of Proposition~\ref{prop:tractable}. Table~\ref{tab:prior} shows five networks trained with the same architecture and budget on priors that differ in two aspects. The first one is whether the legitimate point masses are absent, imposed on the table after the causal model has been sampled (observed), or generated inside it (structural). The second one is whether the prior contains the external mechanisms, two of which create atoms. The last column is the AUROC of each network when it must decide, in the model of Proposition~\ref{prop:tractable} with $\gamma=0.5$ and $n=1\,024$, whether the zeros of an attribute are legitimate or corrupted.

\begin{table}[t]
\centering
\caption{Design of the Point Masses of the Prior on the Development Tables (nAUPRC, Mean over 20 Tables, One Network per Prior) and AUROC in the Model of Proposition~\ref{prop:tractable}. Ext.: the Prior Contains the External Mechanisms}
\label{tab:prior}
\footnotesize
\setlength{\tabcolsep}{3pt}
\begin{tabular}{@{}llccccc@{}}
\toprule
Masses & Ext. & Core & External & \mech{clip} & \mech{sentinel} & AUROC \\
\midrule
None & No & 0.860 & 0.756 & 0.813 & 0.894 & 0.85 \\
Observed & No & 0.900 & 0.684 & 0.532 & 0.843 & 0.12 \\
Observed & Yes & 0.898 & 0.824 & 0.942 & 0.984 & 0.95 \\
Structural & No & 0.905 & 0.751 & 0.679 & 0.891 & 0.42 \\
Structural & Yes & 0.901 & 0.835 & 0.941 & 0.984 & 1.00 \\
\bottomrule
\end{tabular}
\end{table}

As we can observe in Table~\ref{tab:prior}, a prior with legitimate masses and without corrupting atoms teaches the network to accept point masses. With observed masses, the nAUPRC of \mech{boundary\_clip} falls from 0.813 to 0.532, and in the tractable model the network ranks the two explanations worse than at random. Including the external mechanisms raises the external group by 0.140 with observed masses and by 0.085 with structural ones, in the 20 tables in both cases. Moreover, when a single explanation holds for the whole attribute, only the network whose prior contains both corrupting atoms and masses generated inside the causal model, which is the prior of CellPFN, matches the AUROC of the exact posterior, although with less extreme probabilities. When each zero has its own explanation, every network remains far from it (0.59 for CellPFN against 0.99 with $\gamma=1$), since this regime is essentially absent from the prior. Section~\ref{S-sec:res-prior} of the supplementary material presents this study in detail.

\subsection{Noise Models Outside the Prior and Contribution of the Learner}
\label{sec:res-outside}

Table~\ref{tab:learners} shows the learners trained on a corruption prior and two references on the three groups of mechanisms, and Table~\ref{tab:nm} details the results on each noise model, whose transformations and masks were designed independently of our prior. In order to compare the learners under the same conditions, CellPFN is represented in Table~\ref{tab:learners} by its single networks.

\begin{table}[t]
\centering
\caption{Learners Trained on the Prior (Single Networks) and References Without It (nAUPRC on the Test Tables, Mean over Tables). The Last Column Is the Noise-Model Group with the Corrupted Values Rounded to the Resolution of Their Attribute (Seed 0)}
\label{tab:learners}
\footnotesize
\setlength{\tabcolsep}{4pt}
\begin{tabular}{@{}lrrrr@{}}
\toprule
 & & & Noise & Noise models, \\
Learner & Core & External & models & rounded \\
\midrule
CellPFN, single network & 0.829 & 0.806 & 0.621 & 0.613 \\
Late fusion$^\dagger$ & 0.786 & 0.742 & 0.605 & --- \\
Twin$^\S$ & 0.796 & 0.529 & 0.507$^\dagger$ & --- \\
GBDT-prior$^\dagger$ & 0.736 & 0.652 & 0.658 & 0.392 \\
\midrule
TabPFN-impute$^\ast$ & 0.756 & 0.646 & 0.468 & 0.514 \\
cellMCD & 0.545 & 0.535 & 0.381 & 0.377 \\
\bottomrule
\multicolumn{5}{@{}p{0.95\columnwidth}@{}}{\scriptsize $^\ast$Seed 0, where CellPFN obtains 0.846, 0.828 and 0.648 with its five networks; the rounded values are evaluated on the subset with $\rho=0.10$ and all the attributes, where CellPFN obtains 0.669. $^\dagger$Seed 0, where the single network of CellPFN obtains 0.834, 0.816 and 0.632. $^\S$Its prior does not contain the external mechanisms.}
\end{tabular}
\end{table}

\begin{table}[t]
\centering
\caption{nAUPRC on Each Noise Model of the External Taxonomy (Test Tables, Whole Grid, Seed 0, Mean over Tables). The Best Result of Each Row Is in Bold}
\label{tab:nm}
\footnotesize
\setlength{\tabcolsep}{3pt}
\begin{tabular}{@{}lrrrr@{}}
\toprule
 & & GBDT- & TabPFN- & \\
Noise model & CellPFN & prior & impute & cellMCD \\
\midrule
Symmetric uniform & 0.610 & 0.680 & \textbf{0.692} & 0.386 \\
Symmetric Gaussian & 0.456 & \textbf{0.612} & 0.572 & 0.265 \\
Symmetric interval & 0.096 & \textbf{0.627} & 0.412 & 0.093 \\
Symmetric end & \textbf{0.945} & 0.710 & 0.858 & 0.671 \\
Boundary Gaussian & \textbf{0.647} & 0.606 & 0.085 & 0.225 \\
Row-wise uniform & 0.653 & \textbf{0.705} & 0.081 & 0.313 \\
Row-wise Gaussian & 0.607 & \textbf{0.675} & 0.116 & 0.203 \\
Row-wise permutation & \textbf{0.833} & 0.535 & 0.095 & 0.431 \\
\midrule
Mean$^\dagger$ & 0.648 & \textbf{0.658} & 0.468 & 0.374 \\
Mean, rounded values & \textbf{0.628} & 0.392 & 0.514$^\ast$ & 0.377 \\
\bottomrule
\multicolumn{5}{@{}p{0.9\columnwidth}@{}}{\scriptsize $^\dagger$Mean over the 53 tables of all their configurations, not the mean of the rows. $^\ast$Subset with $\rho=0.10$ and all the attributes, where CellPFN obtains 0.669.}
\end{tabular}
\end{table}

From these results we can point out the following:
\begin{itemize}
\item On the noise-model group, CellPFN obtains 0.648 with seed 0, against 0.374 of cellMCD. TabPFN-impute is the best reference in this group, and CellPFN obtains 0.648 against its 0.468 on the 1\,513 configurations, being better in 42 of the 53 tables. In the three models that corrupt several selected attributes of each selected row together, CellPFN obtains 0.61 to 0.83, whereas TabPFN-impute obtains at most 0.12, since the other selected attributes of the row are also corrupted.
\item On the contrary, TabPFN-impute is better in three of the four models that corrupt independent cells, with 0.692 against 0.610 in the uniform model, 0.572 against 0.456 in the Gaussian one and 0.412 against 0.096 in the interval one. The interval model is not detected by CellPFN, since its values stay close to their original value and no mechanism of the prior resembles it. Thus, a predictor from the rest of the row finds part of the evidence that CellPFN does not weigh.
\item The same prior turns a gradient boosting model on cell features into a detector that is better than the robust and classical methods, and on the noise-model group GBDT-prior obtains 0.658, at the level of CellPFN with the same seed (0.648, $p=0.90$) and of its single network (0.632, $p=0.67$). However, when the corrupted values are rounded to the resolution of their attribute, GBDT-prior falls to 0.392, whereas CellPFN obtains 0.628 with its five networks, since GBDT-prior receives the number of significant digits of the cell and it has learned that a value outside the grid of its attribute is corrupted. Therefore, the order of two detectors can depend on whether the injected values have a resolution that the attribute never shows, which should be controlled when a benchmark is built.
\item The access of the scorer to the value of the cell together with the rest of the table seems to matter more than the supervision. The late-fusion network, which has the prior and the corruption labels of CellPFN, obtains 0.786 on the core grid, at the level of the unsupervised twin and 0.049 below the network of CellPFN of the same seed, which is better in 49 of the 53 tables.
\end{itemize}

\subsection{Decisions and Consequences of Repairing}
\label{sec:res-decisions}

\begin{table}[t]
\centering
\caption{Decisions of Each Method with Its Own Rule on the Test Tables (Seed 0, Mean over Tables): Flagged Cells, Precision, Recall and $F_1$}
\label{tab:decisions}
\footnotesize
\setlength{\tabcolsep}{3pt}
\begin{tabular}{@{}llrrrr@{}}
\toprule
Grid & Method & Flag.\,(\%) & Prec. & Rec. & $F_1$ \\
\midrule
\multirow{4}{*}{Core} & CellPFN & 9.4 & 0.79 & 0.82 & 0.77 \\
 & cellMCD & 14.4 & 0.43 & 0.71 & 0.46 \\
 & DDC & 10.9 & 0.47 & 0.64 & 0.48 \\
 & TabPFN-impute & 8.1 & 0.71 & 0.79 & 0.72 \\
\midrule
\multirow{4}{*}{External} & CellPFN & 10.9 & 0.79 & 0.81 & 0.76 \\
 & cellMCD & 14.6 & 0.44 & 0.65 & 0.44 \\
 & DDC & 11.1 & 0.47 & 0.58 & 0.46 \\
 & TabPFN-impute & 7.2 & 0.66 & 0.65 & 0.61 \\
\midrule
\multirow{4}{*}{Low rates} & CellPFN & 3.4 & 0.68 & 0.74 & 0.65 \\
 & cellMCD & 10.9 & 0.19 & 0.66 & 0.22 \\
 & DDC & 8.2 & 0.21 & 0.64 & 0.25 \\
 & TabPFN-impute & 3.4 & 0.42 & 0.80 & 0.52 \\
\bottomrule
\end{tabular}
\end{table}

On new tables drawn from the prior, the probabilities of CellPFN are calibrated, with an expected calibration error of 0.003. Table~\ref{tab:decisions} shows the decisions of CellPFN with the threshold of 0.5 and those of DDC, cellMCD and TabPFN-impute with their own cutoff. On the core and external grids, CellPFN and DDC flag a similar fraction of the cells and cellMCD flags 14\% to 15\%, but the precision of CellPFN is 0.79 instead of 0.43 to 0.47, and its $F_1$ is 0.76 to 0.77 against 0.44 to 0.48. TabPFN-impute takes better decisions than both, with an $F_1$ of 0.72 and 0.61 on the two grids, but CellPFN remains better. With contamination rates of 1\% and 2\%, CellPFN flags 3.4\% of the cells, whereas DDC and cellMCD keep flagging 8\% to 11\% and their precision falls to 0.2, and TabPFN-impute keeps a high recall (0.80) but its precision falls to 0.42. On the other hand, the same probabilities are overconfident on the real tables. The cells to which CellPFN gives a probability between 0.4 and 0.6 are corrupted in only 11\% to 15\% of the cases on the core grid, and the mean probability of a table overestimates its contamination, with 0.128 against a true rate of 0.081 on the core grid and 0.068 against 0.016 with the rates of 1\% and 2\%. Therefore, the calibration of CellPFN is a property of its prior, and it is lost where the real tables differ from it.

The limits of the threshold appear on the tables without any injection. On the clean training part of the test tables, CellPFN flags a median of 0.2\% of the cells, but 3.0\% on average and up to 33\% in one table. Please note that these rates are not specific to CellPFN, since DDC and cellMCD flag 7.5\% and 9.5\% of the cells on average. The false positives depend on the training run, which averaging the networks removes, or come from legitimate point masses that look like saturated or coded values and from tables whose structure the prior does not cover, such as time-series features. Therefore, a good ranking can be used to prioritize the revision of the cells, whereas correcting them automatically is risky in the tables outside the prior.

The consequences for downstream learners agree with this analysis. When the flagged cells are repaired with the repair distribution of CellPFN, the median gain over the core configurations is 0.000 for TabPFN, 0.002 for CatBoost and 0.037 for the perceptron, and $-0.001$, 0.000 and 0.022 over the external ones. An oracle that knows the corrupted cells gains 0.005, 0.009 and 0.045 on the core grid. The mean gains on the core grid are lower, since the $R^2$ of the learners becomes unstable or diverges after the repair of two tables (Section~\ref{S-sec:res-utility}). Thus, the detection is useful for the learners that are sensitive to attribute noise, whereas robust learners barely benefit from any cleaning, as previous studies have found~\cite{li2021cleanml}.

As an illustrative case with real noise, we have applied the detectors to two tables with known errors. The first one is the Pima Indians diabetes table, which belongs to the development pool and in which 10.6\% of the numeric cells are missing values stored as zero~\cite{hua2007disguised}. As we can observe in Table~\ref{tab:pima}, TabPFN-impute, DDC and cellMCD find the rare zeros of glucose, blood pressure and body mass index, but not the frequent ones of skin fold and insulin, which they model as one more mode of the attribute. CellPFN ranks them well (nAUPRC of 0.72), but it does not flag any of them, since four of its five networks accept the frequent zeros as legitimate, which is the ambiguity of Proposition~\ref{prop:tractable} on a real table. The second one is \texttt{movies\_1} of the Raha benchmark~\cite{mahdavi2019raha}, in which 379 of its 35\,726 numeric cells (1.1\%) differ from a clean version. No method separates them (nAUPRC of at most 0.01), since they are conflicts between sources, such as one year or two minutes, with medians of 0.04 to 0.7 standard deviations of their attributes.

\begin{table}[t]
\centering
\caption{Real Errors in the Pima Table: Impossible Zeros (10.6\% of the Numeric Cells). Ranges over the Five Single Networks of CellPFN}
\label{tab:pima}
\footnotesize
\setlength{\tabcolsep}{4pt}
\begin{tabular}{@{}lccc@{}}
\toprule
Detector & nAUPRC & Flagged & Recall \\
\midrule
CellPFN & 0.72 & 0\% & 0.00 \\
Single networks & $-$0.03 to 0.98 & 0\% to 10.5\% & 0.00 to 0.98 \\
TabPFN-impute & $-$0.01 & 3.4\% & 0.06 \\
DDC & 0.07 & 8.7\% & 0.08 \\
cellMCD ($\alpha=0.5$) & 0.00 & 10.4\% & 0.08 \\
\bottomrule
\end{tabular}
\end{table}

Regarding the cost, CellPFN takes a median of 1.0 seconds per configuration on an RTX 5090 GPU, against 34 seconds of TabPFN-impute on the same GPU. Sections~\ref{S-sec:res-decisions} to~\ref{S-sec:res-cost} of the supplementary material give the details.

\section{Discussion and Limitations}
\label{sec:discussion}

The results show that a detector trained only on an explicit prior over clean tables and corruption processes detects attribute noise in the numeric cells of real tables that it has never seen, and that the contents of the prior decide what it can detect. We must point out the following limitations:
\begin{itemize}
\item The coverage of the prior matters in the way that Proposition~\ref{prop:signature} predicts. Corruptions with a marginal signature largely transfer from other mechanisms, whereas plausible corruptions, such as small perturbations, shifts or values copied from other rows, must be in the prior. Therefore, the prior should be extended when the corruption processes of a domain are known to be plausible rather than extreme.
\item When the corrupted value is plausible within its attribute, as in \mech{swap} and in the noise models that perturb independent cells, a predictor of each attribute from the others is better than CellPFN, and no method detects these corruptions well in the attributes that are weakly predictable from the rest of their row.
\item The proposal is limited to numeric cells. On the categorical cells of the test tables, CellPFN is not significantly better than the frequency of each category, and the best prior with dependent categorical attributes that we have studied, on a separate pool of 17 tables, obtains 0.522, at the level of a gradient boosting classifier per attribute (0.510) and below TabPFN-impute (0.615), as Section~\ref{S-sec:categorical} of the supplementary material shows. Detecting a corrupted category requires predicting it from the rest of the row, which is the task that a predictor per attribute solves.
\item The threshold of 0.5 is the Bayes decision under the prior, and it does not transfer to every real table. Thus, a user should inspect the fraction of flagged cells per attribute before repairing. Moreover, legitimate and corrupting point masses are not identifiable without information outside the table, so the knowledge of the domain, such as the impossibility of a zero, should be given to the method as declared missing values.
\item The evidence of this work comes from noise injected into real tables, and the two cases with real noise are only illustrative.
\end{itemize}

\section{Concluding Remarks}
\label{sec:conclusions}

In this paper, we have formulated the detection of attribute noise in numeric cells as amortized Bayesian inference under an explicit prior over clean tables and corruption processes, and we have studied what this prior must contain. First, we have shown that the corruptions that keep the marginal law of an attribute can only be detected through its dependence on the rest of the row, and that legitimate and corrupting point masses can only be told apart through descendants of the attribute or restrictions of the prior. Then, we have trained CellPFN on a prior designed accordingly, and we have compared it with fourteen references on 53 test tables and three groups of mechanisms.

CellPFN has obtained a nAUPRC of 0.847 and 0.830 on the core and external grids, better than every reference, and 0.648 against 0.468 of TabPFN-impute on the noise models of an external taxonomy with seed 0. The networks trained without each family of mechanisms have shown that isolated extreme values largely transfer from the rest of the prior, whereas plausible corruptions, such as \mech{additive\_gaussian}, \mech{swap}, \mech{boundary\_clip} or \mech{constant\_shift}, must be in it. We must point out that TabPFN used as an imputer is better when the corrupted value is plausible within its attribute, and that repairing the flagged cells only helps the learners that are sensitive to attribute noise.

On the other hand, this work presents new challenges that could be extended in future work. The prior could include the interval and row-wise models of the external taxonomy, the learner could receive declared domain knowledge as an input, and the transfer of the decision threshold could be addressed by estimating at inference time whether a table is covered by the prior~\cite{schmitt2023misspecification}.

\section*{Code and Data Availability}

The code of the prior, the learners, the reimplemented references and the evaluation protocol is available at \url{https://github.com/JLuengo/CellPFN}, together with the trained weights and the lists of tables and configurations. All the datasets are publicly available in OpenML, and \texttt{movies\_1} in the Raha benchmark~\cite{mahdavi2019raha}.

\section*{Acknowledgments}

This work was supported by the Spanish Ministry of Science, Innovation and Universities under the grants \mbox{PID2023-150070NB-I00} and \mbox{PID2025-170986NA-I00}, funded by \mbox{MICIU/AEI/}\allowbreak\mbox{10.13039/501100011033}. This research is part of the project ``Thematic Center on Mountain Ecosystem \& Remote sensing, Deep learning-AI e-Services University of Granada-Sierra Nevada'' (LifeWatch-2019-10-UGR-01), which has been co-funded by the Ministry of Science and Innovation through the FEDER funds from the Spanish Pluriregional Operational Program 2014-2020 (POPE), LifeWatch-ERIC action line. 
Generative AI tools assisted in translating the text. The author has reviewed and verified the content and takes full responsibility for it.

\clearpage
\makeatletter
\setcounter{section}{0}\setcounter{subsection}{0}\setcounter{table}{0}\setcounter{figure}{0}
\setcounter{equation}{0}\setcounter{footnote}{0}\setcounter{proposition}{0}\setcounter{observation}{0}\setcounter{definition}{0}
\renewcommand{\thesection}{S\arabic{section}}
\renewcommand{\thetable}{S\arabic{table}}
\renewcommand{\thefigure}{S\arabic{figure}}
\renewcommand{\theequation}{S\arabic{equation}}
\def\theHsection{S\arabic{section}}\def\theHsubsection{\theHsection.\arabic{subsection}}
\def\theHsubsubsection{\theHsubsection.\arabic{subsubsection}}
\def\theHtable{S\arabic{table}}\def\theHfigure{S\arabic{figure}}\def\theHequation{S\arabic{equation}}
\def\theHproposition{S\arabic{proposition}}\def\theHobservation{S\arabic{observation}}
\renewcommand{\citeform}[1]{S#1}
\renewcommand{\@biblabel}[1]{[S#1]}
\makeatother
\markboth{Preprint under review. Submitted to the IEEE for possible publication, not yet accepted}{Luengo: Supplementary Material}
\twocolumn[{\vspace*{1.5em}\centering\sffamily\LARGE Supplementary Material of ``Handling Numeric Attribute Noise\\in Tables with a Corruption Prior''\par\vspace{1em}\large Juli\'an~Luengo\par\vspace{2em}}]
\pdfbookmark[0]{Supplementary Material}{supp}
This document contains the complete description of the prior and of the learners, the proofs, the details of the experimental framework and the complete results of the paper. Sections~\ref{S-sec:method} to~\ref{S-sec:results} follow the structure of the paper, Section~\ref{S-sec:tabpfn-full} extends the comparison with TabPFN-impute, RPCA and the quantile version of polishing to the whole grids, Section~\ref{S-sec:stats} reports the Friedman test, and Section~\ref{S-sec:categorical} summarizes the study on categorical attributes.

\section{CellPFN: Amortized Detection under a Corruption Prior}
\label{S-sec:method}

This section gives the complete description of the proposal: the formulation, the priors, the analysis of what the prior must contain with its proofs, and the learners trained on the prior.

\subsection{Formulation}
\label{S-sec:method-formulation}

The prior is a generative process that draws a clean table $X$, a mask $M$ and replacement values $Z$, and returns $\Xt$ by~(\ref{eq:model}) of the paper. Given a new observed table, the quantities of interest are the posterior marginals $\pi_{ij}=P(M_{ij}=1\mid\Xt)$ and the repair posteriors $p(X_{ij}\mid \Xt, M_{ij}=1)$ under that prior. We approximate both with a learner $q_\theta$ that receives the observed table and returns, for every cell, a probability $\hat\pi_{ij}$ and, optionally, a predictive distribution $\hat p_{ij}$ for its clean value. The parameters are obtained by minimizing the expected loss over tables drawn from the prior:
\begin{equation}
\mathcal{L}(\theta) = \frac{\mathbb{E}\big[\sum_{O} \ell(M_{ij}, \hat\pi_{ij})\big]}{\mathbb{E}\,|O|} - \lambda_r\,\frac{\mathbb{E}\big[\sum_{C} \log \hat p_{ij}(X_{ij})\big]}{\mathbb{E}\,|C|},
\label{S-eq:loss}
\end{equation}
where the sums run over the cells $(i,j)$ of each set, $\ell$ is the binary cross-entropy, $O$ is the set of observed cells and $C$ is the set of corrupted cells. In practice, each term is the ratio of its sums over all the cells of a batch of tables, which is a stochastic approximation of~\eqref{S-eq:loss} whose denominators are common to all the tables of the batch, so the tables with fewer corrupted cells are not favored, and the clean tables of the prior only contribute to the first term. Since the binary cross-entropy is a proper scoring rule, the minimizer of the first term over all functions of $\Xt$ is the posterior marginal of the prior~\cite{S-muller2022pfn}. In the same way, the second term is minimized by the repair posterior. On the other hand, a learner whose output for a cell is restricted to a function of part of the table approximates the posterior given that part, for instance given the cell and a fixed set of features of its row and its attribute. We use this property in Section~\ref{S-sec:method-learners} to train several learners on the same prior, in order to separate what the prior contributes from what the learner contributes.

A cell is flagged when $\hat\pi_{ij}>0.5$, which is the Bayes decision under equal costs for false positives and false negatives. Please note that this threshold is not tuned on any table, and its meaning holds to the extent that the prior matches the data, which we analyze in Section~\ref{S-sec:res-decisions}.

\subsection{Prior over Clean Tables}
\label{S-sec:method-clean}

Each clean table is generated from a random structural causal model (SCM) over $d$ nodes, whose columns are presented in a random order. Each node has, with probability $e \sim \mathcal{U}(0.2,0.8)$, an edge from each earlier node, with at most five parents. Roots are drawn from a normal, uniform, log-normal, bimodal or exponential law. Every other node is $x_j = f_j(\mathrm{pa}_j) + \varepsilon_j$, where $f_j$ is linear (probability 0.30), a random one-hidden-layer perceptron with $\tanh$, rectified or sine activation (0.45), or a random regression tree of depth 2 to 4 (0.25). The ratio between the noise and the signal is log-uniform in $[0.05, 0.8]$.

On top of the SCM, we add four elements that make clean tables look like real ones. They act as hard negatives, since they belong to the clean table, and their cells are only labeled as corrupted where a mechanism later changes them:
\begin{itemize}
\item Heavy-tailed attributes, obtained as Student-$t$ scale mixtures (probability 0.15 per numeric attribute), and a rare subpopulation of 0.5\% to 3\% of the rows shifted by 3 to 6 standard deviations in half of the attributes (probability 0.3 per table).
\item Categorical attributes (probability 0.2 per attribute), obtained by discretizing the node into 2 to 24 categories with random nominal codes.
\item Raw units. Each numeric attribute receives a log-uniform scale in $[10^{-2},10^{4}]$, a positive support with probability 0.4, and a finite recording precision with probability 0.3, so that unit errors, sign flips or digit transpositions act on realistic magnitudes.
\item Legitimate point masses, in which 5\% to 80\% of the rows take the value zero or the minimum of the attribute. Each numeric node after the first one becomes, with probability 0.15, a hurdle driven by an earlier node of the SCM, and each numeric attribute that is not a hurdle is left-censored with probability 0.15, which affects only the observation. Thus, about 28\% of the numeric attributes have a mass, and about half of the masses are hurdles. The hurdles are generated inside the causal model, so that the descendants of the attribute receive the atom as input. Section~\ref{S-sec:method-atoms} explains why this choice matters.
\end{itemize}
During training, $n$ is log-uniform in $[64,512]$ and $d$ is uniform in $\{3,\dots,64\}$.

\subsection{Prior over Corruption Processes}
\label{S-sec:method-corruption}

With probability 0.1 a table is left clean. Otherwise, a global rate $\rho \sim \mathrm{Beta}(1.5,12)$, truncated at 0.4, is drawn together with the fraction of affected attributes, $\mathrm{Beta}(2,1)$, and a heterogeneous rate for each affected attribute, so that some attributes are much noisier than others. The mask combines one or two of four structures, which are independent cells (probability 0.55), cells whose probability depends on their own value (0.15), groups of rows corrupted in several attributes (0.15), as a faulty batch or sensor would do, and subgroups of rows selected by a condition on another attribute (0.15). Between one and four numeric mechanisms are activated in each table with Dirichlet weights, and with the structured masks each attribute is assigned a single mechanism. When a mechanism would leave a value almost unchanged (by less than $0.25s$, or exactly for \mech{swap}, \mech{sentinel}, \mech{boundary\_clip} and \mech{cross\_column\_value}), it falls back to a spike, both in the prior and in the injections of the experiments. In a prior without spikes, such as those of the leave-one-family-out study, these cells are left clean instead. Please note that \mech{swap} draws with replacement from the attribute, so in a continuous attribute its value repeats the value of another row. Finally, with probability 0.3 the table receives missing values, completely at random or depending on another attribute, which the network receives as known missing cells.

Table~\ref{S-tab:mechanisms} lists the mechanisms. The eight mechanisms of the core grid and the five of the external grid are those injected in the experiments. The external mechanisms were chosen before the experiments from external error taxonomies, and the six parametric families are used only for training. Please note that, for the final network, the external mechanisms are part of the prior, so its results on them do not measure generalization to unseen mechanisms. For that purpose, we use the networks trained without them and without each family of mechanisms, together with the noise models of Table~\ref{S-tab:noisemodels} (Section~\ref{S-sec:res-outside}).

\begin{table*}[t]
\centering
\caption{Corruption Mechanisms of the Prior. Core and External Are the Two Groups Injected in the Experiments; the Parametric Families Are Used Only for Training. $s$ Denotes a Robust Scale of the Attribute.}
\label{S-tab:mechanisms}
\footnotesize
\begin{tabular}{@{}llp{7.9cm}l@{}}
\toprule
Group & Mechanism & Effect on a corrupted cell & Source \\
\midrule
\multirow{8}{*}{Core} & \mech{replace\_uniform} & Uniform value over the range between the percentiles 1 and 99 of the attribute, extended by half of its width on each side & --- \\
 & \mech{swap} & Value of the same attribute taken from another row (marginally invisible, up to repeated values) & --- \\
 & \mech{additive\_gaussian} & $x + \tau s\,\varepsilon$, $\tau$ log-uniform in $[0.5,5]$ & --- \\
 & \mech{spike} & $x \pm \kappa s$, $\kappa \in [5,30]$ & --- \\
 & \mech{unit\_error} & $x \cdot 10^{\pm k}$, $k\in\{1,2,3\}$ & --- \\
 & \mech{sign\_flip} & $-x$ & --- \\
 & \mech{constant\_shift} & $x \pm \delta$, with one offset $\delta$ of 1.5 to 5 $s$ and one sign per attribute & --- \\
 & \mech{coarse\_rounding} & Value rounded to one significant figure & --- \\
\midrule
\multirow{5}{*}{External} & \mech{digit\_transposition} & Two adjacent significant digits exchanged & BART typos~\cite{S-arocena2015bart} \\
 & \mech{sentinel} & Code of the attribute such as $0$, $-1$, $-99$ or $9999$ (disguised missing value) & Jenga, BART~\cite{S-schelter2021jenga,S-arocena2015bart} \\
 & \mech{column\_swap} & Each selected attribute exchanges its values with a random partner numeric attribute in the selected rows (both cells corrupted). The partner may lie outside the selected attributes, and when two exchanges touch the same cell the last one prevails, so a row can contain the same value twice & Jenga~\cite{S-schelter2021jenga} \\
 & \mech{cross\_column\_value} & Value drawn from the domain of another attribute & BART~\cite{S-arocena2015bart} \\
 & \mech{boundary\_clip} & Saturation at the 1\% or 99\% quantile of the attribute & Sensor saturation \\
\midrule
\multirow{6}{*}{\shortstack[l]{Parametric\\families}} & \mech{affine\_distortion} & $a x + b$ per attribute (miscalibration) & --- \\
 & \mech{monotone\_warp} & Nonlinear monotone response around the median & --- \\
 & \mech{multiplicative\_noise} & $x \exp(\tau\varepsilon)$ & --- \\
 & \mech{heavy\_tail\_noise} & $x + \tau s\, t_\nu$, $\nu \in \{1,2,3\}$ & --- \\
 & \mech{random\_quantization} & Rounding to a random grid step & --- \\
 & \mech{drift} & Offset that grows along the rows of the corrupted block & --- \\
\midrule
Categorical & \mech{cat\_uniform}, \mech{cat\_confusion} & Random other category, or systematic confusion $c \mapsto \sigma(c)$ & --- \\
\bottomrule
\end{tabular}
\end{table*}

\subsection{What the Prior Must Contain}
\label{S-sec:method-contents}

A learner trained on the prior can only be expected to detect, on a real table, the corruptions whose evidence it has learned to use. In this section we analyze two properties of the corruption that determine which evidence is available. The first one is whether the corrupted values keep the marginal law of their attribute, and the second one is whether they create point masses that a legitimate mechanism could also create.

\subsubsection{Marginal Signatures and Marginal-Preserving Corruptions}
\label{S-sec:method-signatures}

We say that a mechanism has a marginal signature in attribute $j$ when the law of its corrupted values differs from the marginal law of the attribute, as happens with values outside its range, a new atom or a different order of magnitude. On the other hand, a mechanism is marginal-preserving when its corrupted values follow the marginal law of the attribute, as when a value is taken from another row of the same attribute (\mech{swap}). The following result shows what each type requires from a detector.

\begin{proposition}[Marginal-preserving corruptions]
\label{S-prop:signature}
Let the rows of $X$ be independent with law $P$, and let each cell of attribute $j$ be corrupted independently of the values with probability $\rho\in(0,1)$, by replacing $X_{ij}$ with an independent draw $Z_{ij}$ from the marginal law $P_j$ of the attribute.
\begin{enumerate}
\item Any score that depends only on the observed attribute $\Xt_{\cdot j}$ is independent of $M_{\cdot j}$, so its area under the ROC curve (AUROC) for the cells of attribute $j$ has expectation $1/2$.
\item If the other cells of row $i$ are clean and $P$ is known, then $\pi_{ij}=\rho/(\rho+(1-\rho)\Lambda_{ij})$, where $\Lambda_{ij}=p(\Xt_{ij}\mid \Xt_{i,-j})/p_j(\Xt_{ij})$ is the ratio between the conditional and the marginal densities of the observed value. Moreover,
\begin{multline}
\mathbb{E}[\log\Lambda_{ij}\mid M_{ij}=0]-\mathbb{E}[\log\Lambda_{ij}\mid M_{ij}=1] \\
= I(X_j;X_{-j}) + D(P_j\otimes P_{-j}\,\|\,P),
\end{multline}
where $I$ is the mutual information and $D$ the Kullback-Leibler divergence, and both terms vanish if and only if $X_j$ is independent of the rest of the row. If $P$ is Gaussian, this difference equals $R^2_j/(1-R^2_j)$, where $R^2_j$ is the coefficient of determination of $X_j$ given $X_{-j}$.
\end{enumerate}
\end{proposition}
\begin{proof}
(i) Every observed cell of attribute $j$ follows $P_j$ whether it is corrupted or not, and the cells are independent across rows and independent of the mask, so the whole observed attribute is independent of $M_{\cdot j}$. (ii) Given that the rest of the row is clean, a corrupted cell is independent of it, so $P(M_{ij}=1\mid \Xt_{i\cdot}) \propto \rho\, p_j(\Xt_{ij})\,p(\Xt_{i,-j})$ and $P(M_{ij}=0\mid \Xt_{i\cdot}) \propto (1-\rho)\, p(\Xt_{ij},\Xt_{i,-j})$, which gives the expression of $\pi_{ij}$. Under $M_{ij}=0$ the pair $(\Xt_{ij},\Xt_{i,-j})$ follows $P$, and the expectation of $\log\Lambda_{ij}$ is $I(X_j;X_{-j})$. Under $M_{ij}=1$ it follows $P_j\otimes P_{-j}$, and the expectation is $-D(P_j\otimes P_{-j}\|P)$. Both quantities are zero if and only if $P=P_j\otimes P_{-j}$. In the Gaussian case, with standardized $X_j$ and $X_j\mid X_{-j}\sim\mathcal{N}(\mu_j(X_{-j}),1-R^2_j)$, we have $I=-\frac{1}{2}\log(1-R^2_j)$ and $D=\frac{1}{2}\log(1-R^2_j)+R^2_j/(1-R^2_j)$, since $\mathbb{E}[(X_j-\mu_j(X_{-j}))^2]=1+R^2_j$ when $X_j$ is drawn independently of $X_{-j}$.
\end{proof}

Proposition~\ref{S-prop:signature} has two consequences for the prior. First, a marginal-preserving corruption is invisible to any detector that looks only at the attribute, and the evidence against it is the ratio $\Lambda_{ij}$, which compares the value with what the rest of the row predicts. A learner learns to weigh this evidence only if its prior contains corruptions that require it, although not necessarily the marginal-preserving ones. If the only substitution of the prior replaces the value with an independent draw from another law $q_j$, the same argument gives a posterior that depends on $p(\Xt_{ij}\mid \Xt_{i,-j})/q_j(\Xt_{ij})$, which differs from $\Lambda_{ij}$ in the factor $p_j(\Xt_{ij})/q_j(\Xt_{ij})$. Therefore, we expect a partial transfer to the marginal-preserving corruptions, which grows as the substitutions of the prior approach the marginal law, and the full use of $\Lambda_{ij}$ requires them in the prior. On the other hand, the mechanisms with a marginal signature can be recognized from the attribute alone, and many of them share the same signature, such as values far from the bulk of the attribute or a value repeated in many cells. Thus, a learner trained on some of them can recognize the others. Second, the detectability of a marginal-preserving corruption grows with the dependence of the attribute on the rest of the row. It vanishes for the attributes that are independent of the rest of the row, which are the predictive but unpredictable attributes of Yang et al.~\cite{S-yang2004unpredictable}. Section~\ref{S-sec:res-outside} tests both predictions, that is, the transfer of each family of mechanisms when it is removed from the prior, and the relation between the detection of \mech{swap} and $R^2_j$ on real tables.

\subsubsection{Legitimate Point Masses and Corrupting Atoms}
\label{S-sec:method-atoms}

Many real attributes have point masses: counts with many zeros, concentrations below a detection limit, or coordinates normalized to a bounded range. Many corruptions also create point masses, such as missing values stored as codes~\cite{S-pearson2006disguised}, saturated sensors or default values. A detector must decide whether an atom that covers many cells is legitimate or not. The following results show when the table itself contains the information needed to decide it.

Let $a$ be a value taken by attribute $j$ on a set of rows $A$. We consider two explanations. Under $L$ the atom is legitimate, that is, $X_{ij}=a$ for $i\in A$. Under $C$ the atom is a corruption, that is, $M_{ij}=1$ and $Z_{ij}=a$ for $i\in A$, whereas $X_{ij}$ took other values.

\begin{observation}[Observational equivalence]
\label{S-obs:equivalence}
For any explanation $C$, with any clean law and any mask, there is an explanation $L$ that differs from $C$ only in the cells of the atom and that induces the same law of $\Xt$. Therefore, without restrictions on the class of clean laws, no procedure based only on $\Xt$ distinguishes $L$ from $C$, and under any prior the posterior odds of $C$ against $L$ are the prior odds multiplied by the ratio of the marginal likelihoods that the prior assigns to $\Xt$ under each explanation.
\end{observation}

Indeed, let $X'$ be equal to $\Xt$ in the cells of the atom and to $X$ elsewhere, and let $M'$ be equal to $M$ except in the cells of the atom, where it is zero. Then $(1-M')\odot X' + M'\odot Z = \Xt$ for every realization, so the explanation with clean table $X'$ and mask $M'$ is of type $L$ and produces exactly the same observed table. This is an instance of the general fact that the components of a mixture are not identifiable without restrictions on them. In the case of label noise, this problem is resolved by assuming that the clean distributions are mutually irreducible~\cite{S-scott2013mutual}. Please note that Observation~\ref{S-obs:equivalence} does not state that every posterior equals the prior. It states that the answer is fixed by the prior, and not by evidence that separates the explanations, unless the prior restricts how legitimate and corrupting atoms can arise. The next result shows which restrictions the table can exploit in a tractable model whose parameters are unknown.

Let $W\sim\mathcal{N}(0,1)$ be an observed attribute and $V=\mu+W+\eta$, with $\eta\sim\mathcal{N}(0,1)$, the clean value of attribute $j$ where it is not an atom. Row $i$ belongs to the atom with probability $\sigma(\alpha+\beta_E W_i)$, where $\sigma$ is the logistic function and $\beta_E\in\{\beta_L,\beta_C\}$ depends on the explanation. The observed value is $\Xt_{ij}=0$ on the atom and $V_i$ elsewhere. A child $Y=\gamma X^{\mathrm{clean}}_{j}+\epsilon$, with $\epsilon\sim\mathcal{N}(0,1)$, depends on the clean value, which is $0$ on the atom under $L$ and $V_i$ under $C$. The parameters $\theta=(\mu,\gamma,\alpha,\beta_L,\beta_C)$ are unknown and have a prior with a density, and the explanation $E\in\{L,C\}$ has prior probability $P(C)\in(0,1)$, independently of $\theta$.

\begin{proposition}[Identification in the tractable model]
\label{S-prop:tractable}
Consider the column regime, in which a single explanation $E$ holds for the whole attribute, and let $\mathcal{D}_n$ be $n$ observed rows $(W_i,\Xt_{ij},Y_i)$.
\begin{enumerate}
\item If the prior gives probability zero to $\gamma=0$, then $P(C\mid\mathcal{D}_n)\to \mathbb{1}\{E=C\}$ almost surely as $n$ grows, for almost every value of $(E,\theta)$ under the prior.
\item If $\gamma=0$ is known, the law of a row depends on the explanation only through $\beta_E$. If, moreover, $(\mu,\alpha)$ is independent of $(\beta_L,\beta_C)$ under the prior, and the prior densities $\pi_L$ and $\pi_C$ of $\beta_L$ and $\beta_C$ are continuous and positive at the true value $b$ of $\beta_E$, then $P(C\mid\mathcal{D}_n)\to P(C)\pi_C(b)/(P(C)\pi_C(b)+P(L)\pi_L(b))$ almost surely.
\end{enumerate}
In the mixed regime, in which each row of the atom has its own explanation drawn independently, the posterior probability that row $i$ is corrupted given $\theta$ depends only on $(W_i,Y_i)$, so the Bayes error with known parameters is a positive constant that does not decrease with $n$, and it bounds below the error of any procedure that does not know them.
\end{proposition}
\begin{proof}
(i) By Doob's theorem~\cite{S-ghosal2017fundamentals}, the posterior of a function of the parameter is consistent at almost every value of the parameter under the prior if that function is identified by the law of the rows. We show that $(E,\mu,\gamma,\alpha,\beta_E)$ is identified, whereas the coefficient of the other explanation does not enter the likelihood. The rows outside the atom identify $\mu$, since $V\mid W\sim\mathcal{N}(\mu+W,1)$, and $\gamma$, since $Y\mid V\sim\mathcal{N}(\gamma V,1)$ under both explanations. The probability of belonging to the atom given $W$ identifies $\alpha$ and $\beta_E$. On the atom, $Y\mid W\sim\mathcal{N}(0,1)$ under $L$ and $Y\mid W\sim\mathcal{N}(\gamma(\mu+W),\gamma^2+1)$ under $C$, which differ whenever $\gamma\neq 0$, so $E$ is identified. (ii) If $\gamma=0$ is known, then $Y$ is independent of the rest of the row under both explanations, and the likelihood of $\mathcal{D}_n$ is the same function of $(\mu,\alpha,\beta_E)$ under $L$ and under $C$. Since $(\mu,\alpha)$ has the same prior under both explanations, the two marginal likelihoods differ only in the prior density of $\beta_E$, and their ratio tends to $\pi_C(b)/\pi_L(b)$ by the Laplace approximation, since the likelihood concentrates at the true value. Please note that, if $\gamma$ is unknown and its true value is zero, the rows of the atom also inform about $\gamma$ under $C$, and the ratio of the marginal likelihoods contains two additional factors, one that tends to a constant and one that stays bounded in probability without converging. Thus, the posterior does not recover the true explanation in that case either, although it does not converge to a fixed value. In the mixed regime the explanations are independent across rows, and so are the rows given $\theta$, so the posterior of the explanation of row $i$ depends only on that row and on $\theta$.
\end{proof}

Proposition~\ref{S-prop:tractable} gives two sources of information with different strengths. A descendant that depends on the clean value of the attribute identifies the explanation within this model without any assumption on the values of its parameters. This descendant plays the role of a shadow variable in the identification of data missing not at random~\cite{S-miao2016shadow}, since it is associated with the clean value and, given it, it is independent of whether the cell belongs to the atom. It is also the same kind of evidence that Hua and Pei~\cite{S-hua2007disguised} use when they compare the rows of a disguise value with the rest of the table. On the contrary, the law of the mask only helps through the prior. Without an informative descendant, the posterior is fixed by the prior densities of $\beta$ under each explanation at the value that the data identify, and it recovers the true explanation only if the prior assigns disjoint values to both.

The consequences for the design of the prior are direct. If the legitimate atoms are imposed after the causal model has been sampled, the descendants are computed with the original latent value. In that case, a legitimate hurdle can be generatively identical to a corrupting substitution, and a learner trained on that prior cannot learn source (i). Moreover, if no corruption mechanism of the prior creates atoms, the learner learns that an atom is always legitimate, whatever its descendants say. For these reasons, our prior generates its hurdles inside the causal model, and it includes the mechanisms that create atoms (\mech{sentinel} and \mech{boundary\_clip}). We must point out that left censoring is an effect of the instrument that does not reach the descendants, as happens with a \mech{boundary\_clip} corruption at the lower bound. Both patterns differ only in the rows that take the atom, which are the lowest values of the attribute in the first case and arbitrary rows in the second, so the descendants carry weaker evidence than for a hurdle, and what counts as clean is a modeling decision that we declare. Finally, in our prior both types of atom share the same value of an attribute only when a sentinel code coincides with a legitimate mass. Since this is rare, the mixed regime is essentially outside the prior. Section~\ref{S-sec:res-prior} checks these predictions against the exact posterior.

\subsection{Learners Trained on the Prior}
\label{S-sec:method-learners}

We train four learners on corruption priors. CellPFN, the late-fusion network and GBDT-prior use the prior of CellPFN, and the factorized twin uses the prior with observational masses and without the external mechanisms (PFN-obs, Section~\ref{S-sec:res-prior}). They differ in the information that each of them can use to score a cell, which allows us to separate the contribution of the prior from that of the learner in Section~\ref{S-sec:res-learners}.

\subsubsection{CellPFN}
\label{S-sec:method-arch}

In CellPFN, each cell is represented by its own token, and we keep one token per cell up to the output, since the output is a table of the same shape as the input. The architecture follows the alternating attention over attributes and rows introduced by TabPFN~\cite{S-hollmann2025tabpfn}, and the network is trained from scratch on our prior. The label, when available, is appended as one more categorical column (its decile bins in regression), and it is never scored.

\textit{Value encoding.} Each numeric attribute is standardized with its median and its median absolute deviation, or its mean absolute deviation when the latter is zero, computed without the missing cells. Since corrupted values distort the mean and the variance, these robust statistics prevent a few extreme cells from compressing the rest of the attribute. Each standardized value $z$ is encoded by a two-layer perceptron applied to $(\mathrm{clip}(z,\pm 8)/3,\ \mathrm{sign}(z)\log(1+|z|)/2,\ \mathbb{1}\{|z|>8\})$, so that unit errors and spikes do not saturate the encoder. Missing cells are replaced by a learned token, and categorical attributes receive a learned type embedding. Moreover, each attribute receives a random identity vector, resampled for every table and projected to the model dimension, which allows the network to tell apart attributes with identical values. Since there is no positional encoding, the network is equivariant to permutations of the rows, and to permutations of the attributes when their identity vectors are permuted with them. At inference time, the identity vectors are drawn with a fixed seed by position and the rows are processed in blocks, so the output is equivariant only in distribution.

\textit{Backbone.} The network is composed of 8 blocks. In each block, attention is first applied across the attributes of each row and then across the rows of each attribute, and finally a perceptron is applied, each of them with a residual connection and a previous layer normalization~\cite{S-vaswani2017attention}. The model dimension is 256, with 8 heads and a perceptron ratio of 2, which gives 6.58 million parameters. The attention along the row lets a cell compare itself with the other attributes of its row, and the attention along the column lets it compare itself with the other values of its attribute. The cost of a block is $O(nd^2+n^2d)$.

\textit{Outputs.} The logit of $\hat\pi_{ij}$ is returned by a linear head. For numeric attributes, the repair distribution is represented by 128 bins in $[-10,10]$ robust units, which admits multimodal posteriors, and for categorical ones by a softmax over categories. The repair head sees the observed value of the cell, since for most mechanisms the observed value is almost sufficient to repair it, as happens with sign flips, unit errors or shifts.

\textit{Recycling.} The probabilities of a previous pass can be given to the network as an additional input, encoded by a small perceptron whose output layer is initialized to zero. At inference time, we run one pass without this input and two more passes with it, so that the network can read the table again knowing which cells it already suspects.

\textit{Training.} We use the loss~\eqref{S-eq:loss} with $\lambda_r=0.5$, plus an auxiliary binary cross-entropy with weight 0.2 for the rows in which at least half of the observed cells, and at least two of them, are corrupted, whose output is not used at inference time. In each training step, $n$ and $d$ are drawn, and we generate as many tables of that shape as fit in a budget of 65\,536 cells (between 2 and 48 tables). With probability 0.5, the network first computes without gradient the probabilities of a pass without the recycling input, and then it is trained with them as that input. In the repair term, the clean value is standardized with the statistics of the observed attribute and clipped at $\pm 30$. The network is optimized with AdamW~\cite{S-loshchilov2019adamw} for 100\,000 steps, with a learning rate of $5\cdot10^{-4}$, a weight decay of $10^{-4}$, 1\,000 warm-up steps followed by a cosine decay to $10^{-5}$, and gradient clipping at 1. Training takes about three hours on one consumer GPU with bfloat16 arithmetic. We have trained five networks with different seeds, in bfloat16 or single precision depending on the GPU. CellPFN averages the probabilities and the repair distributions of the five networks. In bfloat16, the training script clears the cache of the autocast region after the pass without gradients, since some versions of PyTorch otherwise reuse the half-precision copies of the weights in the next pass without their gradients. With this correction, we have not found any dependence on the GPU: a network without the additive family (Section~\ref{S-sec:res-outside}) trained on an A100 GPU with seed 1 loses 0.171 in \mech{additive\_gaussian} and 0.051 in \mech{spike}, within the range of the seeds trained on an RTX 5090 (0.128 to 0.184 and 0.042 to 0.074). Its mean absolute difference per table with the network of the same seed trained on the RTX 5090 is 0.044 and 0.041, of the same order as the difference between two seeds on that GPU (0.074 and 0.039), although the latter also includes the change of split and injection seed. Each network approximates the same posterior, but the approximation error of an amortized network is larger in the regions that are rare under its prior, and there it appears as disagreement between networks trained independently~\cite{S-hulskamp2026amortize}. Averaging them reduces this error without adding any hyperparameter (Section~\ref{S-sec:res-decisions}).

\subsubsection{Late-Fusion Network}
\label{S-sec:method-late}

The late-fusion network has the architecture and the training budget of CellPFN, but the value of a scored cell does not enter the attention stack. In each training step, 20\% of the observed cells are hidden, and the network predicts the clean value of each hidden cell from the rest of the corrupted table. Then, a head that receives the observed value of the cell only after the last block returns its probability of corruption. Both outputs are trained on the same prior as CellPFN, with the binary cross-entropy of the corruption labels of the hidden cells and the negative log-likelihood of their clean values, both with weight 1. At inference time, every cell is hidden once, in one of five random groups. Therefore, this learner receives the corruption labels of CellPFN, but each cell is scored from a representation of the rest of its row in which the cell itself is absent. Please note that its training also differs from that of CellPFN in other aspects: the labels are given only for the hidden cells, the reconstruction term covers all of them and not only the corrupted ones, and there is neither a recycling pass nor a row term.

\subsubsection{Gradient Boosting on Cell Features}
\label{S-sec:method-gbdt}

The third learner is a gradient boosting classifier~\cite{S-ke2017lightgbm} applied to a fixed vector of 43 features of each cell, which are computed on the observed table without any fitting to labels. The marginal features are the robust $z$-score of the cell and its clipped and log-compressed versions, its rank in the attribute and the frequency of its exact value. They also include whether the cell is the mode, the minimum or the maximum of the attribute and the weight of these values, as well as its order of magnitude, its sign and its number of significant digits with respect to the attribute. The relational features are the standardized residuals of the cell with respect to the median of the same attribute in its 10 nearest rows, which are found with the other attributes only, and with respect to a ridge regression on the other numeric attributes. They are completed with the rank of these residuals within the attribute and the coefficient of determination of the regression. The remaining features measure how plausible the value would be in another numeric attribute, the residuals and extreme values of the other cells of the row, the weight of extreme values in the attribute, and the size of the table. The label is used as one more categorical attribute to find the nearest rows. We train the classifier on up to 400 observed cells drawn uniformly from each of 25\,000 tables of the prior, about $10^7$ cells, so that every table weighs approximately the same, whereas in~\eqref{S-eq:loss} every cell weighs the same. It uses 127 leaves per tree, a learning rate of 0.05 and early stopping on cells of 2\,000 other tables of the prior. These values were fixed before any evaluation, and no real table is used to train it. We have trained five classifiers with different seeds of the prior. This learner is supervised but factorized, since each cell is scored from a summary of its row and its attribute that does not depend on the other scores.

\subsubsection{Factorized Twin}
\label{S-sec:method-twin}

As an unsupervised reference, the twin has the architecture and the budget of CellPFN, and it is trained on the same tables of the prior by masked reconstruction. In each step, 20\% of the observed cells of each corrupted table are hidden, and the network predicts their clean values. At inference time, each cell is hidden once, in one of five random groups, and its score is the surprisal of its observed value under the predicted distribution. In the iterated version, the cells whose surprisal exceeds the threshold of Table~\ref{S-tab:methods} are also hidden from the context, and the other cells are scored again, for two rounds. The twin is trained on the prior with observational point masses and without the external mechanisms (PFN-obs in Section~\ref{S-sec:res-prior}). Therefore, its comparison with PFN-obs isolates the effect of the supervised, joint output with respect to a factorized score.

\subsection{Inference and Decisions}
\label{S-sec:method-inference}

Given a new table, its attributes are standardized, the three passes of each of the five networks are run, and $\hat\pi_{ij}$ and $\hat p_{ij}$ are the averages of their outputs for every cell. Tables with more than 1\,024 rows are split into random blocks of at most 1\,024 rows, which are processed independently, and the same blocks are used by the other networks. A cell is flagged when $\hat\pi_{ij}>0.5$. Its proposed repair is the mean of $\hat p_{ij}$ for a numeric attribute, or the category proposed by most networks for a categorical one. The flagged cells can also be passed as missing values to any external imputer, which is the setting that we use in Section~\ref{S-sec:res-utility} to separate detection from imputation.

\section{Experimental Framework}
\label{S-sec:framework}

In this section we present the datasets (Section~\ref{S-sec:fw-data}), the noise injection protocol (Section~\ref{S-sec:fw-injection}) and the methods compared (Section~\ref{S-sec:fw-methods}). Then, we describe the evaluation measures (Section~\ref{S-sec:fw-metrics}), the evaluation of utility (Section~\ref{S-sec:fw-utility}) and the statistical analysis (Section~\ref{S-sec:fw-stats}).

\subsection{Datasets}
\label{S-sec:fw-data}

We have used two disjoint pools of tables. The development pool is used to design the prior and to choose every option of the method. It contains the first 20 datasets of OpenML-CC18~\cite{S-bischl2021openml} by dataset identifier among those with 500 to 20\,000 instances, 4 to 60 attributes, at least 70\% of numeric attributes, no missing values and at most 50 classes. These are letter, balance-scale, mfeat-morphological, mfeat-zernike, pendigits, diabetes, spambase, vehicle, satimage, vowel, pc4, pc3, kc2, kc1, pc1, banknote-authentication, blood-transfusion-service-center, first-order-theorem-proving, ilpd and phoneme, with 522 to 20\,000 instances and 4 to 57 attributes, all of them of classification. The test pool contains every dataset of OpenML-CC18, OpenML-CTR23~\cite{S-fischer2023ctr23} and TabArena~\cite{S-erickson2025tabarena} that has between 1\,000 and 50\,000 instances, between 5 and 300 attributes, at least 50\% of numeric attributes, at most 20\% of missing cells and at most 50 classes. The datasets of the development pool were excluded, together with image-derived datasets, a game-board encoding and duplicates of other datasets. This gives 53 datasets, 27 of classification and 26 of regression, with 1\,014 to 48\,933 instances and 5 to 118 attributes. Please note that the share of numeric attributes was computed with a numeric target among the numeric columns, which admits cps88wages, with two numeric attributes out of six. Without this table, CellPFN obtains 0.850 and 0.834 on the core and external grids, instead of 0.847 and 0.830. Among them, 23 have categorical attributes and 6 have missing values. Table~\ref{S-tab:testdata} lists them. The test pool was fixed before any test result was computed, and it has been used only for the evaluation of the final configuration and of the references.

\begin{table*}[t]
\centering
\caption{Test Datasets (Name, Number of Instances and Number of Attributes). C: Classification; R: Regression.}
\label{S-tab:testdata}
\scriptsize
\setlength{\tabcolsep}{3pt}
\begin{tabular}{@{}lrr@{\hspace{7pt}}lrr@{\hspace{7pt}}lrr@{}}
\toprule
Dataset & $n$ & $d$ & Dataset & $n$ & $d$ & Dataset & $n$ & $d$\\
\midrule
electricity (C) & 45312 & 8 & coil2000\_insurance\_policies (C) & 9822 & 85 & abalone (R) & 4177 & 8 \\
jm1 (C) & 10885 & 21 & credit\_card\_clients\_default (C) & 30000 & 23 & airfoil\_self\_noise (R) & 1503 & 5 \\
nomao (C) & 34465 & 118 & E-CommereShippingData (C) & 10999 & 10 & auction\_verification (R) & 2043 & 7 \\
ozone-level-8hr (C) & 2534 & 72 & Fitness\_Club (C) & 1500 & 6 & concrete\_compressive\_strength (R) & 1030 & 8 \\
qsar-biodeg (C) & 1055 & 41 & hazelnut-spread-contaminant-detection (C) & 2400 & 30 & physiochemical\_protein (R) & 45730 & 9 \\
wall-robot-navigation (C) & 5456 & 24 & heloc (C) & 10459 & 23 & superconductivity (R) & 21263 & 81 \\
GesturePhaseSegmentationProcessed (C) & 9873 & 32 & Marketing\_Campaign (C) & 2240 & 25 & geographical\_origin\_of\_music (R) & 1059 & 116 \\
texture (C) & 5500 & 40 & maternal\_health\_risk (C) & 1014 & 6 & naval\_propulsion\_plant (R) & 11934 & 14 \\
churn (C) & 5000 & 20 & online\_shoppers\_intention (C) & 12330 & 17 & white\_wine (R) & 4898 & 11 \\
MiceProtein (C) & 1080 & 77 & polish\_companies\_bankruptcy (C) & 5910 & 64 & red\_wine (R) & 1599 & 11 \\
steel-plates-fault (C) & 1941 & 27 & seismic-bumps (C) & 2584 & 15 & grid\_stability (R) & 10000 & 12 \\
wilt (C) & 4839 & 5 & students\_dropout\_and\_academic\_success (C) & 4424 & 36 & sarcos (R) & 48933 & 21 \\
segment (C) & 2310 & 16 & taiwanese\_bankruptcy\_prediction (C) & 6819 & 94 & california\_housing (R) & 20640 & 8 \\
Bank\_Customer\_Churn (C) & 10000 & 10 & cpu\_activity (R) & 8192 & 21 & kin8nm (R) & 8192 & 8 \\
pumadyn32nh (R) & 8192 & 32 & miami\_housing (R) & 13932 & 15 & cps88wages (R) & 28155 & 6 \\
kings\_county (R) & 21613 & 21 & brazilian\_houses (R) & 10692 & 9 & fps\_benchmark (R) & 24624 & 43 \\
fifa (R) & 19178 & 28 & space\_ga (R) & 3107 & 6 & Another-Dataset-on-used-Fiat-500 (R) & 1538 & 7 \\
Food\_Delivery\_Time (R) & 45451 & 9 & healthcare\_insurance\_expenses (R) & 1338 & 6 & & & \\
\bottomrule
\end{tabular}
\end{table*}

Each table is split into 70\% for training and 30\% for testing, stratified in classification, and the training part is limited to 5\,000 rows. Noise is injected only into the training part, which is the table given to the detectors. The six test tables with missing values have 0.01\% to 1.7\% of missing cells, except fps\_benchmark (6.6\%). The missing numeric cells are filled once, before the split, with the median of their attribute for every method, and the missing categories are kept as one more code. Since this median is computed before the split, the test part contributes to it, which is a slight leak for the downstream learners, and the filled cells form a clean mass at the median. Attributes without any value are removed, and categorical attributes with more than 255 codes are renumbered over the levels present or treated as numeric.

\subsection{Noise Injection and Damage Screen}
\label{S-sec:fw-injection}

A configuration consists of a table, a mechanism, a rate $\rho\in\{0.05, 0.10, 0.20\}$ and a set of attributes. The set contains all the attributes, the most informative quarter or the least informative quarter, where the attributes are ranked by the permutation importance of a gradient boosting model on the clean training part. We use three groups of mechanisms:
\begin{itemize}
\item The core group contains the eight mechanisms of the first block of Table~\ref{S-tab:mechanisms}. In each selected attribute, every cell is corrupted independently with probability $\rho$, and categorical attributes receive a random other category. As in the prior (Section~\ref{S-sec:method-corruption}), a mechanism that would leave a value unchanged falls back to a spike. With $\rho=0.10$ and all the attributes, this happens in 15.3\% of the numeric cells of \mech{swap}, since the drawn value often coincides with the clean one in attributes with few distinct values, and in 9.1\%, 5.5\% and 0.7\% of those of \mech{boundary\_clip}, \mech{cross\_column\_value} and \mech{sentinel}, respectively.
\item The external group contains five mechanisms taken from external error taxonomies before the experiments (second block of Table~\ref{S-tab:mechanisms}), with the same independent selection of cells. Since they are part of the prior of the final networks, they measure generalization to new tables. In order to measure generalization to new mechanisms, we use the networks trained without them and without each family of mechanisms (Section~\ref{S-sec:res-outside}).
\item The noise-model group contains eight attribute noise models of the taxonomy of S\'aez~\cite{S-saez2022noisemodels}, listed in Table~\ref{S-tab:noisemodels}, with the default parameters of its reference implementation. They were designed independently of our prior for the evaluation of methods for noisy classification data, and they differ from it in three ways. First, the interval model \mech{sym\_int} moves a value to a neighboring decile of its attribute, which no mechanism of our prior does. Second, \mech{boud\_gau} selects the rows closest to the class boundary, which no mask structure of our prior does. Third, the row models \mech{symd\_uni}, \mech{symd\_gau} and \mech{symd\_rpix} corrupt every selected attribute of the selected rows (only the numeric ones for \mech{symd\_rpix}), which is close to the row groups of our prior, but always with the same model in every attribute, and the other models use parameters of their own (Table~\ref{S-tab:noisemodels}). We have implemented them in Python following the code of the package, and we have checked on a development table that the fraction of changed cells and the distribution of the changes agree with those of the package. Every numeric attribute is treated as real-valued, as the package does with the attributes stored as real numbers. Thus, the new values may fall outside the grid of an attribute with integer or rounded values. Since the package rounds the values of some models in the attributes stored as integers, we also report the results with every corrupted value rounded to the resolution of its attribute. A cell counts as corrupted only if its value changes.
\end{itemize}

\begin{table}[t]
\centering
\caption{Attribute Noise Models of S\'aez~\cite{S-saez2022noisemodels} Used as an External Benchmark. Range: Minimum to Maximum of the Attribute. Prior: Closest Mechanism of Our Prior, or None}
\label{S-tab:noisemodels}
\footnotesize
\setlength{\tabcolsep}{3pt}
\begin{tabular}{@{}>{\raggedright\arraybackslash}p{1.7cm}>{\raggedright\arraybackslash}p{3.8cm}>{\raggedright\arraybackslash}p{2.4cm}@{}}
\toprule
Model & Selection and corruption & Prior \\
\midrule
\mech{sym\_uni} & $\rho n$ rows per attribute; uniform value in the range & \mech{replace\_}\allowbreak\mech{uniform} \\
\mech{sym\_gau} & $\rho n$ rows per attribute; $x+\mathcal{N}(0,(0.2\,\mathrm{range})^2)$, clipped to the range & \mech{additive\_}\allowbreak\mech{gaussian} \\
\mech{sym\_int} & $\rho n$ rows per attribute; uniform value in an adjacent decile interval & None \\
\mech{sym\_end} & $\rho n$ rows per attribute; below the median $\to\max+0.2\max$, above $\to\min-0.2\max$ & \mech{sentinel} \\
\mech{boud\_gau} & $\rho n$ rows among the $(\rho+0.1)n$ closest to the boundary of a linear SVM; selected attributes as \mech{sym\_gau} & None (mask) \\
\mech{symd\_uni} & $\rho n$ rows; selected attributes as \mech{sym\_uni} & \mech{replace\_}\allowbreak\mech{uniform}, row groups \\
\mech{symd\_gau} & $\rho n$ rows; selected attributes as \mech{sym\_gau} & \mech{additive\_}\allowbreak\mech{gaussian}, row groups \\
\mech{symd\_rpix} & $\rho n$ rows; values of the selected numeric attributes permuted within the row & \mech{column\_}\allowbreak\mech{swap}, row groups \\
\bottomrule
\end{tabular}
\end{table}

Following the lesson of the studies on cleaning for machine learning~\cite{S-li2021cleanml,S-neutatz2022automl}, we only keep the configurations that damage downstream learners, since repairing noise that does not hurt cannot be evaluated. A configuration is kept when it lowers the balanced accuracy, or the $R^2$ in regression, of at least two of four screening learners, by more than 0.01 and by more than two standard errors over three seeds. The screening learners are gradient boosting, random forest, $k$-nearest neighbors with $k=7$, and logistic or ridge regression. This screen is the operational definition of the noise addressed in this work. On the development tables, 654 of 1\,440 core configurations (45\%) and 380 of 900 external ones (42\%) are kept. On the test tables, the screen keeps 2\,231 of 3\,816 core configurations (58\%), 1\,376 of 2\,385 external ones (58\%) and 1\,513 of 3\,567 noise-model configurations (42\%). The noise-model grid has fewer configurations than the eight models would give, since the boundary model is only defined for the 27 classification tables, and the model that permutes the values of a row needs at least two numeric attributes in the selected set, which does not happen in 15 configurations of four tables. Please note that the boundary model selects the rows by their distance to the boundary of a linear support vector machine, whose solution changes slightly between machines. Therefore, we have repeated its screen with the realization that is evaluated, and the decision changes in 3 of its 243 configurations (two of jm1 and one of hazelnut-spread-contaminant-detection), which now damage only one learner. We keep them in the grid, since without them the mean of each method changes by at most 0.001 on the whole noise-model grid and by at most 0.002 on the subset with $\rho=0.10$ and all the attributes. Moreover, a seed whose injection corrupts no cell is left out of the screen of its configuration, so 24 of the 3\,567 noise-model configurations are screened with one or two seeds. The screen uses the injections of seeds 0 to 2, which are also three of the five seeds of the evaluation, whereas seeds 3 and 4 are new realizations of the kept configurations. With them, CellPFN obtains 0.849 and 0.848 on the core grid, so the screen does not favor the seeds that it has seen. The screening learners are not used to evaluate utility on the test tables. In order to check that the screen does not favor any method, Section~\ref{S-sec:res-test} also reports the configurations that it discards. Since realistic contamination rates are often lower than those of the grid, we also evaluate the core and external mechanisms with $\rho\in\{0.01,0.02\}$ in all the attributes of every test table, without screening. Finally, the injected values do not always respect the resolution of their attribute, which may give an artificial signature to some mechanisms. Therefore, we also evaluate the configurations with $\rho=0.10$ and all the attributes, and those of the noise-model group, with every corrupted value rounded to the number of decimals of the clean values of its attribute (when it has at most six). In this case, a cell whose rounded value equals its clean value is not counted as corrupted.

\subsection{Methods Compared}
\label{S-sec:fw-methods}

Table~\ref{S-tab:methods} lists the detectors and their parameters. The references cover the approaches of Section~\ref{sec:prelim} of the paper, that is, marginal and Gaussian scores, the cellwise methods of robust statistics, the classical methods for attribute noise and the predict-from-the-rest methods, together with the learners trained on our prior.

The robust methods are run with the reference implementation of the cellWise R package (version 2.5.7). Its data check removes the attributes with at most two distinct values and those whose median absolute deviation is zero, that is, in which more than half of the values are equal, and their cells receive a score of zero. In the test tables, this affects 200 of the 1\,342 numeric attributes, in 24 of the 53 tables, so these methods cannot detect the corruptions of those attributes. In Section~\ref{S-sec:res-test} we also report the effect of applying first its robust transformation to central normality~\cite{S-raymaekers2024transfo}. DI is not run on the seven tables with more than 64 numeric attributes because of its cost, since in a first run on the core grid a single configuration of these tables took up to nine minutes. On the remaining 46 tables, DI fails in 9.3\%, 8.8\% and 9.0\% of the core, external and noise-model configurations, which belong to 8 or 9 tables in each group. Most of these failures come from a singular covariance matrix, and 31 of the 416 from the time limit of ten minutes. cellMCD fails with both values of $\alpha$ in 2.4\% to 3.4\% of the configurations of each grid and seed, and in 4.9\% of the configurations with low contamination rates, since the estimator stops when it finds too many marginal outliers (24 of its failures come from the time limit). After the robust transformation, cellMCD fails in 0.6\% to 1.0\% of the configurations and DDC in 0.1\% to 0.3\%, and MacroPCA fails in 10 configurations of one table (auction\_verification). The other methods have been run on every configuration of their grids. We must point out that every comparison uses the whole grid of each method, and that a configuration where a method fails counts as nAUPRC 0 and as a configuration without flags. That is, a failure is treated as a detector that returns no ranking. TabPFN-impute is the strongest factorized reference. Because of its cost (Section~\ref{S-sec:res-cost}), it is evaluated with one seed on the whole grids, and with two more seeds on the subset of the core and external grids with $\rho=0.10$ and all the attributes, which contains 381 core, 235 external and 259 noise-model configurations. It is scored with the scaled residual, which was better than the tail probability of the observed value under its predictive distribution on the development tables (Section~\ref{S-sec:res-test}). Polishing with gradient boosting has been evaluated on the development tables and, for consistency with ANCES, on the same subset of the test grid as TabPFN-impute. RVAE, LimiX and the original polishing are evaluated only on this subset, whereas RPCA, polishing with quantile gradient boosting and MacroPCA are evaluated on the whole grids with seed 0, RPCA and the quantile version of polishing also on this subset. These five references are compared only by their ranking of the cells.

\begin{table}[t]
\centering
\caption{Detectors Compared, Their Parameters and Their Decision Rule}
\label{S-tab:methods}
\footnotesize
\begin{tabular}{@{}>{\raggedright\arraybackslash}p{2.0cm}>{\raggedright\arraybackslash}p{6.2cm}@{}}
\toprule
Detector & Score, parameters and decision rule \\
\midrule
Marginal & $|x-\mathrm{med}|/\mathrm{MAD}$ per attribute \\
Factorized Gaussian & Standardized residual of each cell given the rest of its row, with the sample covariance \\
DDC~\cite{S-rousseeuw2018ddc} & Standardized residual; cellWise defaults; flag above $\sqrt{\chi^2_{1,0.99}}$ \\
DI~\cite{S-raymaekers2021di} & Standardized residual; detection and imputation with a cellwise robust covariance; flag above $\sqrt{\chi^2_{1,0.99}}$; tables with at most 64 numeric attributes \\
cellMCD~\cite{S-raymaekers2024cellmcd} & Standardized residual; $\alpha=0.75$, and $\alpha=0.5$ where it fails; flag above $\sqrt{\chi^2_{1,0.99}}$ \\
MacroPCA~\cite{S-hubert2019macropca} & Standardized residual of a robust principal component fit; cellWise defaults; number of components that explains 80\% of the variance, at most $d-1$; ranking only \\
RPCA~\cite{S-candes2011rpca} & $|S_{ij}|$ of principal component pursuit on the robustly standardized attributes; $\lambda=1/\sqrt{\max(n,d)}$; ranking only \\
PANDA~\cite{S-vanhulse2007panda} & Cell adaptation: sum of the standardized deviations of the cell within the equal-frequency bins of each other attribute; median rank over $L\in\{5,10,15,20,25,30,40,50,60,75,100\}$ bins \\
ANCES~\cite{S-saez2022ances} & Iteration in which the cell is first selected for correction, then its error score; $k_1=3$, $k_2=10$, $p=5\%$, $s=100$, $it_{\max}=20$, $it_{\mathrm{imp}}=3$; deciles of the target as classes for regression; flag the corrected cells \\
Polishing~\cite{S-teng1999correcting} & Prediction phase only: gradient boosting per attribute from the other attributes and the label, 5-fold cross-fitting; $|$residual$|/$MAD \\
Polishing (quantile) & As polishing, with quantile gradient boosting ($q_{25}$, $q_{50}$, $q_{75}$); $|x-q_{50}|/\mathrm{IQR}$; ranking only \\
LimiX~\cite{S-zhang2025limix} & Imputation of each cell by the 16M model without fitting, hidden in 5 groups, with 2-fold cross-fitting over the rows; $|x-\hat{x}|$ in robust units; ranking only \\
RVAE~\cite{S-eduardo2020rvae} & $1-\pi_{ij}$ of the cell indicator of a robust variational autoencoder fitted to each table; code of the authors with the hyperparameters of RVAE-CVI; ranking only \\
TabPFN-impute & TabPFN-3.5~\cite{S-jager2026tabpfn35} per attribute with the label, 2-fold cross-fitting, context of at most 3\,000 rows; $|x-q_{50}|/\mathrm{IQR}$; flag above 2 \\
Twin & Surprisal of the observed value, each cell hidden once (5 groups); flag above 6 nats \\
Late fusion & This work (prior learner); $\hat\pi_{ij}$, each cell hidden once (5 groups); flag above 0.5 \\
GBDT-prior & This work (prior learner); $\hat\pi_{ij}$; flag above 0.5 \\
CellPFN & This work (prior learner); $\hat\pi_{ij}$, mean of five networks; flag above 0.5 \\
\bottomrule
\end{tabular}
\end{table}

We have not included four other approaches, since they address a different problem or are represented by the references above. Conformal data cleaning~\cite{S-jager2024cdc} flags the values outside the conformal prediction sets of an imputation model of each attribute. Thus, it is a predict-from-the-rest detector with a calibrated decision rule, a type of detector represented by TabPFN-impute and the two versions of polishing. NPT-AD~\cite{S-thimonier2024nptad} and MCM~\cite{S-yin2024mcm} score the rows by the reconstruction of their masked attributes, and they are trained on a set of normal rows, which a contaminated table does not provide. Finally, the contamination model of selective editing~\cite{S-dizio2013contamination} scores units, and its Gaussian model of the true data is also the working model of the factorized Gaussian and of the cellwise methods of robust statistics.

PANDA and ANCES are two classical methods for attribute noise, and since their code is not available, we have implemented them from their papers. PANDA ranks instances, so the score of a cell is the part of the score of its instance that corresponds to its attribute, that is, the sum over the other attributes of its standardized deviation within the bins of each of them. The cells of a table are ranked by their median rank over the 11 numbers of bins of the original paper. ANCES returns a corrected table instead of a ranking of the cells. Therefore, we rank the cells by the iteration in which ANCES first selects them for correction and, within an iteration, by their error score at that moment, with the cells that are never selected at the end. This ranking was chosen on the development tables against the error score of the input table and the size of the correction (Section~\ref{S-sec:res-test}). The paper of ANCES does not specify its simulated annealing beyond the number of calls to the fitness function. Thus, in our implementation each move perturbs 10\% of the selected values with a Gaussian step of 0.1 in normalized units, and the moves are accepted with the Metropolis rule and a temperature that decreases geometrically from $10^{-2}$ to $10^{-4}$. Since the training and validation sets of its fitness function contain the same instances, the nearest-neighbor classifier is evaluated leaving one out. Both methods use only the numeric attributes, and ANCES uses the deciles of the target as classes in the regression tables. In order to check our implementation of ANCES, we have repeated the protocol of its paper on the five datasets of its study that are in our pools. This protocol uses uniform attribute noise in 10\% and 30\% of the values of each attribute of the whole dataset, and the geometric mean of the per-class sensitivities of 1-NN over three runs of a stratified 5-fold cross-validation (Section~\ref{S-sec:res-test} reports the result).

\subsection{Evaluation Measures}
\label{S-sec:fw-metrics}

The primary measure is the nAUPRC, defined in~(\ref{eq:nauprc}) of the paper, of all the numeric cells of a table. When only some attributes are corrupted, a ranking that separates the corrupted attributes from the clean ones already obtains a high nAUPRC. Therefore, we also report the mean nAUPRC within each attribute that has corrupted and clean cells. In order to evaluate the decisions, every method is applied with its own decision rule (Table~\ref{S-tab:methods}), and we report the fraction of flagged cells, the precision, the recall and the $F_1$ score. For the learners that return probabilities, we also report the expected calibration error over 15 bins, the reliability diagram over ten bins, and the mean probability of the cells of a table, which estimates its contamination rate.

\subsection{Evaluation of Utility}
\label{S-sec:fw-utility}

Detection is not the final goal, so we also measure the effect of cleaning on downstream learners. The gain of a cleaning policy is the balanced accuracy, or the $R^2$, on the clean test part of a learner trained on the cleaned training part, minus that of the same learner trained on the noisy training part. The margin is the gain of training on the clean training part. We distinguish noise-sensitive learners, whose margin is large, from robust learners, whose margin is small, and we use the scikit-learn~\cite{S-pedregosa2011sklearn} or library defaults for all of them, except CatBoost, with 500 iterations, and the multilayer perceptron, with hidden layers of 128 and 64 units, early stopping and at most 300 iterations.

We consider two designs. In the development study, the flagged cells of each detector are set as missing and imputed by the same imputer, which is TabPFN trained on the rows where that attribute is not flagged. Thus, the only difference between methods is the set of flagged cells. The oracle uses the true mask with the same imputer. In this study, we use the 20 development tables with a split different from the one of the damage screen, $\rho\in\{0.10,0.20\}$, all the attributes and every mechanism without screening, plus the clean tables. Its noise-sensitive learners are logistic regression, a linear support vector machine, $k$-nearest neighbors and a multilayer perceptron, and its robust learners are a decision tree, gradient boosting and a random forest. Since this study does not use the damage screen, the overlap of some of these learners with the screening learners does not bias it. In the test study, each method is evaluated with its own repair, and the learners are those of the protocol, which are disjoint from the screening learners. These are TabPFN, CatBoost~\cite{S-prokhorenkova2018catboost} and a perceptron with two hidden layers of 128 and 64 units and early stopping. TabPFN and CatBoost are robust learners, and the perceptron is sensitive to noise. This study uses $\rho=0.10$, all the attributes, every mechanism without screening (424 core and 265 external configurations) and the 53 clean tables. As in the rest of the protocol, the selected categorical attributes are also corrupted, and the repair of CellPFN covers them, so this study measures the cleaning of the whole table.

\subsection{Statistical Analysis}
\label{S-sec:fw-stats}

The unit of analysis is the dataset. That is, the results of each method are averaged over the configurations and seeds of each table, and the comparisons are made over tables. The differences are analyzed with the Wilcoxon signed-rank test, whose $p$-values for the comparisons of CellPFN with the references of each group of mechanisms are adjusted with the procedure of Holm~\cite{S-demsar2006statistical,S-garcia2008extension}. Each family contains the comparisons of CellPFN with the references in one group of mechanisms (core, external or noise models), and the remaining $p$-values of the text, which correspond to single comparisons, are reported without adjustment. On the subset with $\rho=0.10$, all the attributes and seed 0, where all the methods are available, we also apply the Friedman test with average ranks and its post-hoc comparisons with CellPFN as control method (Section~\ref{S-sec:stats}). Moreover, the differences are analyzed with the Bayesian signed-rank test~\cite{S-benavoli2014bayesian,S-benavoli2017time} with a region of practical equivalence (ROPE) of $\pm0.01$ and a Dirichlet process prior of strength 0.5 centered at zero. The ROPE of $\pm0.01$ in nAUPRC is of the order of the variability between training seeds of CellPFN (Section~\ref{S-sec:res-test}). For each comparison, we report the probabilities that CellPFN is better, that both are practically equivalent, and that the rival is better. Unless the corresponding table says otherwise, CellPFN and the baselines are evaluated with five split and injection seeds, and the five networks of CellPFN are applied to the same injected tables. On the other hand, the analyses of the prior and of the learner (Sections~\ref{S-sec:res-prior}, \ref{S-sec:res-outside} and~\ref{S-sec:res-learners}) compare single networks, so that the variants are compared under the same conditions, and each network is paired with the split and injection seed of the same index.

\section{Experimental Results}
\label{S-sec:results}

In this section we analyze the results. First, Section~\ref{S-sec:res-prior} studies the design of the prior on the development tables and checks Proposition~\ref{S-prop:tractable}. Then, Section~\ref{S-sec:res-test} presents the detection on the test tables, and Section~\ref{S-sec:res-outside} presents the detection of mechanisms and mask structures that are outside the prior. Next, Section~\ref{S-sec:res-learners} compares the learners trained on the prior, and Section~\ref{S-sec:res-decisions} analyzes the decisions, their calibration and the false positives on clean tables. Section~\ref{S-sec:res-utility} studies the utility for downstream learners. Finally, Section~\ref{S-sec:res-real} presents a case study with real noise, and Section~\ref{S-sec:res-cost} reports the computational cost.

\subsection{Design of the Prior}
\label{S-sec:res-prior}

Table~\ref{S-tab:prior} shows five networks trained with the same architecture and budget on five priors. These priors differ in how they generate legitimate point masses and in whether the external mechanisms are part of the corruption prior. PFN-$\varnothing$ has no legitimate point masses, PFN-obs and PFN-obs$^+$ impose them after the causal model, and PFN-str and CellPFN generate the hurdles inside it. In this table, CellPFN is represented by its network of seed 0, so that every prior is evaluated with one network. The superscript $+$ marks the priors that include the external mechanisms. The last column reports the AUROC of the network in the tractable model of Section~\ref{S-sec:method-atoms}, in the column regime with $\gamma=0.5$ and $n=1\,024$. The exact posterior is computed with the true parameters, so it is the best that any procedure can attain. By Proposition~\ref{S-prop:tractable}, a procedure that integrates over the parameters approaches it as $n$ grows. In this experiment, $\mu=3$, the probability of the atom is $\sigma(\alpha+1.5W)$ under both explanations, with $\alpha$ such that 20\% of the rows are zero, $P(C)=0.5$, and the table has two more independent attributes.

\begin{table}[t]
\centering
\caption{Design of the Prior on the Development Tables (nAUPRC, Mean over 20 Tables, One Seed per Network) and AUROC in the Tractable Model ($\gamma=0.5$, $n=1\,024$, Column Regime)}
\label{S-tab:prior}
\footnotesize
\setlength{\tabcolsep}{2pt}
\begin{tabular}{@{}lccccccc@{}}
\toprule
Network & Masses & Ext. & Core & External & \mech{clip} & \mech{sent.} & AUROC \\
\midrule
PFN-$\varnothing$ & none & no & 0.860 & 0.756 & 0.813 & 0.894 & 0.85 \\
PFN-obs & observ. & no & 0.900 & 0.684 & 0.532 & 0.843 & 0.12 \\
PFN-obs$^+$ & observ. & yes & 0.898 & 0.824 & 0.942 & 0.984 & 0.95 \\
PFN-str & struct. & no & 0.905 & 0.751 & 0.679 & 0.891 & 0.42 \\
CellPFN & struct. & yes & 0.901 & 0.835 & 0.941 & 0.984 & 1.00 \\
\bottomrule
\end{tabular}
\end{table}

From these results we can point out the following:
\begin{itemize}
\item The way legitimate masses are generated barely changes the detection of the core mechanisms (0.898 to 0.905), which do not create atoms. Without legitimate masses, PFN-$\varnothing$ loses about 0.04 on the core group, since it has never seen clean masses at zero or at the minimum of an attribute and flags them.
\item Including the external mechanisms in the prior raises the external group by 0.140 with observational masses and by 0.085 with structural ones (20 of 20 tables in both cases, $p<0.001$). The gain is concentrated in \mech{boundary\_clip} and \mech{sentinel}, the two mechanisms that create atoms.
\item Generating the hurdles inside the causal model improves the external group by 0.067 when the external mechanisms are not in the prior (PFN-str against PFN-obs, 18 of 20 tables, $p<0.001$). When they are in the prior, the improvement on real tables is small and not significant (CellPFN against PFN-obs$^+$, $+0.011$, 13 of 20 tables, $p=0.11$), and its effect is seen in the tractable model.
\item In the tractable model, the networks whose prior contains only legitimate atoms (PFN-obs and PFN-str) ignore the descendant, and PFN-$\varnothing$ uses it only when the dependence is strong. On the contrary, the networks whose prior contains corrupting atoms use it. CellPFN, whose prior contains both corrupting atoms and structural masses, is the only one that matches the AUROC of the exact posterior, although its probabilities are less extreme.
\end{itemize}

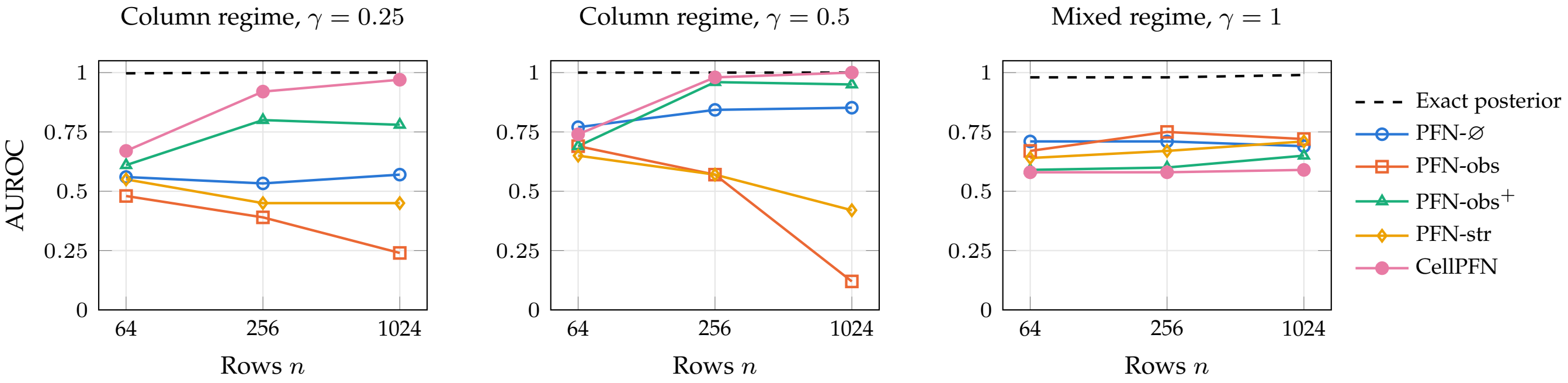
\begin{figure*}[t]
\centering
\begin{tikzpicture}
\begin{groupplot}[group style={group size=3 by 1, horizontal sep=14mm},
  width=5.3cm, height=4.4cm, xmode=log, log basis x=2, xtick={64,256,1024}, xticklabels={64,256,1024},
  ymin=0, ymax=1.05, ytick={0,0.25,0.5,0.75,1}, xlabel={Rows $n$}, grid=major, grid style={gray!20},
  tick label style={font=\scriptsize}, label style={font=\footnotesize}, title style={font=\footnotesize},
  every axis plot/.append style={thick, mark size=1.8pt}]
\nextgroupplot[title={Column regime, $\gamma=0.25$}, ylabel={AUROC}]
\addplot[black, dashed, mark=none] coordinates {(64,0.997) (256,1.0) (1024,1.0)};
\addplot[c1, mark=o] coordinates {(64,0.56) (256,0.533) (1024,0.570)};
\addplot[c2, mark=square] coordinates {(64,0.48) (256,0.39) (1024,0.24)};
\addplot[c3, mark=triangle] coordinates {(64,0.61) (256,0.80) (1024,0.78)};
\addplot[c4, mark=diamond] coordinates {(64,0.55) (256,0.45) (1024,0.45)};
\addplot[c5, mark=*] coordinates {(64,0.67) (256,0.92) (1024,0.97)};
\nextgroupplot[title={Column regime, $\gamma=0.5$}]
\addplot[black, dashed, mark=none] coordinates {(64,1.0) (256,1.0) (1024,1.0)};
\addplot[c1, mark=o] coordinates {(64,0.770) (256,0.843) (1024,0.852)};
\addplot[c2, mark=square] coordinates {(64,0.69) (256,0.57) (1024,0.12)};
\addplot[c3, mark=triangle] coordinates {(64,0.69) (256,0.96) (1024,0.95)};
\addplot[c4, mark=diamond] coordinates {(64,0.65) (256,0.57) (1024,0.42)};
\addplot[c5, mark=*] coordinates {(64,0.74) (256,0.98) (1024,1.00)};
\nextgroupplot[title={Mixed regime, $\gamma=1$}, legend style={font=\scriptsize, at={(1.04,0.5)}, anchor=west, draw=none}, legend cell align=left]
\addplot[black, dashed, mark=none] coordinates {(64,0.98) (256,0.98) (1024,0.99)};
\addplot[c1, mark=o] coordinates {(64,0.71) (256,0.71) (1024,0.69)};
\addplot[c2, mark=square] coordinates {(64,0.67) (256,0.75) (1024,0.72)};
\addplot[c3, mark=triangle] coordinates {(64,0.59) (256,0.60) (1024,0.65)};
\addplot[c4, mark=diamond] coordinates {(64,0.64) (256,0.67) (1024,0.71)};
\addplot[c5, mark=*] coordinates {(64,0.58) (256,0.58) (1024,0.59)};
\legend{Exact posterior, PFN-$\varnothing$, PFN-obs, PFN-obs$^+$, PFN-str, CellPFN}
\end{groupplot}
\end{tikzpicture}
\caption{Tractable model of Section~\ref{S-sec:method-atoms}: AUROC of the explanation (column regime) or of the cell (mixed regime) for the exact posterior and five networks, over 100 tables per point. In the column regime the exact posterior identifies the explanation, the networks whose prior contains corrupting atoms approach it, and CellPFN matches its AUROC. In the mixed regime all the networks remain far from the exact posterior.}
\label{S-fig:ambiguity}
\end{figure*}

Fig.~\ref{S-fig:ambiguity} shows the tractable model in more detail. In the column regime with $\gamma=0.25$ and $\gamma=0.5$, the exact posterior identifies the explanation almost perfectly from 256 rows. CellPFN approaches it as the number of rows grows, as Proposition~\ref{S-prop:tractable} predicts for a procedure that does not know the parameters. On the contrary, PFN-obs gets worse with more rows and reverses its ranking (0.24 at $\gamma=0.25$ and 0.12 at $\gamma=0.5$ with 1\,024 rows), since in its prior a child that contradicts a zero is never evidence of corruption. PFN-str no longer reverses, but it gives a probability close to zero to every atom. On the other hand, PFN-$\varnothing$ gives a high probability to every atom unless the descendant contradicts it strongly. Please note that the AUROC of PFN-$\varnothing$ in Table~\ref{S-tab:prior} comes from a convention, not from reasoning. Without information ($\gamma=0$, 1\,024 rows), it gives a probability of 0.97 to legitimate and corrupting zeros alike. In the same setting, CellPFN gives 0.87 and 0.84, close to the odds of its own prior, whereas PFN-obs and PFN-str give about 0.001.

In the mixed regime, each zero is legitimate or corrupting with probability 0.5, independently of the others. In this regime, all the networks remain far from the exact posterior (CellPFN 0.59 against 0.99 at $\gamma=1$), and the factorized twin is the closest one (0.80). As discussed in Section~\ref{S-sec:method-atoms}, this regime is essentially absent from our prior, which assigns a single explanation to the atom of an attribute. Thus, the networks follow the column-level convention of their prior instead of reasoning cell by cell, which agrees with the transfer analysis of Section~\ref{S-sec:res-outside}. Finally, we have considered the case in which there is no descendant and the two explanations differ only in the law of the mask. In this case, PFN-obs applies the convention of its prior, with AUROC 1.00 when the experiment agrees with it and 0.00 when it does not, whereas CellPFN does not lean towards either explanation (0.53 and 0.43). This is the behavior that Proposition~\ref{S-prop:tractable}(ii) prescribes when the prior does not restrict the law of the mask.

According to these results, we chose the prior of CellPFN. We must point out that this is the only design decision that was evaluated on the tractable model, and that all the decisions of this section were taken on the development tables.

\subsection{Detection on the Test Tables}
\label{S-sec:res-test}

Prior to the comparisons, we have checked the configuration of two references on the development tables. Scoring TabPFN-impute with the tail probability of the observed value under its predictive distribution was worse than with the scaled residual (0.599 against 0.764 on 330 configurations of the core group). For ANCES, the ranking by the iteration of selection is equivalent to the error score of the input table (0.424 against 0.425 on the core group and 0.274 against 0.270 on the external group), and it is better than the size of the correction (0.327 and 0.207). With the protocol of its original study, our implementation of ANCES obtains a performance of 1-NN without preprocessing similar to that of the study (correlation of 0.98 over the ten pairs of dataset and noise level). Its mean gain is $+0.008$, against $+0.019$ in the original study (correlation of 0.73), and the largest gain is obtained in texture with 30\% of noise in both cases ($+0.054$ and $+0.073$). Therefore, the direction of the gains of our implementation agrees with the original study, although they are smaller. Please note that this check measures the gain of the classifier and not the ranking of the cells that we evaluate.

Table~\ref{S-tab:test} compares CellPFN with each reference on the 53 test tables. For each rival, the comparison is made on the configurations and seeds that both methods share. The learners trained on the prior are compared with the single networks of CellPFN, as indicated in Section~\ref{S-sec:fw-stats}.

\begin{table*}[t]
\centering
\caption{Detection on the Test Tables (nAUPRC, Mean over Tables). Diff.: CellPFN Minus Rival; Wins: Tables where CellPFN Is Better; $p$: Wilcoxon; Bayesian Signed-Rank Probabilities with ROPE $\pm$0.01}
\label{S-tab:test}
\footnotesize
\begin{tabular}{@{}llccccccccc@{}}
\toprule
Grid & Rival & Seeds & Tables & CellPFN & Rival & Diff. & Wins & $p$ & $P(\text{CellPFN})$ / $P(\text{ROPE})$ / $P(\text{rival})$ \\
\midrule
\multirow{24}{*}{Core} & CellPFN, single network & 5 & 53 & 0.847 & 0.829 & +0.018 & 53 & $<$0.001 & 1.00 / 0.00 / 0.00 \\
 & PFN-obs$^\S$ & 5 & 53 & 0.829 & 0.840 & $-$0.010 & 14 & $<$0.001 & 0.00 / 0.57 / 0.43 \\
 & PFN-str$^\S$ & 3 & 53 & 0.829 & 0.843 & $-$0.014 & 9 & $<$0.001 & 0.00 / 0.21 / 0.79 \\
 & Twin$^\S$ & 5 & 53 & 0.829 & 0.796 & +0.033 & 42 & $<$0.001 & 1.00 / 0.00 / 0.00 \\
 & Twin (iterated)$^\S$ & 5 & 53 & 0.829 & 0.780 & +0.049 & 45 & $<$0.001 & 1.00 / 0.00 / 0.00 \\
 & Late fusion$^\S$ & 1 & 53 & 0.834 & 0.786 & +0.049 & 49 & $<$0.001 & 1.00 / 0.00 / 0.00 \\
 & GBDT-prior$^\S$ & 1 & 53 & 0.834 & 0.736 & +0.098 & 38 & $<$0.001 & 1.00 / 0.00 / 0.00 \\
 & TabPFN-impute$^\ast$ & 1 & 52 & 0.862 & 0.826 & +0.035 & 38 & 0.003 & 1.00 / 0.00 / 0.00 \\
 & Polishing$^\ast$ & 1 & 52 & 0.862 & 0.566 & +0.296 & 52 & $<$0.001 & 1.00 / 0.00 / 0.00 \\
 & Polishing (quantile)$^\ast$ & 1 & 52 & 0.862 & 0.610 & +0.252 & 51 & $<$0.001 & 1.00 / 0.00 / 0.00 \\
 & RVAE$^\ast$ & 1 & 52 & 0.862 & 0.683 & +0.179 & 52 & $<$0.001 & 1.00 / 0.00 / 0.00 \\
 & RPCA$^\ast$ & 1 & 52 & 0.862 & 0.604 & +0.258 & 52 & $<$0.001 & 1.00 / 0.00 / 0.00 \\
 & LimiX$^\ast$ & 1 & 52 & 0.862 & 0.584 & +0.278 & 52 & $<$0.001 & 1.00 / 0.00 / 0.00 \\
 & TabPFN-impute ($\Lambda$)$^\ast$ & 1 & 52 & 0.862 & 0.322 & +0.539 & 52 & $<$0.001 & 1.00 / 0.00 / 0.00 \\
 & MacroPCA & 1 & 53 & 0.846 & 0.302 & +0.544 & 53 & $<$0.001 & 1.00 / 0.00 / 0.00 \\
 & cellMCD & 5 & 53 & 0.847 & 0.545 & +0.302 & 52 & $<$0.001 & 1.00 / 0.00 / 0.00 \\
 & cellMCD (transformed) & 1 & 53 & 0.846 & 0.604 & +0.242 & 52 & $<$0.001 & 1.00 / 0.00 / 0.00 \\
 & DDC & 5 & 53 & 0.847 & 0.485 & +0.362 & 53 & $<$0.001 & 1.00 / 0.00 / 0.00 \\
 & DDC (transformed) & 1 & 53 & 0.846 & 0.545 & +0.301 & 53 & $<$0.001 & 1.00 / 0.00 / 0.00 \\
 & DI$^\dagger$ & 1 & 46 & 0.842 & 0.404 & +0.438 & 46 & $<$0.001 & 1.00 / 0.00 / 0.00 \\
 & PANDA & 5 & 53 & 0.847 & 0.506 & +0.341 & 53 & $<$0.001 & 1.00 / 0.00 / 0.00 \\
 & ANCES & 5 & 53 & 0.847 & 0.356 & +0.491 & 53 & $<$0.001 & 1.00 / 0.00 / 0.00 \\
 & Marginal & 5 & 53 & 0.847 & 0.440 & +0.407 & 53 & $<$0.001 & 1.00 / 0.00 / 0.00 \\
 & Factorized Gaussian & 5 & 53 & 0.847 & 0.447 & +0.400 & 53 & $<$0.001 & 1.00 / 0.00 / 0.00 \\
\midrule
\multirow{22}{*}{External} & CellPFN, single network & 5 & 53 & 0.830 & 0.806 & +0.024 & 52 & $<$0.001 & 1.00 / 0.00 / 0.00 \\
 & PFN-obs$^\S$ & 5 & 53 & 0.806 & 0.611 & +0.195 & 52 & $<$0.001 & 1.00 / 0.00 / 0.00 \\
 & PFN-str$^\S$ & 3 & 53 & 0.806 & 0.650 & +0.157 & 51 & $<$0.001 & 1.00 / 0.00 / 0.00 \\
 & Twin$^\S$ & 5 & 53 & 0.806 & 0.529 & +0.277 & 53 & $<$0.001 & 1.00 / 0.00 / 0.00 \\
 & Twin (iterated)$^\S$ & 5 & 53 & 0.806 & 0.516 & +0.290 & 53 & $<$0.001 & 1.00 / 0.00 / 0.00 \\
 & Late fusion$^\S$ & 1 & 53 & 0.816 & 0.742 & +0.074 & 47 & $<$0.001 & 1.00 / 0.00 / 0.00 \\
 & GBDT-prior$^\S$ & 1 & 53 & 0.816 & 0.652 & +0.164 & 46 & $<$0.001 & 1.00 / 0.00 / 0.00 \\
 & TabPFN-impute$^\ast$ & 1 & 52 & 0.862 & 0.707 & +0.155 & 50 & $<$0.001 & 1.00 / 0.00 / 0.00 \\
 & Polishing$^\ast$ & 1 & 52 & 0.862 & 0.562 & +0.300 & 52 & $<$0.001 & 1.00 / 0.00 / 0.00 \\
 & Polishing (quantile)$^\ast$ & 1 & 52 & 0.862 & 0.526 & +0.336 & 51 & $<$0.001 & 1.00 / 0.00 / 0.00 \\
 & RVAE$^\ast$ & 1 & 52 & 0.862 & 0.667 & +0.195 & 50 & $<$0.001 & 1.00 / 0.00 / 0.00 \\
 & RPCA$^\ast$ & 1 & 52 & 0.862 & 0.602 & +0.260 & 52 & $<$0.001 & 1.00 / 0.00 / 0.00 \\
 & LimiX$^\ast$ & 1 & 52 & 0.862 & 0.467 & +0.395 & 52 & $<$0.001 & 1.00 / 0.00 / 0.00 \\
 & TabPFN-impute ($\Lambda$)$^\ast$ & 1 & 52 & 0.862 & 0.271 & +0.591 & 52 & $<$0.001 & 1.00 / 0.00 / 0.00 \\
 & MacroPCA & 1 & 53 & 0.828 & 0.275 & +0.554 & 53 & $<$0.001 & 1.00 / 0.00 / 0.00 \\
 & cellMCD & 5 & 53 & 0.830 & 0.535 & +0.295 & 52 & $<$0.001 & 1.00 / 0.00 / 0.00 \\
 & cellMCD (transformed) & 1 & 53 & 0.828 & 0.569 & +0.259 & 53 & $<$0.001 & 1.00 / 0.00 / 0.00 \\
 & DDC & 5 & 53 & 0.830 & 0.487 & +0.343 & 53 & $<$0.001 & 1.00 / 0.00 / 0.00 \\
 & DDC (transformed) & 1 & 53 & 0.828 & 0.509 & +0.320 & 53 & $<$0.001 & 1.00 / 0.00 / 0.00 \\
 & DI$^\dagger$ & 1 & 46 & 0.829 & 0.386 & +0.443 & 45 & $<$0.001 & 1.00 / 0.00 / 0.00 \\
 & PANDA & 5 & 53 & 0.830 & 0.518 & +0.312 & 52 & $<$0.001 & 1.00 / 0.00 / 0.00 \\
 & ANCES & 5 & 53 & 0.830 & 0.264 & +0.566 & 53 & $<$0.001 & 1.00 / 0.00 / 0.00 \\
\bottomrule
\multicolumn{11}{@{}p{0.97\textwidth}@{}}{\scriptsize $^\ast$ Subset with $\rho=0.10$ and all the attributes (381 core and 235 external configurations), one seed. The whole grids of TabPFN-impute, RPCA and polishing (quantile) are in Section~\ref{S-sec:tabpfn-full}. $^\dagger$ Tables with at most 64 numeric attributes.}\\
\multicolumn{11}{@{}l}{\scriptsize $^\S$ Learner trained on the prior, compared with the single networks of CellPFN with the same seeds (seed 0 for late fusion and GBDT-prior).}
\end{tabular}
\end{table*}

From these results we can point out the following:
\begin{itemize}
\item CellPFN outperforms the cellwise methods of robust statistics by 0.24 to 0.55, and the marginal and Gaussian scores by 0.38 to 0.41, in more than 90\% of the tables and with a probability of being better of at least 0.99 in the Bayesian test.
\item The robust transformation to central normality~\cite{S-raymaekers2024transfo} improves DDC on the core grid, from 0.488 to 0.545 with seed 0 ($p=0.001$). However, the improvement is not significant on the external grid (from 0.488 to 0.509). For cellMCD, it is significant on the core grid (from 0.546 to 0.604, $p=0.001$) but not on the external one (from 0.536 to 0.569, $p=0.13$). The transformation also brings many corrupted values closer to the center of their attribute. CellPFN outperforms both versions of each method by at least 0.24.
\item The classical methods for attribute noise are also well below CellPFN. PANDA obtains 0.506 on the core grid and 0.518 on the external grid, between DDC and cellMCD, and CellPFN outperforms it by 0.341 and 0.312 in 53 and 52 of the 53 tables. The largest gaps are found in \mech{unit\_error} (0.42 against 0.94) and \mech{boundary\_clip} (0.45 against 0.91). ANCES obtains 0.356 and 0.264 over the five seeds, and CellPFN outperforms it by 0.491 and 0.566 in all the tables. ANCES is below PANDA in every mechanism except \mech{swap}, where it is at the level of cellMCD (0.19 in both cases), and it is especially weak in \mech{sign\_flip}, \mech{unit\_error} and \mech{sentinel} (0.24 to 0.29). We must point out that both methods were designed to rank instances or to correct values for a nearest-neighbor classifier, so these results evaluate our adaptation of their scores to the ranking of cells.
\item TabPFN-impute is the strongest reference. On the whole grids with seed 0, CellPFN is better by 0.090 on the core grid (40 of 53 tables) and by 0.183 on the external grid (50 of 53 tables), as Section~\ref{S-sec:tabpfn-full} details. The smallest difference appears on the subset with all the attributes, where CellPFN is better by 0.035 on the core grid with seed 0 (38 of 52 tables, $p=0.003$, probability 1.00) and by 0.034 with three seeds (37 of 52 tables, $p=0.005$), and by 0.155 and 0.151 on the external grid. However, the dispersion between tables is large on this core subset, with a median difference of 0.026 and differences from $-0.29$ to $+0.24$. On the same subset, the prediction phase of polishing with gradient boosting obtains 0.566 and 0.562, far below TabPFN-impute. Therefore, the quality of the predictor of each attribute from the rest of the row is decisive for this type of reference. Moreover, scoring TabPFN-impute with $-\log\Lambda_{ij}$ of Proposition~\ref{S-prop:signature}, with the mean of its predictive densities over the other rows of the fold as the marginal density, is worse than the scaled residual in every mechanism of the two subsets (0.322 against 0.826 on the core grid and 0.271 against 0.707 on the external one). The closest case is \mech{swap}, the only mechanism that draws the value from the marginal distribution of its attribute, with 0.565 against 0.589. This score gives the posterior of a corruption that draws the value from the marginal of its attribute, whereas most mechanisms move the value to regions where the marginal density is also low.
\item The references that are fitted to each table are also well below CellPFN on the same subset. RVAE, in spite of its explicit indicator of each cell, obtains 0.683 and 0.667 on the two grids, against 0.862 of CellPFN, in 52 and 50 of the 52 tables. LimiX, which imputes each cell without fitting to the table, obtains 0.584 and 0.467, 0.242 and 0.241 below TabPFN-impute. RPCA obtains 0.604 and 0.602, and polishing with quantile gradient boosting obtains 0.610 and 0.526, so neither a robust low-rank decomposition nor a better calibrated version of polishing reaches the level of TabPFN-impute. On the whole grids, both are lower, with 0.547 and 0.538 for RPCA and 0.464 and 0.384 for the quantile version of polishing (Section~\ref{S-sec:tabpfn-full}). MacroPCA obtains 0.302 and 0.275 on the whole grids, below DDC, which is its first step. The number of components that explains 80\% of the variance is close to the number of attributes in several tables with weakly correlated attributes, and the residuals of such a fit do not separate the corrupted cells.
\item Averaging the five networks improves the ranking of the cells, although its main effect is on the decisions (Section~\ref{S-sec:res-decisions}). CellPFN obtains 0.847 and 0.830 on the two grids, against 0.829 and 0.806 of its single networks, and it is better in 53 and 52 of the 53 tables. The single networks range from 0.817 to 0.835 on the core grid and from 0.795 to 0.816 on the external grid, whereas CellPFN ranges from 0.844 to 0.849 and from 0.828 to 0.832 over the five injection seeds. Seeds 3 and 4, which the damage screen has not used, give 0.849 and 0.848 on the core grid, so the overlap of the screen with the other seeds does not favor it. Moreover, without the label as a column of context, CellPFN obtains 0.841 and 0.830 with seed 0, against 0.846 and 0.828 with it. Thus, its detection barely depends on the label, and the screen, which keeps the configurations that damage a learner, does not favor it through the label.
\item Including every mechanism in the prior has a small cost on the core grid. Comparing single networks, CellPFN is 0.010 below PFN-obs (practical equivalence with probability 0.57) and 0.014 below PFN-str (PFN-str better with probability 0.79). This cost did not appear on the development tables (0.900 to 0.905, Table~\ref{S-tab:prior}). In exchange, CellPFN is better by 0.16 to 0.20 on the external grid.
\end{itemize}

The networks that do not include the external mechanisms in their prior show how much of this result depends on the prior. On the subset of TabPFN-impute, PFN-obs is 0.048 below it on the external grid (16 of 52 tables, $p=0.005$), and PFN-str is 0.019 above it ($p=0.10$). Thus, a network that has never seen these mechanisms is at the level of TabPFN-impute on them, and the clear advantage of CellPFN on the external grid comes from having them in its prior.

Table~\ref{S-tab:mech} shows the results per mechanism. CellPFN is the best detector in the external mechanisms, and in the core mechanisms it is at the level of the single networks of PFN-obs. With respect to TabPFN-impute, the largest differences are found in \mech{column\_swap} (0.73 against 0.14 on the subset), \mech{boundary\_clip} (0.95 against 0.80) and \mech{constant\_shift} (0.94 against 0.84). The weak point of CellPFN is \mech{swap}, in which a value is replaced by a value of the same attribute taken from another row. In this mechanism, CellPFN obtains 0.48, whereas TabPFN-impute obtains 0.59 on the subset. Please note that these values include the cells that fall back to a spike (15.3\% with $\rho=0.10$ and all the attributes, Section~\ref{S-sec:fw-injection}), which every method detects more easily. When those cells are left clean, CellPFN obtains 0.316 in \mech{swap} instead of 0.479 over the five seeds, and cellMCD obtains 0.159 instead of 0.197 with seed 0. In \mech{boundary\_clip}, \mech{cross\_column\_value} and \mech{sentinel}, the changes are at most 0.05 for every method, so the order of CellPFN with respect to every reference does not change in these three mechanisms. Among the references, PANDA only falls below the factorized Gaussian in \mech{boundary\_clip} and below DDC in \mech{cross\_column\_value}, by at most 0.002. In \mech{swap}, the only change of order is that of PANDA and DDC (0.076 and 0.087 without the fallback, against 0.169 and 0.121 with it). TabPFN-impute is at the level of CellPFN in \mech{cross\_column\_value} (0.80 against 0.80), and close in \mech{digit\_transposition} (0.83 against 0.85). Table~\ref{tab:mech} of the paper gives the same comparison on the whole grids with seed 0, where the order of both methods in each mechanism does not change.

\begin{table*}[t]
\centering
\caption{nAUPRC per Mechanism on the Test Tables. Left: Full Grid (Mean of Seeds; PFN-obs and the Twin Are Single Networks). Right: Paired Subset with TabPFN-Impute ($\rho=0.10$, All the Attributes, Seed 0)}
\label{S-tab:mech}
\footnotesize
\setlength{\tabcolsep}{5pt}
\begin{tabular}{@{}lccccccc|cc@{}}
\toprule
 & \multicolumn{7}{c|}{Full grid} & \multicolumn{2}{c}{Subset} \\
Mechanism & CellPFN & PFN-obs & Twin & cellMCD & DDC & PANDA & ANCES & CellPFN & TabPFN-impute \\
\midrule
\mech{additive\_gaussian} & 0.762 & 0.763 & 0.738 & 0.415 & 0.338 & 0.359 & 0.287 & 0.780 & 0.737 \\
\mech{coarse\_rounding} & 0.882 & 0.859 & 0.779 & 0.611 & 0.567 & 0.624 & 0.450 & 0.893 & 0.849 \\
\mech{constant\_shift} & 0.889 & 0.886 & 0.809 & 0.513 & 0.423 & 0.540 & 0.351 & 0.939 & 0.836 \\
\mech{replace\_uniform} & 0.849 & 0.842 & 0.822 & 0.486 & 0.403 & 0.470 & 0.358 & 0.862 & 0.804 \\
\mech{sign\_flip} & 0.903 & 0.897 & 0.853 & 0.615 & 0.535 & 0.618 & 0.286 & 0.930 & 0.875 \\
\mech{spike} & 0.989 & 0.980 & 0.965 & 0.790 & 0.760 & 0.780 & 0.609 & 0.991 & 0.961 \\
\mech{swap} & 0.479 & 0.474 & 0.437 & 0.194 & 0.118 & 0.169 & 0.191 & 0.480 & 0.589 \\
\mech{unit\_error} & 0.941 & 0.934 & 0.865 & 0.662 & 0.647 & 0.420 & 0.277 & 0.952 & 0.906 \\
\midrule
\mech{boundary\_clip} & 0.907 & 0.352 & 0.272 & 0.390 & 0.299 & 0.445 & 0.212 & 0.947 & 0.799 \\
\mech{column\_swap} & 0.667 & 0.499 & 0.398 & 0.470 & 0.427 & 0.381 & 0.183 & 0.733 & 0.135 \\
\mech{cross\_column\_value} & 0.757 & 0.628 & 0.565 & 0.484 & 0.415 & 0.429 & 0.247 & 0.801 & 0.798 \\
\mech{digit\_transposition} & 0.832 & 0.816 & 0.801 & 0.559 & 0.521 & 0.567 & 0.415 & 0.852 & 0.827 \\
\mech{sentinel} & 0.949 & 0.685 & 0.531 & 0.737 & 0.721 & 0.720 & 0.243 & 0.981 & 0.940 \\
\bottomrule
\end{tabular}
\end{table*}

These differences agree with the nature of each reference. A predictor of each attribute from the rest of its row is enough when the corrupted value breaks the dependence of the attribute on the others, as in \mech{swap}. However, it fails when the corruption is present in a large fraction of the rows of its own context and keeps a fixed relation with other corrupted cells, as in \mech{column\_swap}. We have repeated this case for three tables and for $\rho\in\{0.05,0.10,0.20\}$, and TabPFN-impute obtains an AUROC between 0.39 and 0.54 in all of them, whereas the marginal detector obtains 0.80 to 0.94 with $\rho=0.10$. The same happens on the development tables with polishing and with the tail probability of TabPFN, which obtain 0.139 and 0.096 against 0.238 of the marginal detector. In a swapped row, the value of each of the two attributes is accompanied by the value of the other one, and when several exchanges touch the same row, the row may even contain the same value twice. Thus, a flexible regressor fitted on a table where 10\% to 35\% of the cells are swapped learns to predict each swapped value from its partner. This is the situation that Proposition~\ref{S-prop:signature} excludes, since there the rest of the row is clean.

Finally, the ranking of the methods on the test tables is the same as on the development tables, where CellPFN obtained the best results (Table~\ref{S-tab:prior}), against 0.796 and 0.655 of TabPFN-impute, 0.606 and 0.514 of cellMCD (whose 12 and 9 failed configurations count as 0), and 0.399 and 0.365 of the prediction phase of polishing with gradient boosting.

We have also checked that these conclusions do not depend on how the grid was built. From these checks we can point out the following:
\begin{itemize}
\item The primary measure only uses the numeric cells. On the categorical cells of the 21 core and 22 external tables with categorical attributes, CellPFN obtains 0.306 and 0.286 with seed 0, against 0.213 and 0.215 of the marginal detector, which scores each category by its frequency, and 0.139 and 0.146 of GBDT-prior. However, the difference with the marginal detector is not significant (14 of 21 and 14 of 22 tables, $p=0.08$ and $p=0.10$), and on the external subset TabPFN-impute, scored with one minus the predicted probability of the observed category, obtains 0.526 against 0.325 of CellPFN, in 20 of the 21 tables. Therefore, CellPFN is much weaker in the categorical attributes, where a corrupted cell can only be detected through the rest of its row.
\item Within each attribute, the nAUPRC of CellPFN is 0.856 and 0.844 on the two grids (seeds 0 to 4), slightly above its nAUPRC over the whole table (0.847 and 0.830). Therefore, its ranking does not come from separating the corrupted attributes from the clean ones. With seed 0, the nAUPRC within the attribute of most references is between 0.06 and 0.22 higher than over the whole table, for instance 0.661 and 0.623 for cellMCD, so part of their deficit comes from ranking clean attributes above corrupted ones. The exceptions are polishing and RVAE, which gain at most 0.04. The order of some references changes, since the marginal detector moves ahead of DDC, and TabPFN-impute reaches the level of CellPFN on the core grid (0.845 against 0.855, CellPFN better in 32 of 53 tables, $p=0.15$), whereas on the external grid it remains 0.135 below. CellPFN remains better than every other reference within the attribute by at least 0.13.
\item The advantage of CellPFN over cellMCD holds for every contamination rate of the grid. With $\rho=0.05$, 0.10 and 0.20 on the core grid, CellPFN obtains 0.811, 0.849 and 0.871, against 0.506, 0.543 and 0.581 of cellMCD.
\item In the seven tables with more than 64 numeric attributes, beyond the range of the prior, CellPFN obtains 0.872 and 0.832 on the two grids, against 0.559 and 0.529 of cellMCD. On the subset of TabPFN-impute, CellPFN is better than it on the external grid (0.863 against 0.762, in 6 of the 7 tables), but not on the core grid (0.887 against 0.912, better in 3 of the 7 tables).
\item On the configurations discarded by the damage screen, which are 1\,538 core and 980 external configurations with a defined nAUPRC, CellPFN obtains 0.788 and 0.765 (0.771 and 0.743 with the network of seed 0), against 0.357 and 0.360 of DDC and 0.670 and 0.600 of GBDT-prior. Moreover, it is better than DDC, PANDA and the marginal detector in at least 47 of the 51 or 52 tables, so the screen does not favor it.
\item With realistic contamination rates, that is, $\rho\in\{0.01,0.02\}$ in all the attributes and without screening (1\,378 configurations), CellPFN obtains 0.721 with seed 0, against 0.582 of PANDA, 0.546 of GBDT-prior, 0.543 of the factorized Gaussian, 0.403 of cellMCD and 0.353 of DDC. Moreover, it is better than each of them in at least 44 of the 53 tables. At these rates, TabPFN-impute has been run on every configuration, and it obtains 0.659. CellPFN is better in 33 of the 53 tables ($p=0.007$), although TabPFN-impute remains better in \mech{swap} (0.475 against 0.312), in \mech{cross\_column\_value} (0.676 against 0.645) and in \mech{boundary\_clip} (0.636 against 0.626), and most of the difference comes from \mech{column\_swap} (0.633 against 0.116). Section~\ref{S-sec:res-decisions} analyzes the decisions at these rates.
\item The injected values do not always respect the resolution of their attribute, which gives an artificial signature to some mechanisms in attributes with integer or rounded values. When the corrupted values are rounded to the resolution of their attribute, CellPFN loses 0.011 on the core subset and 0.003 on the external subset. Its losses are concentrated in \mech{additive\_gaussian} and \mech{replace\_uniform} (0.035 and 0.034), whereas the robust and marginal methods do not change (differences of at most 0.005). TabPFN-impute, evaluated in this way on the core subset, loses 0.002, and at most 0.007 in any mechanism. Therefore, a small part of the result of CellPFN in two mechanisms comes from this signature, which does not change any conclusion. On the other hand, the same check shows that GBDT-prior depends much more on it (Section~\ref{S-sec:res-learners}).
\end{itemize}

\subsection{Mechanisms and Masks Outside the Prior}
\label{S-sec:res-outside}

The final networks contain every injected mechanism of the core and external groups in their prior. Therefore, their results on the test tables measure the generalization to new tables, but not to new corruption processes. In this section we study the latter in two ways: by removing each family of mechanisms from the prior, and with the noise-model group, whose mechanisms and mask structures were designed independently of our prior.

\subsubsection{Leave-One-Family-Out on the Test Tables}

Table~\ref{S-tab:lofo} shows the effect of removing one family of mechanisms from the prior of CellPFN. For each family, three networks have been trained without it, with the seeds 0, 1 and 2. Each of them is compared with the network of CellPFN of the same seed on the configurations of the mechanisms of the family, with the injection seed of the same index. For reference, Table~\ref{S-tab:lofo} also includes the nAUPRC of the marginal detector, which only sees the attribute of the cell, and the change of GBDT-prior when it is trained without the family (seed 0). Each family also contains the parametric mechanisms of Table~\ref{S-tab:mechanisms} that are close to its injected ones, which are removed with it. That is, the additive family also contains \mech{multiplicative\_noise} and \mech{heavy\_tail\_noise}, the format family contains \mech{random\_quantization}, and the systematic family contains \mech{affine\_distortion}, \mech{monotone\_warp} and \mech{drift}. Therefore, the closest mechanism that stays in these priors is \mech{multiplicative\_noise} when the format family, which contains \mech{unit\_error}, is removed. For this reason, we have trained three more networks in which \mech{multiplicative\_noise} is removed together with the format family. Their changes are $-0.044$ in \mech{coarse\_rounding}, $-0.034$ in \mech{unit\_error} and $-0.021$ in \mech{digit\_transposition}, and these are the values reported in Table~\ref{S-tab:lofo} and in Table~\ref{tab:lofo} of the paper. The networks that keep \mech{multiplicative\_noise} lose 0.040, 0.027 and 0.016, respectively. Thus, the transfer to the format mechanisms barely depends on that neighbor. Moreover, the cells of \mech{swap} and \mech{boundary\_clip} that fall back to a spike in the test protocol remain detectable by the networks without their family, so the losses in these two mechanisms are lower bounds of the losses on their genuine corruptions. Please note that the cells whose corrupted value would coincide with the original one fall back to a spike in the prior (Section~\ref{S-sec:method-corruption}), except in the networks without the additive family, which leave them clean so that their prior contains no spike.

\begin{table*}[t]
\centering
\caption{Leave-One-Family-Out on the Test Tables. For Each Mechanism, nAUPRC of the Marginal Detector and of the Single Networks of CellPFN, Change in nAUPRC when Its Family Is Removed from the Prior (Mean and Range of Three Seeds, and Tables in which the Network Without the Family Is Worse), and Change of GBDT-prior (Seed 0)}
\label{S-tab:lofo}
\footnotesize
\begin{tabular}{llrrrcrr}
\toprule
Family & Mechanism & Marginal & CellPFN & Change & Range over seeds & Worse & GBDT-prior \\
\midrule
\multirow{2}{*}{Additive} & additive\_gaussian & 0.289 & 0.740 & $-$0.154 & $-$0.184 to $-$0.128 & 52/52 & $-$0.079 \\
 & spike & 0.711 & 0.985 & $-$0.053 & $-$0.074 to $-$0.042 & 50/52 & $-$0.132 \\
\midrule
\multirow{2}{*}{Replacement} & replace\_uniform & 0.356 & 0.826 & $-$0.024 & $-$0.035 to $-$0.009 & 42/53 & $-$0.023 \\
 & swap & 0.084 & 0.450 & $-$0.107 & $-$0.119 to $-$0.096 & 47/49 & $-$0.038 \\
\midrule
\multirow{2}{*}{Atoms} & sentinel & 0.668 & 0.933 & $-$0.035 & $-$0.047 to $-$0.024 & 40/53 & $-$0.134 \\
 & boundary\_clip & 0.286 & 0.882 & $-$0.155 & $-$0.179 to $-$0.135 & 48/51 & $-$0.195 \\
\midrule
\multirow{2}{*}{Cross-column} & column\_swap & 0.385 & 0.625 & $-$0.049 & $-$0.074 to $-$0.019 & 37/52 & $-$0.032 \\
 & cross\_column\_value & 0.350 & 0.729 & $-$0.013 & $-$0.028 to +0.001 & 36/50 & $-$0.022 \\
\midrule
\multirow{3}{*}{Format$^\ast$} & coarse\_rounding & 0.522 & 0.863 & $-$0.044 & $-$0.049 to $-$0.037 & 47/51 & $-$0.073 \\
 & unit\_error & 0.567 & 0.927 & $-$0.034 & $-$0.040 to $-$0.026 & 51/52 & $-$0.151 \\
 & digit\_transposition & 0.492 & 0.816 & $-$0.021 & $-$0.034 to $-$0.012 & 46/51 & $-$0.113 \\
\midrule
\multirow{2}{*}{Systematic} & constant\_shift & 0.380 & 0.855 & $-$0.205 & $-$0.223 to $-$0.189 & 50/50 & $-$0.042 \\
 & sign\_flip & 0.500 & 0.881 & $-$0.095 & $-$0.111 to $-$0.083 & 51/52 & $-$0.170 \\
\bottomrule
\multicolumn{8}{@{}l}{\scriptsize $^\ast$The networks are trained without the format family and without \mech{multiplicative\_noise}; GBDT-prior, without the format family.}\\
\end{tabular}
\end{table*}

From these results we can point out the following:
\begin{itemize}
\item Removing a family lowers the detection of each of its mechanisms in every seed, except for \mech{cross\_column\_value} with seed 2 (+0.001). On the contrary, with the networks of seed 0 on the subset with $\rho=0.10$ and all the attributes, the detection of the mechanisms of the other families barely changes, with a pooled change between $-0.008$ and $+0.002$ for each family and between $-0.031$ and $+0.019$ for single mechanisms. The exception is the additive family, whose removal lowers the other mechanisms by 0.026 on average, and by 0.047, 0.044, 0.040 and 0.034 in \mech{swap}, \mech{replace\_uniform}, \mech{coarse\_rounding} and \mech{sign\_flip}. Its small perturbations seem to teach the network to compare each value with the rest of its row, which also serves for these mechanisms. Therefore, what the networks detect outside the prior is what the rest of the prior teaches them, and not a general notion of anomaly.
\item The mechanisms that produce isolated values far from the rest of their attribute largely transfer from the other families. In particular, \mech{cross\_column\_value}, \mech{digit\_transposition} and \mech{unit\_error} lose between 0.013 and 0.034. \mech{spike} loses 0.053, but it keeps 0.93 against 0.71 of the marginal detector.
\item The mechanisms whose corrupted values could also belong to a legitimate table transfer only partially. This is the case of the values that keep the marginal distribution, such as those of \mech{swap}, which loses 0.107 of 0.450. As Section~\ref{S-sec:method-signatures} anticipates, the other substitutions of the prior already teach the network to compare the value with the rest of the row, but with a reference law that is not the marginal of the attribute. It is also the case of the small perturbations of \mech{additive\_gaussian}, which lose 0.154 of 0.740, and of the corruptions that create a coherent group of values, such as the atoms of \mech{boundary\_clip} ($-0.155$) or the shifted values of \mech{constant\_shift} ($-0.205$). Without these mechanisms, the only atoms and groups of the prior are legitimate, and the network learns to accept them, as Proposition~\ref{S-prop:tractable} anticipates for the atoms. Therefore, the detectability of a mechanism from its attribute alone is not enough to predict its transfer. In fact, the Spearman correlation between the change and the nAUPRC of the marginal detector over the 13 mechanisms is only 0.32 ($p=0.28$).
\item GBDT-prior shows the same dependence on the prior. Its losses are larger for \mech{spike} ($-0.132$), for the atoms ($-0.134$ and $-0.195$) and for the mechanisms of formats and signs (from $-0.073$ to $-0.170$), whose evidence it reads from the magnitude, the digits and the sign of the value. On the other hand, they are smaller for \mech{swap} and \mech{constant\_shift}, which it detects poorly even when they are in its prior.
\item Without a family in its prior, the network of seed 0 obtains 0.754 on the mechanisms of that family over the whole grids, against 0.714 of TabPFN-impute on the same configurations (better in 34 of 53 tables, $p=0.009$) and 0.827 of the network of CellPFN of the same seed, which is better in the 53 tables (0.839 for CellPFN). That is, about two thirds of the advantage of a network over TabPFN-impute on these configurations come from having each family in its prior. The network without the family is at the level of TabPFN-impute on the core grid (0.753 against 0.756, $p=0.90$), and better on the external one (0.755 against 0.646). It is clearly worse in \mech{swap} ($-0.195$), \mech{constant\_shift} ($-0.095$) and \mech{additive\_gaussian} ($-0.078$), whose evidence is the dependence on the rest of the row, and clearly better in \mech{column\_swap} ($+0.472$), where TabPFN-impute only obtains 0.105.
\end{itemize}

\subsubsection{Noise Models of an External Taxonomy}

Table~\ref{S-tab:nm} shows the results on the noise-model group. CellPFN obtains 0.651 on average over the five seeds (0.621 for its single networks). With seed 0, it obtains 0.648, against 0.414 of the best method of robust statistics, which is cellMCD after the robust transformation. TabPFN-impute is the best reference without a prior in this group. On the whole grid with seed 0, CellPFN obtains 0.648 against its 0.468, and it is better in 42 of the 53 tables (Section~\ref{S-sec:tabpfn-full}), and on the subset with $\rho=0.10$ and all the attributes, CellPFN obtains 0.696 against 0.518. Moreover, CellPFN is better than every reference without a prior in at least 37 of the 50 to 53 tables. Please note that on this subset polishing obtains 0.565, above TabPFN-impute, so TabPFN-impute is the strongest reference only on the whole grid. On the contrary, GBDT-prior obtains 0.658 with seed 0, and its difference with CellPFN on the same seed is not significant ($-0.011$, CellPFN better in 28 of 53 tables, $p=0.90$), nor with the single network of seed 0 ($-0.026$, 26 of 53 tables, $p=0.67$). From these results we can point out the following:
\begin{itemize}
\item The end model, which sends every value beyond the opposite end of its attribute, is detected by almost every method, since its values have a marginal signature (0.945 for CellPFN, and 0.985 against 0.926 of TabPFN-impute on the subset).
\item The masks that differ from those of the prior do not prevent detection. The row models, which corrupt several selected attributes of each selected row together (only the numeric ones in the permutation model), obtain 0.60 to 0.84 with CellPFN, against 0.21 to 0.43 of cellMCD. However, they make the predictors from the rest of the row fail, since the other selected attributes of the row are also corrupted, and TabPFN-impute only obtains 0.04 to 0.14 on its subset and at most 0.12 on the whole grid. The boundary model, which corrupts the rows closest to the class boundary, obtains 0.646 with CellPFN, against 0.346 of the factorized Gaussian, and 0.809 against 0.091 of TabPFN-impute on the subset.
\item The interval model, which moves a value to a neighboring decile of its attribute, is not detected by CellPFN (0.100) nor by the robust methods (at most 0.14). Its values stay inside the range of their attribute and close to their original value. Thus, as Proposition~\ref{S-prop:signature} predicts for nearly marginal-preserving corruptions that are not in the prior, the only evidence against them is a weak deviation from the rest of the row. GBDT-prior and TabPFN-impute obtain 0.627 and 0.475 in this model (0.412 for TabPFN-impute on the whole grid). The result of GBDT-prior comes from the digits of the new values. The reference implementation draws them from a continuous interval even in attributes with integer values, and GBDT-prior reads the number of significant digits of the cell (Section~\ref{S-sec:res-learners}). On the contrary, the result of TabPFN-impute does not come from the digits, since it obtains 0.469 on its subset when the values are rounded to the resolution of their attribute. Therefore, a predictor of each attribute from the rest of its row finds part of the evidence against these values, which CellPFN does not weigh without a similar mechanism in its prior.
\item When the corrupted values are rounded to the resolution of their attribute, CellPFN obtains 0.628 on this group with seed 0, against at most 0.399 of the references without a prior on the whole grid, and 0.669 against 0.514 of TabPFN-impute on its subset. On the contrary, GBDT-prior falls from 0.658 to 0.392.
\end{itemize}

\begin{table*}[t]
\centering
\caption{nAUPRC on the Noise-Model Group (Test Tables, Mean over Tables). Whole Grid: Mean of Seeds (Seed 0 for GBDT-prior). $^\ast$Subset with $\rho=0.10$, All the Attributes and Seed 0. The Best Value of Each Group Is in Bold}
\label{S-tab:nm}
\footnotesize
\setlength{\tabcolsep}{4pt}
\begin{tabular}{lrrrrrrrr}
\toprule
 & \multicolumn{6}{c}{Whole grid} & \multicolumn{2}{c}{Subset$^\ast$} \\
\cmidrule(lr){2-7}\cmidrule(lr){8-9}
Model & CellPFN & GBDT-prior & cellMCD & DDC & PANDA & Fact. Gauss. & CellPFN & TabPFN-impute \\
\midrule
Symmetric uniform & 0.616 & \textbf{0.680} & 0.400 & 0.330 & 0.392 & 0.411 & 0.618 & \textbf{0.737} \\
Symmetric Gaussian & 0.462 & \textbf{0.612} & 0.274 & 0.191 & 0.232 & 0.271 & 0.480 & \textbf{0.608} \\
Symmetric interval & 0.100 & \textbf{0.627} & 0.097 & 0.048 & 0.068 & 0.112 & 0.171 & \textbf{0.475} \\
Symmetric end & \textbf{0.945} & 0.710 & 0.676 & 0.635 & 0.755 & 0.703 & \textbf{0.985} & 0.926 \\
Boundary Gaussian & \textbf{0.646} & 0.606 & 0.236 & 0.225 & 0.173 & 0.346 & \textbf{0.809} & 0.091 \\
Row-wise uniform & 0.661 & \textbf{0.705} & 0.318 & 0.343 & 0.235 & 0.375 & \textbf{0.755} & 0.071 \\
Row-wise Gaussian & 0.604 & \textbf{0.675} & 0.207 & 0.210 & 0.176 & 0.295 & \textbf{0.708} & 0.042 \\
Row-wise permutation & \textbf{0.837} & 0.535 & 0.431 & 0.444 & 0.297 & 0.255 & \textbf{0.924} & 0.141 \\
\midrule
Mean & 0.651 & \textbf{0.658} & 0.381 & 0.344 & 0.362 & 0.396 & \textbf{0.696} & 0.518 \\
Mean, rounded values & \textbf{0.628} & 0.392 & 0.377 & 0.347 & 0.369 & 0.399 & \textbf{0.669} & 0.514 \\
\bottomrule
\end{tabular}
\end{table*}

\subsubsection{Detectability and Predictability of the Attribute}

Proposition~\ref{S-prop:signature} also predicts how the detection of a marginal-preserving corruption depends on the attribute. In order to check it, we have computed the cross-validated $R^2$ of a gradient boosting model that predicts each numeric attribute of the test tables from the rest of its row. Then, we have computed the nAUPRC within each attribute when \mech{swap} or \mech{spike} are injected in all the attributes with $\rho=0.10$, which gives 1\,340 attributes of 53 tables. As we can observe in Fig.~\ref{fig:r2} of the paper, the marginal detector does not detect \mech{swap} at any level of $R^2$ (between 0.10 and 0.16). These values are not zero because of the cells of \mech{swap} that fall back to a spike (Section~\ref{S-sec:fw-injection}). When those cells are left clean, the marginal detector obtains 0.008 to 0.012 at every level of $R^2$, as Proposition~\ref{S-prop:signature} states. Please note that \mech{swap} only approximates the conditions of the proposition, since it draws the new value from the observed attribute, including the cell itself, and the cells whose value would not change are not corrupted. However, CellPFN goes from 0.37 in the attributes with $R^2\le0.5$ to 0.70 in those with $R^2>0.95$ (Spearman correlation of 0.47), and from 0.22 to 0.48 without the spikes. GBDT-prior follows the same trend at a lower level. On the contrary, \mech{spike} is detected in every attribute, even by the marginal detector (0.86 to 0.98). Therefore, as the proposition states, the evidence against a marginal-preserving corruption is the dependence of the attribute on the rest of its row, and it grows quickly when that dependence is strong. This explains why \mech{swap} is the weakest core mechanism of the methods of Table~\ref{tab:mech} of the paper.

\subsection{Prior Versus Learner}
\label{S-sec:res-learners}

Table~\ref{S-tab:learners} compares the learners trained on a corruption prior with three references that do not use one. The twin and PFN-obs share the prior with observational masses, whereas the late-fusion network and GBDT-prior share the prior of CellPFN. Therefore, the comparison separates three factors, which are the supervision of the corruption, the access of the scorer to the value of the cell together with the rest of the table, and the architecture. In order to compare the learners under the same conditions, CellPFN is represented in this section by its single networks, and none of the learners is averaged over training runs.

\begin{table}[t]
\centering
\caption{Learners Trained on a Corruption Prior (Single Networks) and References Without It (nAUPRC on the Test Tables, Mean over Tables)}
\label{S-tab:learners}
\footnotesize
\setlength{\tabcolsep}{3pt}
\begin{tabular}{lrrrrr}
\toprule
 & & & Noise & \multicolumn{2}{c}{Rounded values$^\ast$} \\
\cmidrule(lr){5-6}
Learner & Core & External & models & Core & External \\
\midrule
\multicolumn{6}{l}{\textit{Prior of CellPFN}} \\
CellPFN & 0.829 & 0.806 & 0.621 & 0.840 & 0.847 \\
Late fusion$^\dagger$ & 0.786 & 0.742 & 0.605 & --- & --- \\
GBDT-prior$^\dagger$ & 0.736 & 0.652 & 0.658 & 0.528 & 0.600 \\
GBDT-prior, no digits$^\dagger$ & 0.696 & 0.697 & 0.504 & 0.655 & 0.680 \\
\midrule
\multicolumn{6}{l}{\textit{Prior with observational masses}} \\
PFN-obs & 0.840 & 0.611 & 0.580 & --- & --- \\
Twin & 0.796 & 0.529 & 0.507$^\dagger$ & --- & --- \\
\midrule
\multicolumn{6}{l}{\textit{Without a corruption prior}} \\
TabPFN-impute$^\ast$ & 0.826 & 0.707 & 0.518 & 0.824 & --- \\
Polishing$^\ast$ & 0.566 & 0.562 & 0.565 & --- & --- \\
cellMCD & 0.545 & 0.535 & 0.381 & 0.579 & 0.580 \\
\bottomrule
\multicolumn{6}{@{}p{0.95\columnwidth}@{}}{\scriptsize $^\ast$Subset with $\rho=0.10$ and all the attributes, where CellPFN obtains 0.852, 0.850 and 0.677.}\\
\multicolumn{6}{@{}p{0.95\columnwidth}@{}}{\scriptsize $^\dagger$One network or model (seed 0), where the single network of CellPFN of seed 0 obtains 0.834, 0.816 and 0.632.}
\end{tabular}
\end{table}

From these results we can point out the following:
\begin{itemize}
\item The prior turns a simple learner into a detector that is better than the methods without a prior on the main grid. GBDT-prior uses the same type of model as the prediction phase of polishing, but it is trained on the prior to predict the corruption of the cell instead of its value. On the development tables, it obtains 0.788 against 0.399 of polishing on the core grid (better in 18 of 20 tables), and 0.647 against 0.365 on the external grid (19 of 20 tables). On the test tables, it obtains 0.736 and 0.652 on the two grids, above the robust and classical methods, such as cellMCD (0.545 and 0.535) and PANDA (0.506 and 0.518). However, it is below TabPFN-impute on the subset (0.741 against 0.826 on the core grid).
\item A large part of this result comes from a shortcut that the prior allows. When the corrupted values are rounded to the resolution of their attribute (Section~\ref{S-sec:res-test}), GBDT-prior falls from 0.741 to 0.528 on the core subset and from 0.670 to 0.600 on the external one. That is, it falls to the level of DDC (0.530) and below cellMCD (0.579), whereas CellPFN only loses 0.012 and 0.004. The largest losses appear in \mech{additive\_gaussian}, \mech{replace\_uniform} and \mech{constant\_shift} (about 0.4), whose values leave the grid of an attribute with integer or rounded values. Among its features, GBDT-prior receives the number of significant digits of the cell and of its attribute. Since most corruptions of the prior break the resolution of the attribute, it has learned that a value outside the grid is corrupted. The noise-model group shows the same effect, where GBDT-prior obtains 0.658 against 0.632 of the single network of CellPFN of seed 0, but 0.392 against 0.613 when the values are rounded (Section~\ref{S-sec:res-outside}).
\item When the same learner is trained without these two features, it obtains 0.696 and 0.697 on the two grids. With rounding, it only loses 0.043 and 0.030 on the subsets, instead of 0.213 and 0.070. Without them, it is still better than cellMCD (0.696 and 0.697 against 0.546 and 0.536), and worse than CellPFN in 52 and 47 of the 53 tables. Therefore, the prior defines what can be learned, but a learner with hand-made features may rely on the evidence that is easiest to read. The networks, which receive the raw values, depend much less on this evidence, and a prior whose corruptions respect the resolution of their attribute would remove it for every learner.
\item The prior does not explain the whole result. CellPFN is better than GBDT-prior by 0.098 on the core grid (38 of 53 tables) and by 0.164 on the external grid (46 of 53). The differences are concentrated in the mechanisms that need the rest of the row or of the table, such as \mech{sign\_flip} (0.89 against 0.63) and \mech{swap} (0.45 against 0.24). The hand-made features of GBDT-prior summarize the row with a few residuals, whereas the attention of CellPFN compares the cell with the whole table.
\item The access of the scorer to the value of the cell together with the rest of the table seems to matter more than the supervision. The late-fusion network has the prior, the architecture and the corruption labels of CellPFN, but it sees the value of the cell only after the last block. Since its training differs in other aspects (Section~\ref{S-sec:method-late}), this comparison does not isolate the effect of the joint attention. With seed 0, it obtains 0.786 on the core grid, against 0.834 of CellPFN with the same seed, which is better in 49 of the 53 tables ($p<0.001$). Thus, it is at the level of the unsupervised twin (0.801 with seed 0, $p=0.60$), which has the same architecture but is trained by masked reconstruction. The late-fusion network is below CellPFN in every core mechanism, from 0.016 in \mech{spike} to 0.082 in \mech{constant\_shift}. Therefore, the supervision of the corruption does not compensate for scoring each cell from a representation of its row in which the cell is absent, which agrees with the advantage of attending to the cell jointly with the rest of the table. On the external grid, the late-fusion network obtains 0.742 against 0.816 of CellPFN with seed 0 (better in 47 of the 53 tables), and on the noise-model group the difference is not significant (0.605 against 0.632, $p=0.16$). On the other hand, it is 0.206 above the twin on the external grid, whose prior does not contain the external mechanisms, so the contents of the prior explain this part of the result.
\end{itemize}

Finally, the analysis of the rows with several corrupted cells shows that the advantage of the joint network does not come from explaining away several corrupted cells within a row. On the development tables, the advantage of PFN-obs over the twin is almost the same in rows with one, two, or three or more corrupted cells (0.048, 0.051 and 0.041 on the core group). The propagation of a large error to the clean cells of its row exists in the twin, whose rate of false positives in the clean cells rises from 1.32\% in clean rows to 1.76\% in rows with one corrupted cell. However, this propagation is small, and it is almost absent in the joint network (1.15\% and 1.36\%).

\subsection{Decisions, Calibration and False Positives}
\label{S-sec:res-decisions}

\begin{figure*}[t]
\centering
\includegraphics[width=\textwidth]{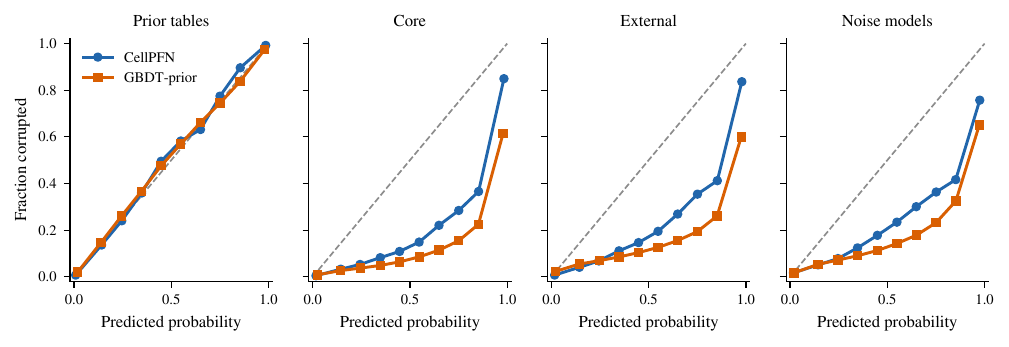}
\caption{Reliability of the probabilities of CellPFN and GBDT-prior, with all the numeric cells pooled in ten bins: on 1\,000 new tables drawn from the prior, and on the test tables with the core, external and noise-model mechanisms (CellPFN with injection seeds 0 to 4, GBDT-prior with seed 0).}
\label{S-fig:reliability}
\end{figure*}

The learners trained on the prior return probabilities, so their calibration can first be checked where it is defined, that is, on tables drawn from the prior itself. We have drawn 1\,000 new tables from the prior of CellPFN, with the same ranges of $n$ and $d$ as in training. As we can observe in Figure~\ref{S-fig:reliability}, both learners are calibrated on them. The expected calibration error of all the cells pooled in 15 bins is 0.003 for CellPFN (0.001 for a single network) and 0.003 for GBDT-prior, and the mean probability of a table estimates its contamination without bias (0.122 and 0.120 on average, against a true rate of 0.121). With the threshold of 0.5, CellPFN obtains a precision of 0.93 and a recall of 0.79 per table, and it flags 0.03\% of the cells on average in the 114 clean tables of this sample (at most 3.3\%). Therefore, within the prior, the networks approximate the posterior well, and the threshold of 0.5 is the Bayes decision for the expected number of errors.

On the real test tables, however, the same probabilities are overconfident. The cells to which CellPFN gives a probability between 0.4 and 0.6 are corrupted in 11\% to 15\% of the cases on the core grid, and the curve of Figure~\ref{S-fig:reliability} only approaches the diagonal above 0.9. The ranking of the cells is still good, and the expected calibration error per table is low (0.051 and 0.059 on the two grids), since most cells receive probabilities close to zero. However, the mean probability of a table overestimates its contamination, with 0.128 against 0.081 on the core grid and 0.141 against 0.096 on the external grid over the five seeds, and a median excess of 0.02 per configuration.

Table~\ref{S-tab:decisions} shows the decisions of each method with its own rule, which is the threshold of 0.5 for the learners trained on the prior, the cutoff $\sqrt{\chi^2_{1,0.99}}$ of the standardized residuals for DDC and cellMCD, and two interquartile ranges for TabPFN-impute. A configuration where a method fails counts as one without flags. From these results we can point out the following:
\begin{itemize}
\item On the core and external grids, CellPFN flags a fraction of cells close to that of DDC (9.4\% and 10.9\%, against 10.9\% and 11.1\%), whereas cellMCD flags 14\% to 15\%. However, its precision is 0.79 instead of 0.43 to 0.47, and its recall is also higher, so its $F_1$ is 0.76 to 0.77, against 0.44 to 0.48. The robust transformation makes DDC more conservative, which raises its precision to 0.58 and lowers its recall.
\item TabPFN-impute takes better decisions than DDC and cellMCD, with an $F_1$ of 0.72, 0.61 and 0.46 on the core, external and noise-model grids, but below the 0.77, 0.76 and 0.59 of CellPFN. With realistic contamination rates its recall stays high (0.80), but its precision falls to 0.42, against 0.68 of CellPFN.
\item Averaging the five networks improves the precision by 0.03 to 0.07 with respect to a single network, with almost the same recall, and it flags fewer cells.
\item GBDT-prior flags more cells than CellPFN and loses precision (0.59 to 0.60). On the noise-model group, where its digit features help it, both learners obtain the same $F_1$ (0.59).
\item With realistic contamination rates, the precision of the cutoffs of DDC and cellMCD falls to 0.16 to 0.25, since they keep flagging 8\% to 11\% of the cells when only 1\% or 2\% are corrupted. CellPFN flags 2.9\% and 3.8\% of the cells with $\rho=0.01$ and 0.02, with a precision of 0.64 and 0.72 and a recall of 0.73 and 0.76, respectively. Its decisions are still the best, although it overestimates the contamination by a factor of four (0.068 against 0.016).
\end{itemize}

\begin{table}[t]
\centering
\caption{Decisions of Each Method with Its Own Rule on the Test Tables (Seed 0, Mean over Tables): Fraction of Flagged Cells, Precision (over the Configurations with at Least One Flag), Recall and $F_1$, and Mean Probability Against the True Contamination}
\label{S-tab:decisions}
\footnotesize
\setlength{\tabcolsep}{2.5pt}
\begin{tabular}{llrrrrc}
\toprule
Grid & Method & Flag.\,(\%) & Prec. & Rec. & $F_1$ & Rate (est./true) \\
\midrule
\multirow{7}{*}{Core} & CellPFN & 9.4 & 0.79 & 0.82 & 0.77 & 0.128/0.081 \\
 & Single network & 10.2 & 0.76 & 0.83 & 0.75 & 0.128/0.081 \\
 & GBDT-prior & 13.3 & 0.60 & 0.82 & 0.62 & 0.165/0.081 \\
 & cellMCD & 14.4 & 0.43 & 0.71 & 0.46 & ---/0.081 \\
 & DDC & 10.9 & 0.47 & 0.64 & 0.48 & ---/0.081 \\
 & DDC (tr.) & 7.3 & 0.58 & 0.57 & 0.51 & ---/0.081 \\
 & TabPFN-impute & 8.1 & 0.71 & 0.79 & 0.72 & ---/0.081 \\
\midrule
\multirow{7}{*}{External} & CellPFN & 10.9 & 0.79 & 0.81 & 0.76 & 0.142/0.096 \\
 & Single network & 11.4 & 0.76 & 0.81 & 0.75 & 0.140/0.096 \\
 & GBDT-prior & 12.5 & 0.59 & 0.66 & 0.54 & 0.153/0.096 \\
 & cellMCD & 14.6 & 0.44 & 0.65 & 0.44 & ---/0.096 \\
 & DDC & 11.1 & 0.47 & 0.58 & 0.46 & ---/0.096 \\
 & DDC (tr.) & 6.9 & 0.58 & 0.50 & 0.47 & ---/0.096 \\
 & TabPFN-impute & 7.2 & 0.66 & 0.65 & 0.61 & ---/0.096 \\
\midrule
\multirow{7}{*}{\shortstack[l]{Noise\\models}} & CellPFN & 9.0 & 0.73 & 0.63 & 0.59 & 0.124/0.087 \\
 & Single network & 9.9 & 0.68 & 0.64 & 0.58 & 0.124/0.087 \\
 & GBDT-prior & 11.3 & 0.63 & 0.70 & 0.59 & 0.136/0.087 \\
 & cellMCD & 13.0 & 0.36 & 0.53 & 0.33 & ---/0.087 \\
 & DDC & 9.9 & 0.39 & 0.47 & 0.35 & ---/0.087 \\
 & DDC (tr.) & 6.1 & 0.51 & 0.40 & 0.37 & ---/0.087 \\
 & TabPFN-impute & 6.0 & 0.52 & 0.48 & 0.46 & ---/0.087 \\
\midrule
\multirow{6}{*}{\shortstack[l]{Low\\rates}} & CellPFN & 3.4 & 0.68 & 0.74 & 0.65 & 0.068/0.016 \\
 & Single network & 5.5 & 0.61 & 0.75 & 0.60 & 0.073/0.016 \\
 & GBDT-prior & 7.2 & 0.43 & 0.70 & 0.42 & 0.098/0.016 \\
 & cellMCD & 10.9 & 0.19 & 0.66 & 0.22 & ---/0.016 \\
 & DDC & 8.2 & 0.21 & 0.64 & 0.25 & ---/0.016 \\
 & TabPFN-impute & 3.4 & 0.42 & 0.80 & 0.52 & ---/0.016 \\
\bottomrule
\end{tabular}
\end{table}

Therefore, the calibration of the learners is a property of the prior, and it is lost where the real tables differ from it. The largest excesses of the estimated contamination appear in the same tables where CellPFN flags many cells without any injection, such as GesturePhaseSegmentationProcessed, pumadyn32nh or wall-robot-navigation, which suggests that both effects have the same origin.

On the clean development tables, CellPFN flags on average 1.1\% of the cells, with a median of 0.05\% and a maximum of 10.6\% (1.4\% to 2.1\% on average for its single networks). On the clean training part of the test tables, it flags on average 3.0\% of the cells, with a median of 0.2\% and a maximum of 33\% (3.6\% to 4.5\% on average for its single networks, and 3.0\% to 3.2\% for CellPFN over the five splits), in tables such as GesturePhaseSegmentationProcessed, wall-robot-navigation or maternal\_health\_risk. Please note that these rates are not specific to CellPFN. With their own cutoff, DDC and cellMCD flag on average 7.5\% and 9.5\% of the cells of the clean test tables (3.8\% and 5.4\% after the robust transformation), where cellMCD fails in 4 tables and its transformed version in 2, which count as tables without flags, and GBDT-prior flags 5.1\% (median of 1.4\%). Repairing those cells harms the learners in a few tables, which explains part of the negative mean gains of Section~\ref{S-sec:res-utility}. We have identified three types of false positives:
\begin{itemize}
\item Unstable false positives, which depend on the training run, since one network flags 18\% to 26\% of an attribute and the others flag nothing. The average of the five networks removes most of them. For instance, on the test tables, Food\_Delivery\_Time goes from 36\% with one of the networks to 3\% with the average, and california\_housing from 10.5\% to 0.4\%.
\item Legitimate point masses. In the development table pendigits, the fraction of flagged cells of each attribute equals the weight of its most frequent value (39.9\% against 40.0\% in one attribute). This happens because coordinates normalized to a bounded range accumulate at the bounds, and they look like \mech{boundary\_clip} or \mech{sentinel}. With the five networks averaged, 27\% of the flags on the clean test tables fall on the most frequent value of a numeric attribute with a point mass. This is the ambiguity of Observation~\ref{S-obs:equivalence}, which CellPFN resolves towards corruption since those mechanisms are in its prior. On the contrary, PFN-str, which does not contain them, flags at most 4\% of the cells of any clean development table.
\item Structure outside the prior. The rates above only count the numeric cells. CellPFN also scores the categorical cells, and there the rate of flags grows with the number of levels of the attribute, from 3\% to 4\% with at most five levels to 26\% with more than 20. Among the numeric cells, most flags are concentrated in a few tables whose numeric attributes have a structure that the prior does not cover. This is the case of the time-series features of GesturePhaseSegmentationProcessed, which every network flags.
\end{itemize}

Averaging the five networks is the only mitigation that we have found that does not add a new hyperparameter. Neither resampling the context at inference time nor averaging the weights during training removes the unstable false positives, since their variability comes from the training run and not from the context, and training PFN-obs three times longer increases them. This agrees with the analysis of Hülskamp et al.~\cite{S-hulskamp2026amortize}, in which the amortization error of PFNs is largest in the regions that are rare under the prior, appears as disagreement between independently trained networks, and is reduced by averaging them. On the other hand, raising the rate of clean tables in the prior from 0.1 to 0.5 lowers the flagged cells of the clean tables, but it loses 0.021 to 0.024 of nAUPRC on the development tables, so it has not been adopted. Finally, adjusting the posterior to the base rate of each table~\cite{S-saerens2002adjusting} does not apply directly either, since the posterior of CellPFN is already conditioned on the whole table. That is, its estimate of the contamination is part of the same misspecified inference. Therefore, the average of the networks removes the first type of false positives, but not the other two, and we consider the transfer of the threshold to real tables outside the prior a limitation of the proposal.

\subsection{Utility for Downstream Learners}
\label{S-sec:res-utility}

On the development tables, every detector has been combined with a common masked imputer, with the network of seed 0 for CellPFN. With this imputer, the better detection of CellPFN improves the noise-sensitive learners when the contamination is high. With $\rho=0.20$, the gain over TabPFN-impute is 0.012 on the core grid and 0.029 on the external grid, in 14 and 17 of the 20 tables ($p=0.008$ and $p=0.001$). On the contrary, with $\rho=0.10$ both detectors are practically equivalent (ROPE probability of at least 0.96). With robust learners there is little to recover, since the oracle only gains 0.014 to 0.027, and both detectors are practically equivalent. The oracle is 0.005 to 0.023 above CellPFN, so there is still room for better detection.

When each method uses its own repair, TabPFN imputes better than the repair head of CellPFN, with a median error on the corrupted cells of 0.41 against 0.57 standard deviations on the core grid with $\rho=0.10$. Moreover, the advantage of CellPFN with $\rho=0.20$ comes from its threshold. The difference disappears when both methods repair exactly as many cells as there are corrupted ones, ranked by their own scores. This happens because the rule of TabPFN-impute loses recall when the contamination grows (0.67 against 0.82).

On the test tables, the learners of the protocol have been trained after the repair of each method, with the five networks averaged for CellPFN. The median gain of CellPFN over the core configurations is 0.000, 0.002 and 0.037 for TabPFN, CatBoost and the perceptron, respectively, and $-0.001$, 0.000 and 0.022 over the external ones. For the oracle with the median imputer, it is 0.005, 0.009 and 0.045 on the core grid and 0.002, 0.004 and 0.048 on the external one. However, the mean gain of CellPFN with TabPFN and CatBoost is negative ($-0.021$ and $-0.018$ on the core grid). Most of this loss comes from brazilian\_houses, where the $R^2$ of these learners is unstable (CatBoost obtains 0.02 when trained on the clean part and up to 0.30 when trained on a noisy one), and where only one configuration, with the informative attributes, passes the damage screen. Without this table, the mean gains are $-0.005$ and $-0.002$, and the remaining losses come from the tables where CellPFN flags many cells, such as GesturePhaseSegmentationProcessed (42\% of the cells), which are the same tables with false positives in the clean case (Section~\ref{S-sec:res-decisions}). With the perceptron, the mean gain is $-4.21$ on the core grid and $-0.64$ on the external one, since its $R^2$ diverges after the repair of cpu\_activity, and it is 0.043 and 0.035 without this table. Therefore, the detection of CellPFN is useful for the learners that are sensitive to attribute noise, but its false positives outside the prior limit its value for robust learners.

\subsection{Case Study with Real Noise}
\label{S-sec:res-real}

We have applied the detectors, without any injection, to two tables with known real errors. This study is illustrative, since conclusions cannot be drawn from two tables. The first one is the Pima Indians diabetes table~\cite{S-smith1988adap}, with 768 rows. Its zeros of glucose (5), blood pressure (35), skin fold (227), insulin (374) and body mass index (11) are missing values stored as zero~\cite{S-hua2007disguised}, that is, 10.6\% of the numeric cells. Please note that this table belongs to the development pool. Table~\ref{S-tab:pima} shows the results.

\begin{table}[t]
\centering
\caption{Real Errors in the Pima Table: Impossible Zeros (10.6\% of the Numeric Cells). Ranges Are over the Five Single Networks of CellPFN or the Five Seeds of GBDT-prior}
\label{S-tab:pima}
\footnotesize
\setlength{\tabcolsep}{4pt}
\begin{tabular}{@{}lccc@{}}
\toprule
Detector & nAUPRC & Flagged & Recall \\
\midrule
CellPFN & 0.72 & 0\% & 0.00 \\
Single networks & $-$0.03--0.98 & 0\%--10.5\% & 0.00--0.98 \\
GBDT-prior & 0.01--0.07 & 0.05\%--0.2\% & $<$0.01--0.02 \\
PFN-obs, PFN-str & $-$0.04, $-$0.05 & 0.1\%, 0.0\% & 0.01, 0.00 \\
TabPFN-impute & $-$0.01 & 3.4\% & 0.06 \\
DDC & 0.07 & 8.7\% & 0.08 \\
cellMCD ($\alpha=0.5$) & 0.00 & 10.4\% & 0.08 \\
\bottomrule
\end{tabular}
\end{table}

As we can observe in Table~\ref{S-tab:pima}, TabPFN-impute, DDC and cellMCD find the rare zeros (73\% to 100\% of those of glucose, body mass index and blood pressure). However, they do not find the frequent ones (at most 0.4\% of those of skin fold and insulin), which they model as one more mode of the attribute. CellPFN ranks them well (0.72), but it does not flag them, since its probability stays below the threshold. Its single networks show why. One network flags every frequent zero, whereas the other four keep them below the threshold, three of them with a probability close to 0.01 and the network of seed 2 with 0.20 to 0.25. On the other hand, GBDT-prior flags at most 0.2\% of the cells with any of its five seeds (nAUPRC of 0.01 to 0.07), so it accepts almost every zero as legitimate. This is the ambiguity of Section~\ref{S-sec:method-atoms} on a real table. Hua and Pei~\cite{S-hua2007disguised} identify these zeros by comparing their rows with the rest of the table, which is the descendant evidence of Proposition~\ref{S-prop:tractable}. However, in our prior this evidence competes with the possibility that the atom is a legitimate hurdle, so the decision depends on the prior and on the training run of each network, and not on evidence that the table contains. Since CellPFN accepts cells declared as missing, a user who knows that a zero is impossible can pass it as missing instead of expecting the detector to infer it.

The second table is \texttt{movies\_1} of the Raha benchmark~\cite{S-mahdavi2019raha}, with 7\,390 rows and a clean reference version. After parsing its numeric attributes, 379 of 35\,726 numeric cells (1.1\%) differ between versions, in the year, the rating and the duration. No detector separates them (nAUPRC at most 0.01 for every method), since the errors are small with respect to the variability of their attributes. They correspond to one year, two minutes of duration or 0.8 points of rating, which are medians of 0.04, 0.1 and 0.7 standard deviations. These conflicts between sources are within the plausible range of their attributes. Thus, as with the marginal-preserving corruptions of Proposition~\ref{S-prop:signature}, the only evidence against them is the rest of the row, and none of the methods finds it. The other tables of that benchmark contain format or text errors that disappear or become missing values once their numbers are parsed.

\subsection{Computational Cost}
\label{S-sec:res-cost}

On the test tables, CellPFN takes a median of 2.9 seconds per configuration (mean 4.4 seconds, maximum 28 seconds) on a V100 GPU, for the three passes of each of its five networks over blocks of at most 1\,024 rows, and a median of 1.0 seconds on an RTX 5090 GPU. On the latter, TabPFN-impute takes a median of 34 seconds per configuration of the core grid with seed 0 (mean 70 seconds), since it fits one model per attribute and fold, although this time also includes a second score computed from the same predictions. Therefore, CellPFN is more than ten times faster even on an older GPU. The twin and the late-fusion network take a median of 2 to 3 seconds, since our runs make five passes plus two more rounds of five for the extended evaluation. GBDT-prior takes a median of 25 seconds per configuration on a CPU, which includes the computation of its features. DDC and cellMCD take a median of 1 to 5 seconds on a CPU. However, their cost grows quickly with the dimension, and DI exceeds ten minutes on the widest tables. PANDA takes less than one second, whereas ANCES takes a median of 146 seconds on a CPU core (95th percentile, 16 minutes), since each of its iterations calls the nearest-neighbor fitness function $s=100$ times. Training each network of CellPFN takes about three hours on one recent consumer GPU, that is, about 15 hours for the five networks, and training GBDT-prior takes 20 to 40 minutes on a CPU, including the generation of the tables of the prior.

\section{References Evaluated on the Whole Grids}
\label{S-sec:tabpfn-full}

Table~\ref{S-tab:tabpfnfull} compares CellPFN with TabPFN-impute on the 2\,230 configurations of the core grid with seed 0, which belong to the 53 test tables. The results of each method are averaged over the configurations of each table.

\begin{table}[t]
\centering
\caption{CellPFN and TabPFN-Impute on the Whole Core Grid (nAUPRC, Mean over Tables, Seed 0). Wins: Tables where CellPFN Is Better}
\label{S-tab:tabpfnfull}
\footnotesize
\setlength{\tabcolsep}{3pt}
\begin{tabular}{@{}lrrrr@{}}
\toprule
Configurations & CellPFN & TabPFN-impute & Diff. & Wins \\
\midrule
All & 0.846 & 0.756 & +0.090 & 40/53 \\
\midrule
All the attributes & 0.858 & 0.823 & +0.035 & 36/52 \\
Informative attributes & 0.825 & 0.678 & +0.147 & 40/51 \\
Uninformative attributes & 0.877 & 0.805 & +0.073 & 17/23 \\
\midrule
$\rho=0.05$ & 0.809 & 0.735 & +0.074 & 33/51 \\
$\rho=0.10$ & 0.849 & 0.762 & +0.087 & 39/53 \\
$\rho=0.20$ & 0.869 & 0.775 & +0.094 & 44/52 \\
\midrule
\mech{additive\_gaussian} & 0.761 & 0.680 & +0.081 & 38/52 \\
\mech{coarse\_rounding} & 0.881 & 0.786 & +0.094 & 38/51 \\
\mech{constant\_shift} & 0.887 & 0.775 & +0.112 & 40/50 \\
\mech{replace\_uniform} & 0.847 & 0.743 & +0.105 & 38/53 \\
\mech{sign\_flip} & 0.900 & 0.807 & +0.093 & 41/52 \\
\mech{spike} & 0.989 & 0.907 & +0.082 & 46/52 \\
\mech{swap} & 0.476 & 0.542 & $-$0.065 & 19/49 \\
\mech{unit\_error} & 0.940 & 0.804 & +0.135 & 50/52 \\
\bottomrule
\end{tabular}
\end{table}

As we can observe in Table~\ref{S-tab:tabpfnfull}, the advantage of CellPFN holds for the three contamination rates and it is larger when only the informative attributes are corrupted. TabPFN-impute is better only in \mech{swap}. On the subset with $\rho=0.10$ and all the attributes, the difference with three seeds is 0.034 on the core grid (0.861 against 0.827, better in 37 of 52 tables, $p=0.005$) and 0.151 on the external one (0.858 against 0.707, 49 of 52 tables), and the differences of the three seeds are 0.035, 0.034 and 0.031 on the core grid and 0.155, 0.150 and 0.148 on the external one. When the cells of \mech{swap} that fall back to a spike are left clean ($\rho=0.10$, all the attributes, 43 tables), TabPFN-impute obtains 0.506 against 0.298 of CellPFN, which is better in 7 tables.

On the whole external grid with seed 0 (1\,375 configurations), CellPFN obtains 0.828 against 0.646 of TabPFN-impute, and it is better in 50 of the 53 tables. By mechanism, CellPFN and TabPFN-impute obtain 0.835 and 0.772 in \mech{digit\_transposition}, 0.950 and 0.895 in \mech{sentinel}, 0.664 and 0.105 in \mech{column\_swap}, 0.754 and 0.735 in \mech{cross\_column\_value}, and 0.906 and 0.713 in \mech{boundary\_clip}. On the whole noise-model grid with seed 0 (1\,513 configurations), CellPFN obtains 0.648 against 0.468, and it is better in 42 of the 53 tables. Table~\ref{S-tab:tabpfnnm} shows the results for each noise model. TabPFN-impute is better in the uniform, Gaussian and interval models that corrupt independent cells, whereas it obtains at most 0.12 in the boundary model and in the models that corrupt every selected attribute of the selected rows.

\begin{table}[t]
\centering
\caption{CellPFN and TabPFN-Impute on the Whole Noise-Model Grid (nAUPRC on the 1\,513 Configurations, Mean over Tables, Seed 0). Wins: Tables where CellPFN Is Better}
\label{S-tab:tabpfnnm}
\footnotesize
\setlength{\tabcolsep}{4pt}
\begin{tabular}{@{}lrrr@{}}
\toprule
Noise model & CellPFN & TabPFN-impute & Wins \\
\midrule
Symmetric uniform & 0.610 & 0.692 & 20/51 \\
Symmetric Gaussian & 0.456 & 0.572 & 12/49 \\
Symmetric interval & 0.096 & 0.412 & 4/44 \\
Symmetric end & 0.945 & 0.858 & 45/53 \\
Boundary Gaussian & 0.647 & 0.085 & 22/23 \\
Row-wise uniform & 0.653 & 0.081 & 38/44 \\
Row-wise Gaussian & 0.607 & 0.116 & 35/41 \\
Row-wise permutation & 0.833 & 0.095 & 41/43 \\
\bottomrule
\end{tabular}
\end{table}

RPCA and the quantile version of polishing have also been run on the whole grids with seed 0. RPCA obtains 0.547 on the core grid, 0.538 on the external one and 0.375 on the noise-model one, and the quantile version of polishing obtains 0.464, 0.384 and 0.243. These values are lower than those of the subset with $\rho=0.10$ and all the attributes reported in Section~\ref{S-sec:res-test}, and CellPFN is better than both in at least 50 of the 53 tables in the three groups.

\section{Friedman Test and Post-Hoc Comparisons}
\label{S-sec:stats}

Table~\ref{S-tab:friedman} shows the average ranks of the methods on the subset with $\rho=0.10$, all the attributes and seed 0, which is the only part of the grids where all the methods have been run. DI is not included, since it does not run on the tables with more than 64 numeric attributes, which leaves 14 methods and 52 tables. A failure of cellMCD counts as nAUPRC 0. The Friedman test rejects the equivalence of the methods on the core subset ($\chi^2=414.4$, $p<0.001$) and on the external one ($\chi^2=427.2$, $p<0.001$). Table~\ref{S-tab:friedman} also includes the $p$-values of the post-hoc comparisons with CellPFN as control method, adjusted with the procedure of Holm~\cite{S-demsar2006statistical,S-garcia2008extension}.

\begin{table}[t]
\centering
\caption{Average Ranks in the Friedman Test (14 Methods, 52 Tables, Subset with $\rho=0.10$, All the Attributes and Seed 0) and Adjusted $p$-Values of Holm with CellPFN as Control}
\label{S-tab:friedman}
\footnotesize
\setlength{\tabcolsep}{4pt}
\begin{tabular}{@{}lrrrr@{}}
\toprule
 & \multicolumn{2}{c}{Core} & \multicolumn{2}{c}{External} \\
\cmidrule(lr){2-3}\cmidrule(lr){4-5}
Method & Rank & $p_{\mathrm{Holm}}$ & Rank & $p_{\mathrm{Holm}}$ \\
\midrule
CellPFN & 1.35 & --- & 1.17 & --- \\
TabPFN-impute & 2.62 & 0.12 & 4.12 & $<$0.001 \\
RVAE & 4.71 & $<$0.001 & 4.37 & $<$0.001 \\
PANDA & 5.33 & $<$0.001 & 4.50 & $<$0.001 \\
RPCA & 6.85 & $<$0.001 & 6.29 & $<$0.001 \\
cellMCD & 7.21 & $<$0.001 & 6.67 & $<$0.001 \\
Factorized Gaussian & 7.52 & $<$0.001 & 6.90 & $<$0.001 \\
Polishing (quantile) & 7.79 & $<$0.001 & 9.29 & $<$0.001 \\
LimiX & 8.12 & $<$0.001 & 10.33 & $<$0.001 \\
DDC & 9.04 & $<$0.001 & 8.42 & $<$0.001 \\
Polishing & 9.37 & $<$0.001 & 8.63 & $<$0.001 \\
Marginal & 10.25 & $<$0.001 & 8.88 & $<$0.001 \\
ANCES & 11.38 & $<$0.001 & 11.88 & $<$0.001 \\
MacroPCA & 13.48 & $<$0.001 & 13.54 & $<$0.001 \\
\bottomrule
\end{tabular}
\end{table}

As we can observe in Table~\ref{S-tab:friedman}, CellPFN obtains the best average rank on both subsets, and every reference is significantly worse except TabPFN-impute on the core subset. In that subset, in which all the attributes are corrupted, the difference between both is the smallest of the study (0.035), and it is significant with the Wilcoxon signed-rank test on the three seeds ($p=0.005$). The Wilcoxon tests of CellPFN against each reference on all their shared configurations remain significant after the adjustment of Holm in the four groups of configurations, with adjusted $p$-values below $10^{-4}$ in every case except for TabPFN-impute at the contamination rates of 1\% and 2\% ($p=0.007$).

\section{Categorical Attributes}
\label{S-sec:categorical}

The proposal of the paper is limited to numeric cells. In this section we summarize the study that we have carried out on the categorical ones. We have used a separate development pool of 17 OpenML tables with 284 categorical attributes, in which 10\% of the categorical cells are replaced by another category of their attribute drawn uniformly. The measure is the nAUPRC of the categorical cells of each attribute, averaged over the attributes of each table.

On this pool, the frequency of each category obtains 0.306, CellPFN obtains 0.497, a gradient boosting classifier per attribute with cross-fitting obtains 0.510, and TabPFN-impute, scored with one minus the predicted probability of the observed category, obtains 0.615. We have studied three extensions of the prior and of the network with the factorized twin, which predicts each hidden category from the rest of the table:
\begin{itemize}
\item Encoding each category by the rank of its frequency in its attribute, instead of by its standardized code, raises the twin from 0.396 to 0.495 with a quarter of the training budget (better in 15 of the 17 tables).
\item A prior in which the categorical attributes are derived from other attributes, with unbalanced categories and exact rules, and in which a categorical attribute can be a parent of other nodes, gives 0.522 with the full budget. This is at the level of the classifier per attribute (0.510, better in 12 of the 17 tables, $p=0.10$), whereas TabPFN-impute is better in the 17 tables.
\item Neither random prototypes of the categories with a pointer head (0.464 with a quarter of the budget) nor a prior with repeated entities and attributes of many categories (0.505) improves these results.
\end{itemize}

In the attributes that a classifier predicts well from the rest of the row, the twin obtains 0.596, against 0.701 of the classifier per attribute and 0.825 of TabPFN-impute. On tables drawn from the prior with attributes of the same predictability, however, the twin is above the classifier per attribute (0.712 against 0.597) and at the level of TabPFN-impute (0.693). Therefore, the network learns the dependences between categorical attributes that its prior contains, but these do not cover those of the real tables. Since detecting a corrupted category requires predicting the attribute from the rest of the row, which is the task that a predictor per attribute solves, we have left the categorical cells outside the scope of the proposal.


\begin{thebibliography}{10}
\providecommand{\url}[1]{#1}
\csname url@samestyle\endcsname
\providecommand{\newblock}{\relax}
\providecommand{\bibinfo}[2]{#2}
\providecommand{\BIBentrySTDinterwordspacing}{\spaceskip=0pt\relax}
\providecommand{\BIBentryALTinterwordstretchfactor}{4}
\providecommand{\BIBentryALTinterwordspacing}{\spaceskip=\fontdimen2\font plus
\BIBentryALTinterwordstretchfactor\fontdimen3\font minus
  \fontdimen4\font\relax}
\providecommand{\BIBforeignlanguage}[2]{{%
\expandafter\ifx\csname l@#1\endcsname\relax
\typeout{** WARNING: IEEEtran.bst: No hyphenation pattern has been}%
\typeout{** loaded for the language `#1'. Using the pattern for}%
\typeout{** the default language instead.}%
\else
\language=\csname l@#1\endcsname
\fi
#2}}
\providecommand{\BIBdecl}{\relax}
\BIBdecl

\bibitem{zhu2004class}
X.~Zhu and X.~Wu, ``Class noise vs. attribute noise: A quantitative study,''
  \emph{Artificial Intelligence Review}, vol.~22, no.~3, pp. 177--210, 2004.

\bibitem{frenay2014label}
B.~Fr{\'e}nay and M.~Verleysen, ``Classification in the presence of label
  noise: A survey,'' \emph{IEEE Transactions on Neural Networks and Learning
  Systems}, vol.~25, no.~5, pp. 845--869, 2014.

\bibitem{saez2013mcs}
J.~A. S{\'a}ez, M.~Galar, J.~Luengo, and F.~Herrera, ``Tackling the problem of
  classification with noisy data using multiple classifier systems: Analysis of
  the performance and robustness,'' \emph{Information Sciences}, vol. 247, pp.
  1--20, 2013.

\bibitem{pearson2006disguised}
R.~K. Pearson, ``The problem of disguised missing data,'' \emph{ACM SIGKDD
  Explorations Newsletter}, vol.~8, no.~1, pp. 83--92, 2006.

\bibitem{hua2007disguised}
M.~Hua and J.~Pei, ``Cleaning disguised missing data: A heuristic approach,''
  in \emph{Proc. 13th ACM SIGKDD Int. Conf. Knowledge Discovery and Data
  Mining}, 2007, pp. 950--958.

\bibitem{teng1999correcting}
C.~M. Teng, ``Correcting noisy data,'' in \emph{Proceedings of the Sixteenth
  International Conference on Machine Learning}.\hskip 1em plus 0.5em minus
  0.4em\relax Morgan Kaufmann, 1999, pp. 239--248.

\bibitem{vanhulse2007panda}
J.~D. {Van Hulse}, T.~M. Khoshgoftaar, and H.~Huang, ``The pairwise attribute
  noise detection algorithm,'' \emph{Knowledge and Information Systems},
  vol.~11, no.~2, pp. 171--190, 2007.

\bibitem{saez2022ances}
J.~A. S{\'a}ez and E.~Corchado, ``{ANCES}: A novel method to repair attribute
  noise in classification problems,'' \emph{Pattern Recognition}, vol. 121, p.
  108198, 2022.

\bibitem{rousseeuw2018ddc}
P.~J. Rousseeuw and W.~{Van den Bossche}, ``Detecting deviating data cells,''
  \emph{Technometrics}, vol.~60, no.~2, pp. 135--145, 2018.

\bibitem{raymaekers2024cellmcd}
J.~Raymaekers and P.~J. Rousseeuw, ``The cellwise minimum covariance
  determinant estimator,'' \emph{Journal of the American Statistical
  Association}, vol. 119, no. 548, pp. 2610--2621, 2024.

\bibitem{lew2021pclean}
A.~K. Lew, M.~Agrawal, D.~Sontag, and V.~K. Mansinghka, ``{PClean}: Bayesian
  data cleaning at scale with domain-specific probabilistic programming,'' in
  \emph{Proc. 24th Int. Conf. Artificial Intelligence and Statistics
  (AISTATS)}, ser. PMLR, vol. 130, 2021, pp. 1927--1935.

\bibitem{muller2022pfn}
S.~M{\"u}ller, N.~Hollmann, S.~P. Arango, J.~Grabocka, and F.~Hutter,
  ``Transformers can do {Bayesian} inference,'' in \emph{International
  Conference on Learning Representations (ICLR)}, 2022.

\bibitem{hollmann2025tabpfn}
N.~Hollmann, S.~M{\"u}ller, L.~Purucker, A.~Krishnakumar, M.~K{\"o}rfer, S.~B.
  Hoo, R.~T. Schirrmeister, and F.~Hutter, ``Accurate predictions on small data
  with a tabular foundation model,'' \emph{Nature}, vol. 637, no. 8045, pp.
  319--326, 2025.

\bibitem{saez2022noisemodels}
J.~A. S{\'a}ez, ``Noise models in classification: Unified nomenclature,
  extended taxonomy and pragmatic categorization,'' \emph{Mathematics},
  vol.~10, no.~20, p. 3736, 2022.

\bibitem{alqallaf2009propagation}
F.~Alqallaf, S.~{Van Aelst}, V.~J. Yohai, and R.~H. Zamar, ``Propagation of
  outliers in multivariate data,'' \emph{The Annals of Statistics}, vol.~37,
  no.~1, pp. 311--331, 2009.

\bibitem{raymaekers2021di}
J.~Raymaekers and P.~J. Rousseeuw, ``Handling cellwise outliers by sparse
  regression and robust covariance,'' \emph{Journal of Data Science,
  Statistics, and Visualisation}, vol.~1, no.~3, 2021.

\bibitem{hubert2019macropca}
M.~Hubert, P.~J. Rousseeuw, and W.~V. den Bossche, ``{MacroPCA}: An all-in-one
  {PCA} method allowing for missing values as well as cellwise and rowwise
  outliers,'' \emph{Technometrics}, vol.~61, no.~4, pp. 459--473, 2019.

\bibitem{candes2011rpca}
E.~J. Cand{\`e}s, X.~Li, Y.~Ma, and J.~Wright, ``Robust principal component
  analysis?'' \emph{Journal of the ACM}, vol.~58, no.~3, pp. 11:1--11:37, 2011.

\bibitem{kubica2003lens}
J.~Kubica and A.~W. Moore, ``Probabilistic noise identification and data
  cleaning,'' in \emph{Proc. 3rd IEEE Int. Conf. Data Mining (ICDM)}, 2003, pp.
  131--138.

\bibitem{kim2015editimputation}
H.~J. Kim, L.~H. Cox, A.~F. Karr, J.~P. Reiter, and Q.~Wang, ``Simultaneous
  edit-imputation for continuous microdata,'' \emph{J. Amer. Statist. Assoc.},
  vol. 110, no. 511, pp. 987--999, 2015.

\bibitem{dizio2013contamination}
M.~D. Zio and U.~Guarnera, ``A contamination model for selective editing,''
  \emph{Journal of Official Statistics}, vol.~29, no.~4, pp. 539--555, 2013.

\bibitem{eduardo2020rvae}
S.~Eduardo, A.~Naz{\'a}bal, C.~K.~I. Williams, and C.~Sutton, ``Robust
  variational autoencoders for outlier detection and repair of mixed-type
  data,'' in \emph{Proceedings of the 23rd International Conference on
  Artificial Intelligence and Statistics}, ser. Proceedings of Machine Learning
  Research, vol. 108, 2020, pp. 4056--4066.

\bibitem{jager2024cdc}
S.~J{\"a}ger and F.~Biessmann, ``From data imputation to data cleaning ---
  automated cleaning of tabular data improves downstream predictive
  performance,'' in \emph{Proc. 27th Int. Conf. Artificial Intelligence and
  Statistics (AISTATS)}, ser. PMLR, vol. 238, 2024, pp. 3394--3402.

\bibitem{heidari2019holodetect}
A.~Heidari, J.~McGrath, I.~F. Ilyas, and T.~Rekatsinas, ``{HoloDetect}:
  Few-shot learning for error detection,'' in \emph{Proc. ACM SIGMOD Int. Conf.
  Management of Data}, 2019.

\bibitem{li2021cleanml}
P.~Li, X.~Rao, J.~Blase, Y.~Zhang, X.~Chu, and C.~Zhang, ``{CleanML}: A study
  for evaluating the impact of data cleaning on {ML} classification tasks,'' in
  \emph{Proceedings of the 37th IEEE International Conference on Data
  Engineering (ICDE)}, 2021.

\bibitem{neutatz2022automl}
F.~Neutatz, B.~Chen, Y.~Alkhatib, J.~Ye, and Z.~Abedjan, ``Data cleaning and
  {AutoML}: Would an optimizer choose to clean?'' \emph{Datenbank-Spektrum},
  vol.~22, no.~2, pp. 121--130, 2022.

\bibitem{zhang2025limix}
X.~Zhang \emph{et~al.}, ``{LimiX}: Unleashing structured-data modeling
  capability for generalist intelligence,'' arXiv:2509.03505, 2025.

\bibitem{feitelberg2025tabimpute}
J.~Feitelberg, D.~Saha, K.~Choi, Z.~Ahmad, A.~Agarwal, and R.~Dwivedi, ``One
  pipeline, many transformers: Pattern-specific imputation specialists for
  tabular missing data,'' arXiv:2510.02625v6, 2026.

\bibitem{shen2025fomo}
Y.~Shen, H.~Wen, and L.~Akoglu, ``{FoMo-0D}: A foundation model for zero-shot
  tabular outlier detection,'' \emph{Transactions on Machine Learning
  Research}, 2025.

\bibitem{arocena2015bart}
P.~C. Arocena, B.~Glavic, G.~Mecca, R.~J. Miller, P.~Papotti, and D.~Santoro,
  ``Messing up with {BART}: Error generation for evaluating data-cleaning
  algorithms,'' in \emph{Proceedings of the VLDB Endowment}, vol.~9, no.~2,
  2015, pp. 36--47.

\bibitem{schelter2021jenga}
S.~Schelter, T.~Rukat, and F.~Biessmann, ``{JENGA} -- a framework to study the
  impact of data errors on the predictions of machine learning models,'' in
  \emph{Proceedings of the 24th International Conference on Extending Database
  Technology (EDBT)}, 2021, pp. 529--534.

\bibitem{loshchilov2019adamw}
I.~Loshchilov and F.~Hutter, ``Decoupled weight decay regularization,'' in
  \emph{International Conference on Learning Representations (ICLR)}, 2019.

\bibitem{hulskamp2026amortize}
M.~H{\"u}lskamp, J.~Kobialka, E.~Sommer, T.~Nagler, and D.~R{\"u}gamer, ``How
  well do prior-data fitted networks amortize {B}ayesian inference?''
  arXiv:2610.13764, 2026.

\bibitem{ke2017lightgbm}
G.~Ke, Q.~Meng, T.~Finley, T.~Wang, W.~Chen, W.~Ma, Q.~Ye, and T.-Y. Liu,
  ``{LightGBM}: A highly efficient gradient boosting decision tree,'' in
  \emph{Advances in Neural Information Processing Systems 30 (NIPS)}, 2017, pp.
  3146--3154.

\bibitem{bischl2021openml}
B.~Bischl, G.~Casalicchio, M.~Feurer, P.~Gijsbers, F.~Hutter, M.~Lang, R.~G.
  Mantovani, J.~N. {van Rijn}, and J.~Vanschoren, ``{OpenML} benchmarking
  suites,'' in \emph{Proceedings of the Neural Information Processing Systems
  Track on Datasets and Benchmarks}, 2021.

\bibitem{fischer2023ctr23}
S.~F. Fischer, L.~Harutyunyan, M.~Feurer, and B.~Bischl, ``{OpenML-CTR23} -- a
  curated tabular regression benchmarking suite,'' in \emph{AutoML Conference
  2023 (Workshop)}, 2023.

\bibitem{erickson2025tabarena}
N.~Erickson, L.~Purucker, A.~Tschalzev, D.~Holzm{\"u}ller, P.~M. Desai,
  D.~Salinas, and F.~Hutter, ``{TabArena}: A living benchmark for machine
  learning on tabular data,'' in \emph{Advances in Neural Information
  Processing Systems 38 (Datasets and Benchmarks Track)}, 2025.

\bibitem{jager2026tabpfn35}
B.~J{\"a}ger \emph{et~al.}, ``{TabPFN-3.5}: Technical report,''
  arXiv:2609.17895, 2026.

\bibitem{prokhorenkova2018catboost}
L.~Prokhorenkova, G.~Gusev, A.~Vorobev, A.~V. Dorogush, and A.~Gulin,
  ``{CatBoost}: Unbiased boosting with categorical features,'' in
  \emph{Advances in Neural Information Processing Systems 31}, 2018.

\bibitem{demsar2006statistical}
J.~Dem{\v{s}}ar, ``Statistical comparisons of classifiers over multiple data
  sets,'' \emph{Journal of Machine Learning Research}, vol.~7, pp. 1--30, 2006.

\bibitem{garcia2008extension}
S.~Garc{\'\i}a and F.~Herrera, ``An extension on ``statistical comparisons of
  classifiers over multiple data sets'' for all pairwise comparisons,''
  \emph{Journal of Machine Learning Research}, vol.~9, pp. 2677--2694, 2008.

\bibitem{benavoli2017time}
A.~Benavoli, G.~Corani, J.~Dem{\v{s}}ar, and M.~Zaffalon, ``Time for a change:
  A tutorial for comparing multiple classifiers through {Bayesian} analysis,''
  \emph{Journal of Machine Learning Research}, vol.~18, no.~77, pp. 1--36,
  2017.

\bibitem{mahdavi2019raha}
M.~Mahdavi, Z.~Abedjan, R.~C. Fernandez, S.~Madden, M.~Ouzzani, M.~Stonebraker,
  and N.~Tang, ``Raha: A configuration-free error detection system,'' in
  \emph{Proceedings of the 2019 International Conference on Management of Data
  (SIGMOD)}, 2019, pp. 865--882.

\bibitem{schmitt2023misspecification}
M.~Schmitt, P.-C. B{\"u}rkner, U.~K{\"o}the, and S.~T. Radev, ``Detecting model
  misspecification in amortized {Bayesian} inference with neural networks,'' in
  \emph{Pattern Recognition (DAGM GCPR 2023)}, ser. LNCS, vol. 14264.\hskip 1em
  plus 0.5em minus 0.4em\relax Springer, 2024, pp. 541--557.

\end{thebibliography}

\begin{thebibliography}{10}
\providecommand{\url}[1]{#1}
\csname url@samestyle\endcsname
\providecommand{\newblock}{\relax}
\providecommand{\bibinfo}[2]{#2}
\providecommand{\BIBentrySTDinterwordspacing}{\spaceskip=0pt\relax}
\providecommand{\BIBentryALTinterwordstretchfactor}{4}
\providecommand{\BIBentryALTinterwordspacing}{\spaceskip=\fontdimen2\font plus
\BIBentryALTinterwordstretchfactor\fontdimen3\font minus
  \fontdimen4\font\relax}
\providecommand{\BIBforeignlanguage}[2]{{%
\expandafter\ifx\csname l@#1\endcsname\relax
\typeout{** WARNING: IEEEtran.bst: No hyphenation pattern has been}%
\typeout{** loaded for the language `#1'. Using the pattern for}%
\typeout{** the default language instead.}%
\else
\language=\csname l@#1\endcsname
\fi
#2}}
\providecommand{\BIBdecl}{\relax}
\BIBdecl

\bibitem{S-muller2022pfn}
S.~M{\"u}ller, N.~Hollmann, S.~P. Arango, J.~Grabocka, and F.~Hutter,
  ``Transformers can do {Bayesian} inference,'' in \emph{International
  Conference on Learning Representations (ICLR)}, 2022.

\bibitem{S-arocena2015bart}
P.~C. Arocena, B.~Glavic, G.~Mecca, R.~J. Miller, P.~Papotti, and D.~Santoro,
  ``Messing up with {BART}: Error generation for evaluating data-cleaning
  algorithms,'' in \emph{Proceedings of the VLDB Endowment}, vol.~9, no.~2,
  2015, pp. 36--47.

\bibitem{S-schelter2021jenga}
S.~Schelter, T.~Rukat, and F.~Biessmann, ``{JENGA} -- a framework to study the
  impact of data errors on the predictions of machine learning models,'' in
  \emph{Proceedings of the 24th International Conference on Extending Database
  Technology (EDBT)}, 2021, pp. 529--534.

\bibitem{S-yang2004unpredictable}
Y.~Yang, X.~Wu, and X.~Zhu, ``Dealing with predictive-but-unpredictable
  attributes in noisy data sources,'' in \emph{Knowledge Discovery in
  Databases: PKDD 2004}, ser. Lecture Notes in Artificial Intelligence, vol.
  3202.\hskip 1em plus 0.5em minus 0.4em\relax Springer, 2004, pp. 471--483.

\bibitem{S-pearson2006disguised}
R.~K. Pearson, ``The problem of disguised missing data,'' \emph{ACM SIGKDD
  Explorations Newsletter}, vol.~8, no.~1, pp. 83--92, 2006.

\bibitem{S-scott2013mutual}
C.~Scott, G.~Blanchard, and G.~Handy, ``Classification with asymmetric label
  noise: Consistency and maximal denoising,'' in \emph{Proc. 26th Annu. Conf.
  Learning Theory (COLT)}, ser. PMLR, vol.~30, 2013, pp. 489--511.

\bibitem{S-ghosal2017fundamentals}
S.~Ghosal and A.~van~der Vaart, \emph{Fundamentals of Nonparametric {Bayesian}
  Inference}.\hskip 1em plus 0.5em minus 0.4em\relax Cambridge, U.K.: Cambridge
  University Press, 2017.

\bibitem{S-miao2016shadow}
W.~Miao and E.~J. Tchetgen~Tchetgen, ``On varieties of doubly robust estimators
  under missingness not at random with a shadow variable,'' \emph{Biometrika},
  vol. 103, no.~2, pp. 475--482, 2016.

\bibitem{S-hua2007disguised}
M.~Hua and J.~Pei, ``Cleaning disguised missing data: A heuristic approach,''
  in \emph{Proc. 13th ACM SIGKDD Int. Conf. Knowledge Discovery and Data
  Mining}, 2007, pp. 950--958.

\bibitem{S-hollmann2025tabpfn}
N.~Hollmann, S.~M{\"u}ller, L.~Purucker, A.~Krishnakumar, M.~K{\"o}rfer, S.~B.
  Hoo, R.~T. Schirrmeister, and F.~Hutter, ``Accurate predictions on small data
  with a tabular foundation model,'' \emph{Nature}, vol. 637, no. 8045, pp.
  319--326, 2025.

\bibitem{S-vaswani2017attention}
A.~Vaswani, N.~Shazeer, N.~Parmar, J.~Uszkoreit, L.~Jones, A.~N. Gomez,
  {\L}.~Kaiser, and I.~Polosukhin, ``Attention is all you need,'' in
  \emph{Advances in Neural Information Processing Systems 30}, 2017.

\bibitem{S-loshchilov2019adamw}
I.~Loshchilov and F.~Hutter, ``Decoupled weight decay regularization,'' in
  \emph{International Conference on Learning Representations (ICLR)}, 2019.

\bibitem{S-hulskamp2026amortize}
M.~H{\"u}lskamp, J.~Kobialka, E.~Sommer, T.~Nagler, and D.~R{\"u}gamer, ``How
  well do prior-data fitted networks amortize {B}ayesian inference?''
  arXiv:2610.13764, 2026.

\bibitem{S-ke2017lightgbm}
G.~Ke, Q.~Meng, T.~Finley, T.~Wang, W.~Chen, W.~Ma, Q.~Ye, and T.-Y. Liu,
  ``{LightGBM}: A highly efficient gradient boosting decision tree,'' in
  \emph{Advances in Neural Information Processing Systems 30 (NIPS)}, 2017, pp.
  3146--3154.

\bibitem{S-bischl2021openml}
B.~Bischl, G.~Casalicchio, M.~Feurer, P.~Gijsbers, F.~Hutter, M.~Lang, R.~G.
  Mantovani, J.~N. {van Rijn}, and J.~Vanschoren, ``{OpenML} benchmarking
  suites,'' in \emph{Proceedings of the Neural Information Processing Systems
  Track on Datasets and Benchmarks}, 2021.

\bibitem{S-fischer2023ctr23}
S.~F. Fischer, L.~Harutyunyan, M.~Feurer, and B.~Bischl, ``{OpenML-CTR23} -- a
  curated tabular regression benchmarking suite,'' in \emph{AutoML Conference
  2023 (Workshop)}, 2023.

\bibitem{S-erickson2025tabarena}
N.~Erickson, L.~Purucker, A.~Tschalzev, D.~Holzm{\"u}ller, P.~M. Desai,
  D.~Salinas, and F.~Hutter, ``{TabArena}: A living benchmark for machine
  learning on tabular data,'' in \emph{Advances in Neural Information
  Processing Systems 38 (Datasets and Benchmarks Track)}, 2025.

\bibitem{S-saez2022noisemodels}
J.~A. S{\'a}ez, ``Noise models in classification: Unified nomenclature,
  extended taxonomy and pragmatic categorization,'' \emph{Mathematics},
  vol.~10, no.~20, p. 3736, 2022.

\bibitem{S-li2021cleanml}
P.~Li, X.~Rao, J.~Blase, Y.~Zhang, X.~Chu, and C.~Zhang, ``{CleanML}: A study
  for evaluating the impact of data cleaning on {ML} classification tasks,'' in
  \emph{Proceedings of the 37th IEEE International Conference on Data
  Engineering (ICDE)}, 2021.

\bibitem{S-neutatz2022automl}
F.~Neutatz, B.~Chen, Y.~Alkhatib, J.~Ye, and Z.~Abedjan, ``Data cleaning and
  {AutoML}: Would an optimizer choose to clean?'' \emph{Datenbank-Spektrum},
  vol.~22, no.~2, pp. 121--130, 2022.

\bibitem{S-raymaekers2024transfo}
J.~Raymaekers and P.~J. Rousseeuw, ``Transforming variables to central
  normality,'' \emph{Machine Learning}, 2024.

\bibitem{S-rousseeuw2018ddc}
P.~J. Rousseeuw and W.~{Van den Bossche}, ``Detecting deviating data cells,''
  \emph{Technometrics}, vol.~60, no.~2, pp. 135--145, 2018.

\bibitem{S-raymaekers2021di}
J.~Raymaekers and P.~J. Rousseeuw, ``Handling cellwise outliers by sparse
  regression and robust covariance,'' \emph{Journal of Data Science,
  Statistics, and Visualisation}, vol.~1, no.~3, 2021.

\bibitem{S-raymaekers2024cellmcd}
------, ``The cellwise minimum covariance determinant estimator,''
  \emph{Journal of the American Statistical Association}, vol. 119, no. 548,
  pp. 2610--2621, 2024.

\bibitem{S-hubert2019macropca}
M.~Hubert, P.~J. Rousseeuw, and W.~V. den Bossche, ``{MacroPCA}: An all-in-one
  {PCA} method allowing for missing values as well as cellwise and rowwise
  outliers,'' \emph{Technometrics}, vol.~61, no.~4, pp. 459--473, 2019.

\bibitem{S-candes2011rpca}
E.~J. Cand{\`e}s, X.~Li, Y.~Ma, and J.~Wright, ``Robust principal component
  analysis?'' \emph{Journal of the ACM}, vol.~58, no.~3, pp. 11:1--11:37, 2011.

\bibitem{S-vanhulse2007panda}
J.~D. {Van Hulse}, T.~M. Khoshgoftaar, and H.~Huang, ``The pairwise attribute
  noise detection algorithm,'' \emph{Knowledge and Information Systems},
  vol.~11, no.~2, pp. 171--190, 2007.

\bibitem{S-saez2022ances}
J.~A. S{\'a}ez and E.~Corchado, ``{ANCES}: A novel method to repair attribute
  noise in classification problems,'' \emph{Pattern Recognition}, vol. 121, p.
  108198, 2022.

\bibitem{S-teng1999correcting}
C.~M. Teng, ``Correcting noisy data,'' in \emph{Proceedings of the Sixteenth
  International Conference on Machine Learning}.\hskip 1em plus 0.5em minus
  0.4em\relax Morgan Kaufmann, 1999, pp. 239--248.

\bibitem{S-zhang2025limix}
X.~Zhang \emph{et~al.}, ``{LimiX}: Unleashing structured-data modeling
  capability for generalist intelligence,'' arXiv:2509.03505, 2025.

\bibitem{S-eduardo2020rvae}
S.~Eduardo, A.~Naz{\'a}bal, C.~K.~I. Williams, and C.~Sutton, ``Robust
  variational autoencoders for outlier detection and repair of mixed-type
  data,'' in \emph{Proceedings of the 23rd International Conference on
  Artificial Intelligence and Statistics}, ser. Proceedings of Machine Learning
  Research, vol. 108, 2020, pp. 4056--4066.

\bibitem{S-jager2026tabpfn35}
B.~J{\"a}ger \emph{et~al.}, ``{TabPFN-3.5}: Technical report,''
  arXiv:2609.17895, 2026.

\bibitem{S-jager2024cdc}
S.~J{\"a}ger and F.~Biessmann, ``From data imputation to data cleaning ---
  automated cleaning of tabular data improves downstream predictive
  performance,'' in \emph{Proc. 27th Int. Conf. Artificial Intelligence and
  Statistics (AISTATS)}, ser. PMLR, vol. 238, 2024, pp. 3394--3402.

\bibitem{S-thimonier2024nptad}
H.~Thimonier, F.~Popineau, A.~Rimmel, and B.-L. Doan, ``Beyond individual input
  for deep anomaly detection on tabular data,'' in \emph{Proceedings of the
  41st International Conference on Machine Learning}, ser. Proceedings of
  Machine Learning Research, vol. 235, 2024, pp. 48\,097--48\,123.

\bibitem{S-yin2024mcm}
J.~Yin, Y.~Qiao, Z.~Zhou, X.~Wang, and J.~Yang, ``{MCM}: Masked cell modeling
  for anomaly detection in tabular data,'' in \emph{International Conference on
  Learning Representations}, 2024.

\bibitem{S-dizio2013contamination}
M.~D. Zio and U.~Guarnera, ``A contamination model for selective editing,''
  \emph{Journal of Official Statistics}, vol.~29, no.~4, pp. 539--555, 2013.

\bibitem{S-pedregosa2011sklearn}
F.~Pedregosa \emph{et~al.}, ``Scikit-learn: Machine learning in {Python},''
  \emph{Journal of Machine Learning Research}, vol.~12, pp. 2825--2830, 2011.

\bibitem{S-prokhorenkova2018catboost}
L.~Prokhorenkova, G.~Gusev, A.~Vorobev, A.~V. Dorogush, and A.~Gulin,
  ``{CatBoost}: Unbiased boosting with categorical features,'' in
  \emph{Advances in Neural Information Processing Systems 31}, 2018.

\bibitem{S-demsar2006statistical}
J.~Dem{\v{s}}ar, ``Statistical comparisons of classifiers over multiple data
  sets,'' \emph{Journal of Machine Learning Research}, vol.~7, pp. 1--30, 2006.

\bibitem{S-garcia2008extension}
S.~Garc{\'\i}a and F.~Herrera, ``An extension on ``statistical comparisons of
  classifiers over multiple data sets'' for all pairwise comparisons,''
  \emph{Journal of Machine Learning Research}, vol.~9, pp. 2677--2694, 2008.

\bibitem{S-benavoli2014bayesian}
A.~Benavoli, G.~Corani, F.~Mangili, M.~Zaffalon, and F.~Ruggeri, ``A {Bayesian}
  {Wilcoxon} signed-rank test based on the {Dirichlet} process,'' in
  \emph{Proceedings of the 31st International Conference on Machine Learning},
  ser. Proceedings of Machine Learning Research, vol.~32, no.~2, 2014, pp.
  1026--1034.

\bibitem{S-benavoli2017time}
A.~Benavoli, G.~Corani, J.~Dem{\v{s}}ar, and M.~Zaffalon, ``Time for a change:
  A tutorial for comparing multiple classifiers through {Bayesian} analysis,''
  \emph{Journal of Machine Learning Research}, vol.~18, no.~77, pp. 1--36,
  2017.

\bibitem{S-saerens2002adjusting}
M.~Saerens, P.~Latinne, and C.~Decaestecker, ``Adjusting the outputs of a
  classifier to new a priori probabilities: A simple procedure,'' \emph{Neural
  Computation}, vol.~14, no.~1, pp. 21--41, 2002.

\bibitem{S-smith1988adap}
J.~W. Smith, J.~E. Everhart, W.~C. Dickson, W.~C. Knowler, and R.~S. Johannes,
  ``Using the {ADAP} learning algorithm to forecast the onset of diabetes
  mellitus,'' in \emph{Proceedings of the Annual Symposium on Computer
  Application in Medical Care}, 1988, pp. 261--265.

\bibitem{S-mahdavi2019raha}
M.~Mahdavi, Z.~Abedjan, R.~C. Fernandez, S.~Madden, M.~Ouzzani, M.~Stonebraker,
  and N.~Tang, ``Raha: A configuration-free error detection system,'' in
  \emph{Proceedings of the 2019 International Conference on Management of Data
  (SIGMOD)}, 2019, pp. 865--882.

\end{thebibliography}
\end{document}